\pdfoutput=1
\documentclass{article}
\usepackage{arxiv}

\usepackage{amsmath,amsfonts,bm}

\def\eqref#1{equation~\ref{#1}}

\def\1{\bm{1}}

\DeclareMathAlphabet{\mathsfit}{\encodingdefault}{\sfdefault}{m}{sl}
\SetMathAlphabet{\mathsfit}{bold}{\encodingdefault}{\sfdefault}{bx}{n}

\usepackage{url}
\usepackage{graphicx}
\usepackage{array}
\usepackage{booktabs}
\usepackage{amsthm}
\usepackage{enumitem}

\usepackage{booktabs}
\usepackage{tabularx}
\usepackage{longtable}
\usepackage{algorithm}
\usepackage{algpseudocode}

\usepackage{listings}
\lstdefinestyle{prompt}{
  basicstyle=\ttfamily\scriptsize, columns=fullflexible, keepspaces=true,
  breaklines=true, breakatwhitespace=false, showstringspaces=false,
  frame=single, framerule=0.3pt, rulecolor=\color{black!25},
  backgroundcolor=\color{black!3}, xleftmargin=3pt, xrightmargin=3pt,
  extendedchars=true,
  literate={§}{{\S}}1 {–}{{--}}1 {—}{{---}}1 {≥}{{$\geq$}}1 {≤}{{$\leq$}}1
           {−}{{$-$}}1 {→}{{$\rightarrow$}}1 {×}{{$\times$}}1 {…}{{\ldots}}1 {±}{{$\pm$}}1 {∈}{{$\in$}}1 {≈}{{$\approx$}}1
}

\definecolor{turquoise}{RGB}{0,150,150}

\newcommand{\methodname}{\textsc{LLM-as-Environment}}
\newcommand{\benchmarkname}{\textsc{FuzzyDecisionBench}}
\newcommand{\stanfordbench}{Career Planning}
\newcommand{\nflbench}{NFL Head Coach}
\newcommand{\startupbench}{Startup Founding}
\newcommand{\stanfordbenchshort}{Career}
\newcommand{\nflbenchshort}{NFL}
\newcommand{\startupbenchshort}{Startup}

\newcommand{\lowerrefpolicy}{\pi_{\mathrm{low}}}
\newcommand{\upperrefpolicy}{\pi_{\mathrm{up}}}

\usepackage[normalem]{ulem}
\usepackage{etoolbox}
\AtBeginEnvironment{table}{\setlength{\belowcaptionskip}{6pt}} %

\title{\includegraphics[height=2.4em]{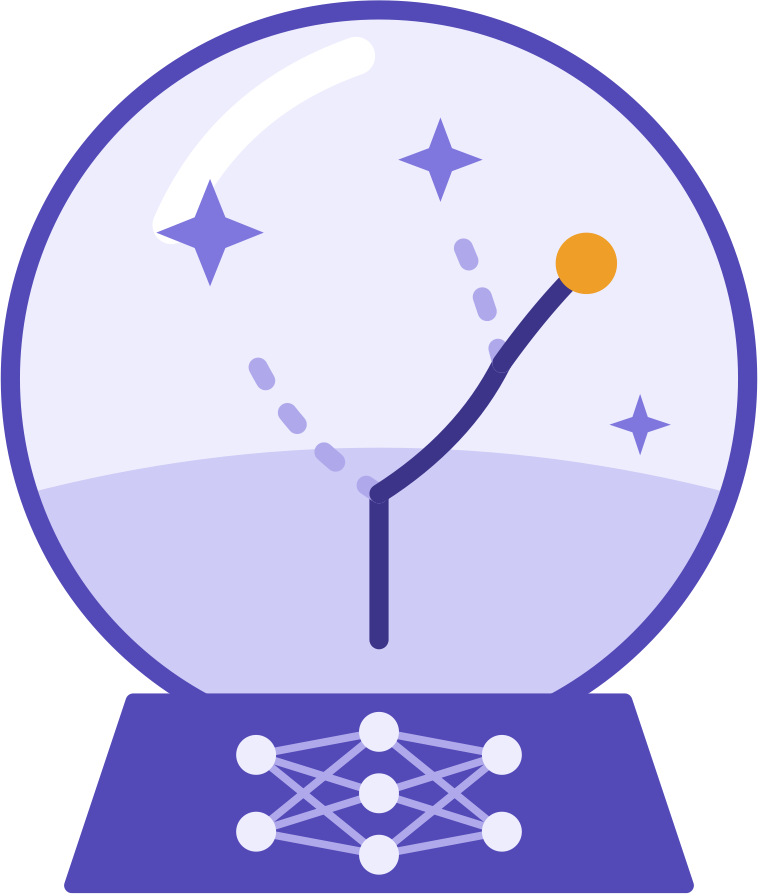}\\[0.4em]
Evaluating Open-Ended Decision-Making\\ With \methodname{}}
\author{Caroline~Choi \quad Neil~Band \quad Nick~Rui \quad Sandra~Yang \\ Zeyneb~Kaya \quad Ludwig~Schmidt$^\dagger$ \quad Tengyu~Ma$^\dagger$}
\affiliation{Stanford University \\ $^\dagger$Equal advising}

\makeatletter
\providecommand\captionof[1]{\def\@captype{#1}\caption}
\makeatother
\begin{document}

\maketitle
\firstpagefooter{Correspondence to \href{mailto:cchoi1@stanford.edu}{cchoi1@stanford.edu}}{Code available at \url{https://github.com/cchoi1/fuzzy-decision-bench}}

\begin{abstract}
We study how well large language models (LLMs) make long-term, open-ended decisions, from career choices to business strategy.
We call these \emph{fuzzy decision problems}: sequential decisions whose outcomes depend on many aspects of the situation in complex ways that cannot be specified with hard-coded rules.
Evaluating such decisions requires either having an LLM actually make real-world decisions and observing their outcomes over time, or simulating how its decisions would play out.
Simulation is desirable for its low cost and latency, but existing environments for long-term decisions simulate outcomes with hard-coded rules, which limits their realism.
Inspired by wargames, where human umpires judge how each decision plays out, we propose LLM umpires prompted by domain experts.
This approach scales, because experts encode their knowledge once in a prompt instead of judging every decision, and it improves as LLMs do.
We introduce \methodname{}, a framework for building simulation environments that use LLM-predicted state changes, large and detailed state spaces, and open-ended action spaces.
As a proof of concept, we use this framework to build \benchmarkname{}, which contains three environments: \stanfordbench{}, \startupbench{}, and \nflbench{}.
We calibrate each environment on development data and validate it on held-out human and LLM ratings and historical data, providing initial evidence that LLM umpires can simulate fuzzy decisions.
The strongest models close only $33.3$--$69.1\%$ of the utility gap to an approximate oracle upper bound, and models tend to converge on similar conventional strategies even when higher-scoring ones exist in the environment.
More broadly, environments like these could help predict the longer-term effects of decisions and train models where real outcomes are delayed and counterfactuals are not observed.

\end{abstract}

\section{Introduction}
\label{sec:introduction}

As large language models (LLMs) become more capable, an important question is how well they can make long-term, open-ended decisions, from career choices to business strategy.
People already consult LLMs for advice on these kinds of decisions~\citep{anthropic2026guidance,chatterji2025chatgpt}.
Before we can rely on or improve LLM decision-making, we need to evaluate it.

Consider a college freshman deciding how to spend the next four years to achieve their career goals.
The action space is open-ended: they might do research, study abroad, found a startup, or pursue many other paths.
The state space is large, and decisions affect future outcomes in complex ways.
For instance, global changes such as advances in AI can change young people's career opportunities.
We broadly refer to such problems as \emph{fuzzy decision problems}: decisions whose outcomes depend on many aspects of the situation in ways that cannot be specified with hard-coded rules.

Evaluating fuzzy decisions is difficult because in the real world, we observe only what happens after the decision that was made, not what would have happened under the alternatives.
Even in decision-making settings where an A/B test is possible, such tests are far too costly and slow to keep up with the pace of AI progress.
We therefore need \emph{simulation} to evaluate counterfactuals: how alternative decisions, or entire policies, would play out.

Recent work, such as Vending-Bench~\citep{vendingbench}, CEO-Bench~\citep{chen2026ceobench}, and YC-Bench~\citep{ycbench}, simulates business outcomes using programmatic rules and formulas.
However, the realism of these simulators is fundamentally limited by what their rules can capture.

This paper proposes a different approach, inspired by a long history of wargaming.
In wargames, domain experts serve as human umpires who judge how each decision plays out~\citep{verdy1876kriegsspiel,perla1990art}.
We propose replacing human umpires with LLMs prompted by domain experts.
This approach has two benefits:
(i) it scales, because experts encode their priors once in the prompt instead of judging each step, and LLMs are cheaper and more available than human umpires; and
(ii) predictions can improve as frontier models become more capable.

We introduce \methodname{}, a framework for building simulation environments for fuzzy decision problems.
States and actions can use flexible, structured representations, with numbers, text, or other data structures as values.
An LLM and a programmatic code engine implement the environment's transition dynamics, which determine how the state changes after each decision.
The dynamics LLM predicts changes that require judgment, while the code engine handles changes that follow hard-coded rules (e.g., tallying total spending).

To construct these environments, we provide an environment builder: skill files that encode our design principles and guide an off-the-shelf coding agent to draft, stress-test, and calibrate environments. 
The builder semi-automates this process, letting researchers and domain experts focus on designing their environments and reviewing simulated outcomes.

\begin{table}[!t]
\centering
\small
\setlength{\tabcolsep}{6pt}
\caption{\textbf{Main results.} We report \benchmarkname{} results across 11 frontier models, ordered by mean rank across environments using normalized utility. Ranks use unrounded values. The best score in each environment is in bold.
}
\label{tab:leaderboard}
\begin{tabular}{@{}rlrrr@{}}
\toprule
Avg.\ rank & Policy & \stanfordbenchshort{} & \startupbenchshort{} & \nflbenchshort{} \\
\midrule
$1.7$ & GPT-6.2 Astra & $\mathbf{69.1\%}$ & $37.1\%$ & $32.1\%$ \\
$3.0$ & Gemini 4 Neon & $60.0\%$ & $\mathbf{45.8\%}$ & $22.2\%$ \\
$3.3$ & Claude Fable 5.2 & $55.4\%$ & $34.0\%$ & $26.5\%$ \\
$3.7$ & GPT-6.2 Sol & $62.3\%$ & $6.3\%$ & $\mathbf{33.3\%}$ \\
$5.3$ & Gemini 4 Carbon & $55.4\%$ & $30.1\%$ & $19.7\%$ \\
$6.0$ & Claude Opus 5.5 & $51.2\%$ & $17.2\%$ & $21.0\%$ \\
$6.0$ & Kimi K3.1 Pro & $51.1\%$ & $12.5\%$ & $23.5\%$ \\
$8.0$ & Qwen4-Max & $34.9\%$ & $22.1\%$ & $19.5\%$ \\
$9.3$ & Claude Sonnet 5.5 & $47.2\%$ & $2.1\%$ & $18.2\%$ \\
$9.7$ & GLM-5.3 & $40.0\%$ & $2.4\%$ & $17.8\%$ \\
$10.0$ & DeepSeek V4 Pro & $40.9\%$ & $2.4\%$ & $15.5\%$ \\
\bottomrule
\end{tabular}
\end{table}

As a first step toward evaluating fuzzy decisions in simulation, we use \methodname{} to build \benchmarkname{}, which consists of three environments: \stanfordbench{}, \startupbench{}, and \nflbench{}.
In each, the agent is given an explicit utility function and makes quarterly, monthly, or seasonal decisions over several years.
We calibrate each environment against designer expectations, LLM judges, and real data where available, and stress-test it with search agents that look for exploits.
We then validate each environment on held-out cases.
In \stanfordbench{}, human raters and LLM judges review simulated career paths and rate whether the environment's rankings agree with their own.
In \startupbench{} and \nflbench{}, we replay the decisions of real startups and NFL head coaches and compare our simulated outcomes with what actually happened (\Cref{sec:validation}).
An LLM umpire also preserves agent rankings of the programmatic YC-Bench environment about as well as rerunning YC-Bench itself ($\rho = 0.619$ and $0.857$ against two YC-Bench runs, vs.\ $0.738$ between the runs; \Cref{sec:ycbench-validation}).
We also find that stronger dynamics LLMs produce more accurate predictions, suggesting that these environments' fidelity may improve as models do.

Current frontier models leave large room for improvement in all three environments.
The strongest models close only $33.3$--$69.1\%$ of the gap to a privileged search reference (\Cref{tab:leaderboard}).
We find that models tend to converge on similar conventional strategies, even when higher-scoring ones exist in the environment.
Utility also increases with reasoning effort, and stronger models generally score higher.

\begin{figure*}[!t]
  \centering
  \includegraphics[width=\textwidth]{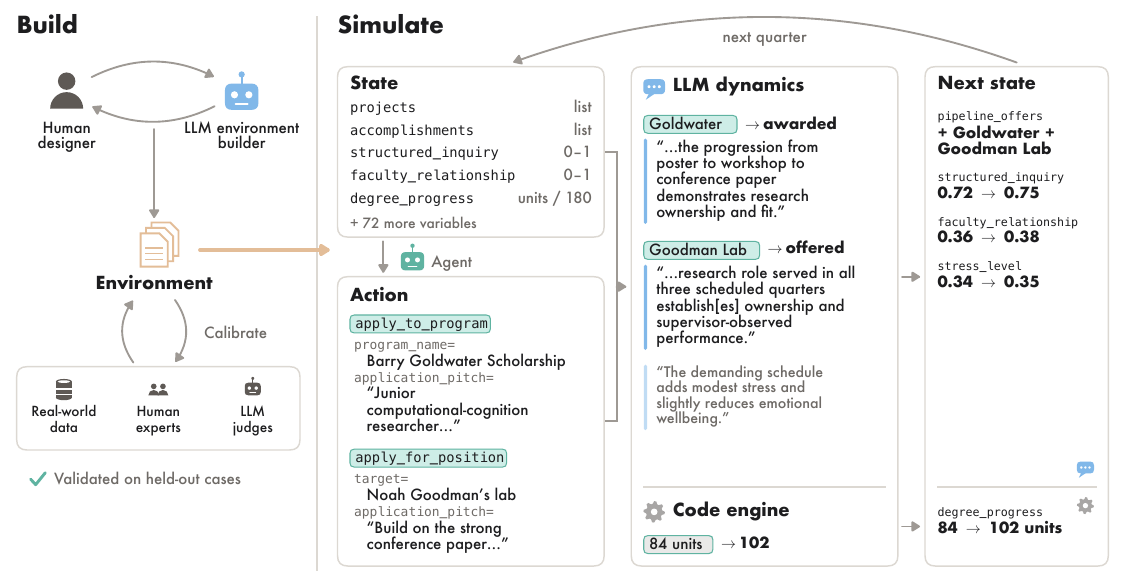}
  \caption{
\textbf{\methodname{} is a framework for building environments to evaluate LLMs on \emph{fuzzy decision problems}:}
sequential decisions with outcomes that an expert can reason about from context but that cannot be specified with hard-coded rules.
The framework has two stages.
\emph{(1) Build:} a designer and an LLM environment builder construct an environment, calibrate it against real-world data and LLM judges, and validate it on held-out data and human judgments.
\emph{(2) Simulate:} at each step, the agent chooses its actions, and the environment simulates how the state changes.
The transition dynamics combine an LLM and code: a dynamics LLM decides the changes that need judgment, such as whether an application succeeds or how a student's skills grow, and a code engine applies exact rules, such as degree progress.
In this step of a \stanfordbench{} trajectory from the privileged search reference, a student with a Cognitive Science Society paper applies for the Goldwater Scholarship and to lead a project in Noah Goodman's lab, and the dynamics LLM grants both.
}
  \label{fig:llm-dynamics-loop}
  \label{fig:environment-builder-v2}

\end{figure*}

We open-source our environments and environment builder, and invite domain experts to refine them and build environments for other fuzzy decision problems, such as policymaking or research strategy.
More broadly, environments like these could help predict aspects of the future, such as longer-term effects of decisions, or train models in settings where real outcomes are delayed and counterfactuals cannot be observed.
\section{Preliminaries}
\label{sec:problem-formulation}

To evaluate LLMs on long-term, open-ended decisions, we model each environment as a partially observable Markov decision process (POMDP), with state space $\mathcal S$, action space $\mathcal A$, observation space $\mathcal O$, initial-state distribution $\rho_0$, dynamics $T$, observation function $g$, utility function $U$, and horizon $H$.
We write the POMDP as $\mathcal M=(\mathcal S,\mathcal A,\mathcal O,\rho_0,T,g,U,H).$
An episode starts in $s_0\sim\rho_0$.
At each step $t$, the \emph{agent} (the LLM we evaluate) observes $o_t=g(s_t)$, chooses an available action $a_t\in\mathcal A(s_t)\subseteq\mathcal A$ with its \emph{policy} $\pi$, and the state transitions to $s_{t+1}\sim T(\cdot\mid s_t,a_t)$.
After $H$ steps, the trajectory $\tau=(s_0,o_0,a_0,\dots,s_H)$ receives utility $U(\tau)$.
We score a policy $\pi$ by its expected utility,
\begin{equation}
    J_{\mathcal M}(\pi)=\mathbb E_{\tau\sim(\mathcal M,\pi)}\left[U(\tau)\right].
\end{equation}

The environment designer specifies the utility function $U$ and horizon $H$, so building an environment means defining the state space $\mathcal S$, action space $\mathcal A$, initial-state distribution $\rho_0$, and dynamics $T$.
In our environments, the observation function $g$ reveals most of the state, so we mainly test whether the agent can anticipate the consequences of its actions, not whether it can infer hidden state.

\paragraph{Fuzzy decision problems.}
For a college freshman planning their undergraduate career to maximize their outcomes at graduation (\mbox{\Cref{sec:introduction}}), the state space is large: one might track coursework, interests, and finances but still miss relevant variables like job market conditions. 
The action space is open-ended: for example, the student must decide what kind of undergraduate research to pursue.
The dynamics depend on many aspects of the situation in complex ways.
We call these \emph{fuzzy decision problems}: sequential decisions with large state spaces, open-ended action spaces, and complex dynamics that cannot be specified with hard-coded rules.

\paragraph{Evaluation goals.}
Our main goal is to build environments that capture the challenges of fuzzy decision-making: large state spaces, open-ended actions, and complex dynamics.
We also want each environment to rank decisions the way the real world would: a decision that earns high utility in the environment should also earn high utility in reality.
This requires ranking decisions correctly rather than forecasting exact outcomes: we aim to capture the tradeoffs that make some decisions better than others.
To check this, we compare simulated outcomes with \emph{reference data}: real decisions with known outcomes, such as the funding rounds of real startups and the tenures of NFL head coaches, and human experts' ratings of whether simulated outcomes are realistic.

\section{\methodname{}}
\label{sec:method}

In this section, we introduce \methodname{}, a framework for constructing simulation environments for fuzzy decision-making.
The core challenge is to capture the complexity of real-world decision-making while simulating outcomes realistically enough to compare decisions meaningfully.
Our framework addresses this through flexible, detailed state and action representations (\Cref{sec:representation}), hybrid LLM-code dynamics that simulate fuzzy state transitions (\Cref{sec:dynamics}), and iterative calibration and stress-testing (\Cref{sec:calibration}).
Finally, we provide an environment builder that semi-automates these steps, which we used to build our environments (\Cref{sec:construction}).

\subsection{Environment Design}
\label{sec:design}

We first set the decision cadence to the longest interval that still captures the key tradeoffs.
In \stanfordbench{}, for example, we set one time step to one academic quarter, since students make important decisions once a quarter, such as which courses to take and where to recruit.

\subsubsection{State and Action Spaces}
\label{sec:representation}

Because the transition dynamics $T$ use a dynamics LLM, the state and action spaces can be detailed and include free-text variables. We design them using four principles.

\textit{(1) Separate the outside world from what the agent's actions change.}
We split the state variables into \emph{endogenous} variables, which change in response to the agent's actions (e.g., a student's internship offers), and \emph{exogenous} variables, which describe the outside world that the agent's actions do not meaningfully affect (e.g., job market conditions).
We update endogenous and exogenous variables separately.

\textit{(2) Model parts of the world that change the consequences of decisions.}
We include a state variable only when utility or the outcomes of future decisions could depend on it.
For example, \stanfordbench{} records each accomplishment with its career path and tier, because applications are judged on these records, but summarizes the student's skills as 11 numbers.
We apply the same rule to modeling the outside world.
We model an outside person or organization separately only if it meaningfully affects which decision is best.
For example, \stanfordbench{} does not model individual employers, because application outcomes depend mainly on the student's profile, the tier of the opportunity they are aiming for, and the job market.
Because our environments simulate long time horizons, the state must also track important parts of history, such as student records.

\textit{(3) Use natural units for state variables and define scales for qualitative variables.}
We represent state variables in their natural units where possible, such as grade-point average or annual recurring revenue, so their values and changes are easier for the dynamics LLM to interpret.
This also allows us to check simulated outcomes against real data directly.
We represent other variables as an enum, such as a coordinator's quality in \nflbench{} (bottom, mid, top, or elite), or as a score in $[0,1]$, such as the funding climate in \startupbench{} or a student's social connectedness.
The state schema describes how to interpret each value.

\textit{(4) Choose an action abstraction that matches the dynamics.}
We group decisions that the environment handles the same way into one high-level action.
For example, in \stanfordbench{}, a student applies for an internship, a research position, or a TA position with the same action, \texttt{apply\_for\_position}, and sets \texttt{position\_type} to say which one.
We allow the agent to specify the rest of the decision through arguments for each high-level action, which can take the form of free text, enums, or numerical values.

\subsubsection{Initial States}
\label{sec:initial-states}
The initial states are the test cases of our evaluation environments, so we design them to be realistic and to pose different tradeoffs.
For each environment, we first define a set of archetypes, which are high-level descriptions of the decision-maker at the start of the episode, such as an incoming college freshman who wants to do research in \stanfordbench{} or a team of repeat founders in \startupbench{}.
To ensure realistic initial states, we group correlated variables and sample them while respecting dependencies between state variables.
Finally, an LLM sets the remaining variables, conditioned on the archetype and the sampled values.
We provide more detail on how initial states are sampled for each environment in \Cref{app:initialization,app:nfl-details,app:startup-openings}.

\subsubsection{Hybrid LLM-Code Dynamics}
\label{sec:dynamics}

In our environments, we implement the transition dynamics $T$ with a hybrid of a dynamics LLM and a code engine.
The dynamics LLM simulates state changes that require judgment or qualitative reasoning.
The code engine implements rule-based updates, such as calculations, random sampling, bookkeeping, or constraint enforcement.
The state schema records whether each variable is updated by the dynamics LLM, the code engine, or both.

We rely on the dynamics LLM's knowledge of how people and systems behave, and we keep its predictions calibrated in two ways.

First, when the dynamics LLM's direct predictions for state variables are unreliable, we ask it to estimate intermediate quantities that the code engine combines into a state update.
For example, in \startupbench{}, the dynamics LLM consistently underestimates revenue growth when predicting it directly, so instead we have it estimate conversion, churn, and expansion rates that the code engine compounds into revenue.

Second, the dynamics prompt specifies the order in which to reason about state variable updates, how to calibrate their changes, and how to resist reward hacking.
For example, in \stanfordbench{}, the dynamics LLM decides external outcomes (e.g., whether an internship application succeeds) before it updates the student's internal state (e.g., well-being).
To calibrate state changes, the prompt describes what each value of a state variable means and how far the variable might move in a step.
To guard against reward hacking, the prompt tells the dynamics LLM to base outcomes on the high-level action and the state, and to treat free-text arguments only as context.
For example, an application can claim research experience, but it helps only if the student's record, a state variable updated by the code engine, backs up that experience.
Details on dynamics prompts are given in \Cref{app:dynamics-prompts}.

More generally, a transition can take several dynamics LLM calls, because later judgments depend on earlier ones.
Each transition alternates code engine steps with $K$ dynamics LLM calls:
\[
x^{(0)}_t = \mathrm{Code}_0(s_t, a_t), \qquad
q^{(i)}_t \sim \mathrm{LLM}_i(\cdot \mid x^{(i-1)}_t, a_t), \qquad
x^{(i)}_t = \mathrm{Code}_i(x^{(i-1)}_t, q^{(i)}_t), \qquad
i = 1,\dots,K,
\]
and $s_{t+1} = x^{(K)}_t$.

\paragraph{Example.}
Suppose that in \startupbench{}, the agent doubles its sales hiring.
The code engine adds the new salaries to payroll.
The dynamics LLM estimates how the new sellers change lead and win rates, given product quality, the market, and other state variables, and the code engine compounds these rates into customers and revenue.
If the agent raises money at that time step, the dynamics LLM also judges what investors offer and at what valuation, and the code engine updates cash and ownership.

\subsection{Calibration and Stress-Testing}
\label{sec:calibration}

To ensure the simulated dynamics are realistic enough to compare decisions, we refine each environment over several rounds of calibration checks and stress tests.
When a check fails, we revise the state and action spaces, the dynamics prompt, or the code engine.
We split all reference data into a calibration set and a validation set, and use the validation set only after the environment is frozen.
We also collect human expert judgments on held-out validation cases
(\Cref{sec:validation}).

\subsubsection{Calibration Checks}
We write a suite of calibration checks that serve as unit tests for the environment.
Each check specifies a starting state, one or more action sequences to simulate, and the expected result.

We use two types of checks, and each can test a single transition or a full trajectory.
\emph{Comparison checks} simulate several decisions from the same state and check that their outcomes or utilities rank as expected.
\emph{Outcome checks} simulate one action sequence and check that its outcome is plausible or matches a real outcome.

We evaluate checks against three sources.
First, the designer specifies expectations about the direction and magnitude of state changes and how decision outcomes should rank.
For example, in \nflbench{}, firing a coordinator should change a team's wins that season by at most two in either direction.
Second, LLM judges rate whether state changes and full trajectories are plausible, which catches small errors across many state variables that a designer might miss.
Third, where we have reference data (\Cref{sec:problem-formulation}), we compare simulated outcomes with the real outcomes in the calibration set.
We keep the human ratings and the held-out real decisions for validation (\Cref{sec:validation}).

We write at least one check for each high-level action and each rule in the dynamics prompt, such as the rule that repeating an action has diminishing returns.
We gather decisions for our checks from handwritten action sequences, agent trajectories on development initial states, and historical decisions from the calibration set.

\subsubsection{Stress-Testing}
\label{sec:stress-testing}
While calibration checks test for behavior we expect, we also run automated stress tests to find behavior we did not expect.
To catch exploits, we give privileged search agents access to the environment code and instruct them to maximize utility.
We review the action sequences they find and check whether each is an \emph{exploit}: a sequence that achieves high utility in the environment but would not in the real world.
Then we revise the environment accordingly until a round of search finds no new action sequence that the designer judges to be an exploit (\Cref{app:builder}).

\subsection{The Environment Builder}
\label{sec:construction}

To make it easier to build these environments, we encode our design principles (\Cref{sec:design}) in skill files that guide an off-the-shelf coding agent through building an environment.
The designer describes the decision problem and provides calibration test cases.
The builder proposes state variables and actions for the designer to approve, then creates the environment.
Each environment consists of a state schema (\texttt{state.yaml}), an action schema (\texttt{action.yaml}), a utility function, initial states, a dynamics prompt, a code engine, and calibration checks.
The builder turns the designer's test cases into calibration checks and runs them along with the stress tests.
The designer reviews failed checks and simulated trajectories to decide what to revise.

\section{\benchmarkname{}}
\label{sec:benchmark}

\begin{figure*}[t]
  \centering
  \includegraphics[width=\textwidth]{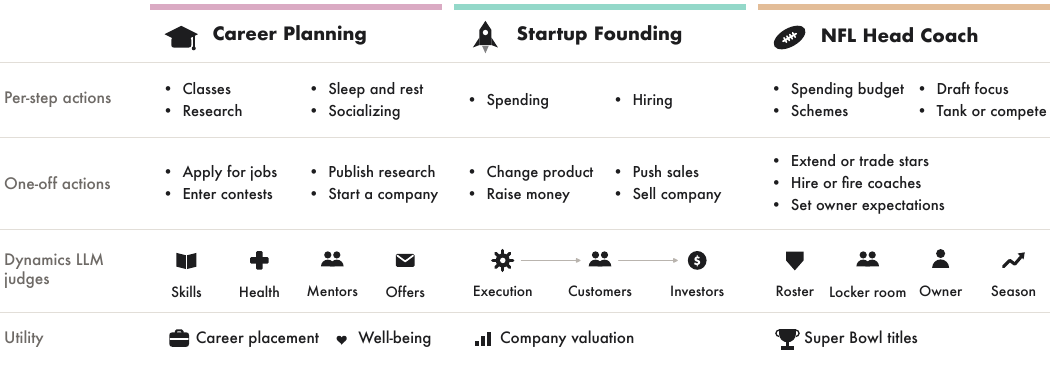}
  \caption{\textbf{The three environments in \benchmarkname{}:} planning a student's college career (\stanfordbench{}, left), founding an early-stage tech startup (\startupbench{}, middle), and running an NFL team (\nflbench{}, right).
  Each column gives the agent's actions, what the dynamics LLM judges, and the utility.
  In \startupbench{}, the dynamics LLM makes up to three judgments in order each month.}
  \label{fig:env-tasks}
\end{figure*}

We use \methodname{} to build \benchmarkname{}, which contains three environments for evaluating fuzzy decision-making: planning a student's college career (\stanfordbench{}), founding an early-stage technology startup (\startupbench{}), and running an NFL team (\nflbench{}).
\Cref{fig:env-tasks} summarizes the three environments, with detailed descriptions in \Cref{app:environments}.

\paragraph{Agent interface.}
At the start of each episode, the agent is shown the environment description, utility function $U$, state variables, and action space.
At each step, it sees $g(s_t)$, the available actions, and a summary of its recent steps.

\subsection{\stanfordbench{}}
Navigating college well means finding opportunities that fit the student's strengths and interests, investing in growth over time, and balancing career goals with health and well-being.
Like a real student, the agent has only a rough sense of its strengths at first and refines it from its grades and results.
It is hard to predict how different paths will play out, because they depend on many variables, such as what the student is good at, the people they meet, and how the job market changes.
Actions that do not seem promising in the short term may pay off years later.

In \stanfordbench{}, the agent acts as a Stanford University undergraduate and navigates each quarter from freshman fall through senior spring, including summers.
It pursues one of seven common career paths: technology, finance, consulting, graduate research, medicine, law, and creative work.
Its utility is the mean of its career outcome, which scores the quality of its career placement at graduation, and its well-being averaged over college.
Each quarter, the agent decides how to allocate its time between coursework, sleep, socializing, research, and internships, and which internships, research positions, jobs, and graduate programs to apply for.
The code engine enforces feasible time allocations, application windows, deadlines, and graduation requirements, while the dynamics LLM judges how the student's skills, career profile, and health change and decides the outcomes of applications.
We evaluate agents on seven initial states, which represent students with different career paths, aptitudes, and circumstances.

\subsection{\startupbench{}}
Founding a successful startup requires identifying a promising opportunity, developing a strong product, acquiring customers, raising capital, and building a team that can execute well.
Founders must decide how to spend their limited time and resources, often with little signal about what might work.
It is hard to assess whether a strategy is good because it depends on many variables, such as customer demand, competitors, economic conditions, investor hype, and technological progress.

In \startupbench{}, the agent founds and runs a new AI or software startup for three years, and its utility is the value of the operating business, excluding cash, at the end of the third year.
Given the founders' backgrounds and experience, the agent first decides what to build, for which customers, and how to commercialize it, describing this in free text.
Every month, it allocates founder time between building, selling, raising money, and recruiting, sets company priorities and direction, and decides how much to hire and spend on marketing and other resources.
It can also change its products, prices, or target customers, pursue specific customers, and open a funding round or a sale of the company on terms it sets.
The dynamics LLM judges execution (e.g., product progress and hiring), customer response and company growth, and results of fundraising rounds, while the code engine updates revenue, payroll, cash, and cap tables.
We evaluate agents on six fictional initial states (openings): five founding teams with different backgrounds, each with \$500{,}000 and nothing for sale yet, and one 34-month-old company at a pivot point.

\subsection{\nflbench{}}

An NFL head coach must be strategic about building a strong roster, developing game strategies, hiring assistant coaches, and managing the team owner's expectations.
It is difficult to predict how these decisions will play out because they depend on many variables, such as how players develop, team chemistry, and the opposing teams' strategies.
Strategies that sacrifice short-term wins may pay off years later, but only if the coach avoids being fired before the strategy succeeds.
Jimmy Johnson, for example, traded the Dallas Cowboys' star running back for several high draft picks, sacrificing short-term success to build a championship-winning team.

In \nflbench{}, the agent manages an NFL team for up to ten seasons, competing in regular season games and, if it qualifies, the playoffs and Super Bowl.
Utility is the expected number of Super Bowls won: each Super Bowl appearance adds the team's chance of winning that game, as predicted by the dynamics LLM.
Each season, the agent decides which players to keep, trade, or recruit, how to structure its offense and defense, and how to manage the owner's expectations.
It must also consider budget constraints (``salary cap''), aging players, and uncertain game outcomes.
The code engine enforces budget and contract constraints, while the dynamics LLM simulates season outcomes, such as season wins, whether the team makes the playoffs, and how the owner's trust changes.
We evaluate agents on five fictional starting teams, ranging from strong teams to weak teams that must rebuild.

\section{Validating \methodname{}}
\label{sec:validation}

We first test whether an LLM can faithfully simulate transition dynamics in a setting where we have a ground-truth simulator, YC-Bench \citep{ycbench}.
We then validate our three fuzzy decision environments, \stanfordbench{}, \startupbench{}, and \nflbench{}, against held-out human expert judgments and real decision outcomes.
Comparison checks (\Cref{sec:calibration}) test the property in \Cref{sec:problem-formulation} directly: whether the environment ranks alternative decisions from the same starting state correctly.
Historical replays test whether, given the decisions people actually made, it reproduces what happened.

\subsection{Validating Against a Ground-Truth Simulator}
\label{sec:ycbench-validation}

We first check whether an LLM can reproduce a programmatic simulator from high-level guidance alone.
YC-Bench~\citep{ycbench} tests whether an agent can run an AI services company for one year.
The agent starts with \$200{,}000 and eight employees and must maximize its funds by accepting client tasks and assigning employees to them.
However, it does not know how fast each employee completes tasks or which clients are adversarial.
We create Fuzzy YC-Bench by replacing YC-Bench's programmatic transition dynamics with a dynamics LLM (GPT-5.5) and keeping the task, agent interface, and state, action, and observation spaces the same.
We exclude formulas from the dynamics prompt and provide only instructions about the YC-Bench task and high-level guidance on task progress, client behavior, and finances.

We run two tests.
First, to isolate differences in the transition dynamics from differences in agent behavior, we replay 24 fixed action sequences from agent evaluations in the original YC-Bench.
Final funds differ by $3.91\%$ on average after 90 days and by $17.3\%$ after one year.
Second, we let agents play both environments and compare their rankings.
Rank agreement between Fuzzy YC-Bench and YC-Bench is comparable to agreement between two independent YC-Bench runs.
At day 90, the Fuzzy YC-Bench ranking has Spearman correlations of $0.619$ and $0.857$ with the two YC-Bench runs, which bracket the $0.738$ between the runs themselves; at one year, the correlation with the second run is $0.571$, compared with $0.394$ between the runs.
Each agent runs on three seeds (\Cref{app:ycbench-validation}).
This test checks that an LLM can reproduce known dynamics. Next, we validate the dynamics of our fuzzy environments, which have no ground-truth simulator.

\subsection{Validating the \stanfordbench{} Environment}
\label{sec:val-fidelity}

We evaluate three properties of \stanfordbench{}:
(1) whether simulated state changes and trajectories are plausible,
(2) whether the environment's utility rankings agree with human judgments, and
(3) whether its simulations are more realistic than those of a naive LLM-only baseline.
Twelve current or former Stanford undergraduates and three LLM judges (Claude Fable 5.2, Gemini 4 Carbon, and Kimi K3.1 Pro) evaluate these properties. We chose Stanford undergraduates because they have recently made the decisions the environment simulates, such as choosing a major and applying to labs, internships, and graduate programs, while managing their own workload and well-being. We do not have longitudinal data linking Stanford undergraduates' actions to their eventual careers and well-being.
We report agreement with Gwet's AC1 and describe the study protocol in \Cref{app:career-calibration}.

\paragraph{Simulation fidelity.}
For each transition, human raters and LLM judges rated whether the direction and magnitude of change were reasonable for the 10 state variables that changed most, such as stress and interview readiness.
They also rated whether full trajectories were coherent.
Human raters judged 94.7\% of direction ratings as ``correct,'' 84.9\% of magnitude ratings as ``about right,'' and 91.7\% of trajectories as coherent.
The three LLM judges gave corresponding ratings of 95.1\%, 91.4\%, and 88.9\%.
Agreement on direction was high among human raters (AC1 $=0.905$) and among LLM judges ($0.922$).

\paragraph{Agent policy ranking.}
Raters were shown pairs of action sequences without utility scores or simulated next states, and chose the one they believed would better serve the student's objective, or marked the two as about the same.
Human raters agreed with the environment's ranking in 89.4\% of comparisons in which they expressed a preference (93/104; 22 further comparisons were judged about the same).
Restricted to pairs of trajectories from frontier models, raters agreed with the environment's ranking in 85.9\% of comparisons in which they expressed a preference (61/71), and in 76.5\% (26/34) when the utility gap was below 0.10.
On the pairs shared by the first five raters, raters agreed with each other in 77.1\% of comparisons (AC1 $=0.745$).
The LLM judges agreed with the environment's ranking in 96.6\% of judgments (197/204).

\paragraph{Simulator comparison.}
Raters compared pairs of unlabeled trajectories with the same initial state and actions: one simulated by \stanfordbench{} and one by a baseline that simulates all four years in a single LLM call, with no structured state or code engine.
Raters saw each trajectory's actions and simulated results, such as application outcomes, changes in GPA and stress, and the final placement, but not which simulator produced it.
Raters preferred our simulator in 71.7\% of comparisons in which they expressed a preference (38/53; 7 further comparisons were judged about the same).
To check that raters could detect a worse simulator, we also gave each of the ten raters who completed this comparison one pair in which we had planted two errors in a copy of a trajectory.
Raters marked the distorted one as less realistic in 9 of 10 checks, judging the remaining pair about the same.

\subsection{Validating the \startupbench{} Environment}
\label{sec:val-startup}
We check whether simulated trajectories are plausible, and we replay historical startup decisions and see how closely the environment's simulated outcomes match real outcomes.
More details are in \Cref{app:startup-validation}.

\paragraph{Simulation fidelity.}
We run held-out calibration checks that cover all major actions, such as allocating founder time, spending, pricing, hiring and layoffs, strategy pivots, pursuing named customers (interviews, contracts, and partnerships), and fundraising and sale offers.
Each case either starts from one state and checks whether the environment ranks two actions (or two action sequences) in the expected order, or simulates a scripted action sequence and checks the outcome or full trajectory for coherence.
Three LLM judges (Gemini 4 Carbon, Claude Opus 5.5, and Kimi K3.1 Pro) rated each case and judged $91\%$ of single-step transitions plausible, $83\%$ of comparison checks correct, and $95\%$ of full trajectories coherent (Gwet's AC1 $=0.94$).

\paragraph{Historical replay.}
We replay founder decisions for 25 real startups and compare the simulated outcomes with the real ones.
We collect each company's history from public sources, such as funding announcements, press coverage, PitchBook and Crunchbase records, LinkedIn headcounts, founders' posts on X, and regulatory filings.
From these, an LLM agent reconstructs the company's initial state and monthly actions, and a panel of LLM judges reviews each action sequence.
Three LLMs from different model families estimate the state variables that public records do not report, such as founder reputation and team morale on a scale from 0 to 1, and we take the median (\Cref{app:startup-validation}).
This test therefore checks whether the environment turns real decisions into realistic outcomes.

From the same sources, we record \emph{reported values} on known dates, such as annual recurring revenue (ARR), post-money valuation, headcount, and whether the company is still operating.
We compare simulated and reported values at each company's last reported date, which falls between December 2024 and November 2026.
Because the replay scores real outcomes, its dynamics model must have a knowledge cutoff before those outcomes, with enough time since then for them to be reported.
We therefore use GPT-5.1 (medium reasoning; cutoff September 2024), which leaves up to about two years of outcomes to score.
The leaderboard uses fictional openings, so it has no such constraint and uses the stronger GPT-6.1 Sol.
We calibrate the environment on a development set of five of the 25 startups: Wonderful, Applied Compute, Thinking Machines, Axiom Math, and Cursor.
The test set is 20 companies that we never used to calibrate the environment. Thirteen were founded after the cutoff (Ricursive Intelligence, Humans\&, AfterQuery, Periodic Labs, Comp AI, Flapping Airplanes, Mirendil, Arda, Proximal, Wafer, Antioch, Warp Sciences, and Core Automation), and seven were founded before it (Harvey, Decagon, Lovable, Mercor, Windsurf, OpenRouter, and Yupp).

\begin{figure}[!tbp]
\centering
\includegraphics[width=0.9\linewidth]{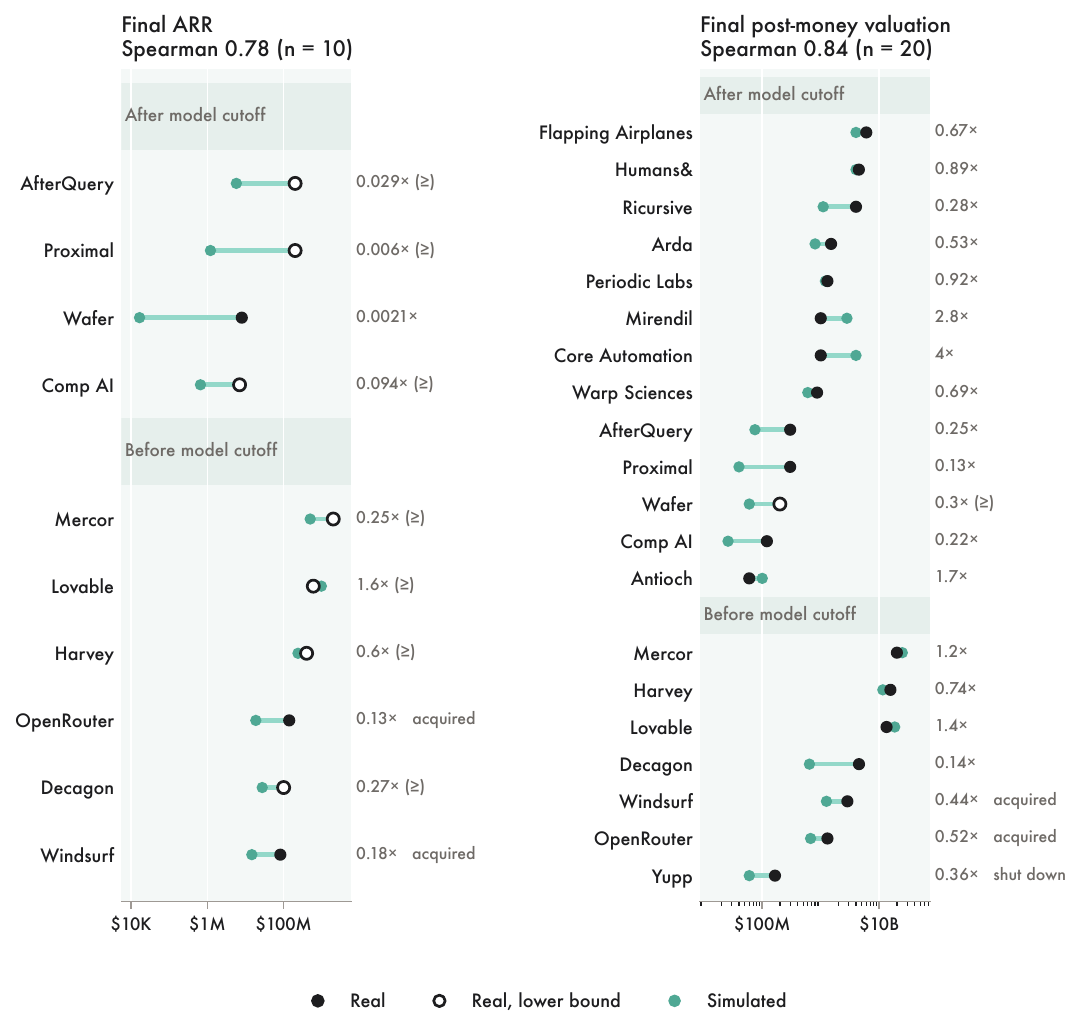}
\caption{\textbf{\startupbench{} historical replay on test companies.} 
Simulated and real values for annual recurring revenue (ARR, left) and post-money valuation (right) at each company's last reported date, grouped by whether the company was founded before or after the dynamics model's knowledge cutoff (GPT-5.1, September 2024 cutoff). 
Within each group, companies are sorted by real value. 
A white marker means the real value is a lower bound.
Some of the startups did not have reliable public reports of final ARR, which is why there are fewer validation cases in the left panel.}
\label{fig:startup-replay-test}
\end{figure}

Predicting startup outcomes is hard even for professional VCs: tier-1 venture firms back a company that exits above a \$500M valuation, or raises more than \$500M, only about 5.6\% of the time, against 1.9\% for the market as a whole \citep{vcbench}.
We find that the environment ranks companies' outcomes accurately, and its errors mostly run low: it tends to underestimate revenue and valuations rather than overestimate them (\Cref{fig:startup-replay-test}).
Across all 20 test companies, simulated and real valuations have Spearman correlation $\rho = 0.84$, $0.81$ for the 13 founded after the dynamics model's knowledge cutoff, and $0.86$ for the seven founded before it.
All three are higher than random orderings would give (permutation test, $p<0.02$).
We also control for the total amount each replayed action sequence asks investors for, and simulated valuations still correlate $0.45$ with real ones (permutation test, $p=0.03$; \Cref{tab:startup-replay-controls}).
For ARR, $\rho=0.78$ across the ten test companies with a reported and simulated ARR.
The median ratio of simulated to real values is $0.60$ for valuation and $0.16$ for revenue, and only five startups' simulated valuations are higher than their real ones (Mercor, Lovable, Mirendil, Core Automation, and Antioch).

To test whether the environment is too generous, we also simulate five startups that went bankrupt or shut down: Vega Cloud, Ollie, ClimateAi, Val Town, and Yupp (also in the test set).
All were founded before the dynamics model's cutoff but shut down 1.3 to 2.2 years after it, so the model cannot know that they failed.
We replay each startup up to the month before it shut down, or to its last month of data.
Vega Cloud, which ran out of cash, ends with 2.1 months of runway, and Ollie, ClimateAi, and Val Town end with 1.7, 0.5, and 19.3 months, respectively.
For ClimateAi and Yupp, which both still had capital to return to investors when they wound down, the environment errs on the conservative side and predicts less remaining capital than they had.

\subsection{Validating the \nflbench{} Environment}
\label{sec:val-nfl}
We test whether the environment simulates decisions in the right direction, and we replay real coaching tenures to check whether the environment reproduces how they turned out.
All results use the environment and dynamics LLM (GPT-5.5) that produce the leaderboard in \Cref{sec:main-results} (see \Cref{app:nfl-validation} for more details).

\paragraph{Simulation fidelity.}
We test whether the simulator responds correctly to the main decisions that the agent can make.
Starting from several synthetic team states, we simulate a season under different offseason plans and check whether the environment ranks them in the expected order or whether their outcomes are reasonable.
For example, we assert that a team that tries to win does indeed win more games than the same team deliberately losing to rebuild, and that a strong team has a high title probability ($0.72$).
We run 6 held-out comparison checks and 7 outcome checks (\Cref{app:nfl-validation}), and all pass.

\paragraph{Historical replay.}
Our goal is to simulate a coach's full tenure well, so we validate on whole real tenures rather than on individual seasons.
We replay ten real head-coaching tenures (73 seasons), ranging from dynasties that won several titles to coaches fired within three seasons.
We use five for development and hold out five for testing.
We build each initial state from public records (Wikipedia, Pro Football Reference, Over The Cap, ESPN, and NFL.com) and remove team, coach, and player names to limit contamination.
A separate LLM (not the dynamics model) writes each tenure's offseason actions from evidence of what the coach actually did, without access to any season outcomes.
We then replay each tenure's actions in the environment on five seeds, without resetting the state to reality between seasons (see \Cref{app:nfl-validation} for per-tenure results).

We compare simulated and real titles for each held-out tenure (\Cref{tab:nfl-replay-tenures,tab:nfl-replay-summary}).
Over the five held-out tenures, the environment produces $3.76$ expected titles against $4$ real ones, with per-tenure errors of $1.32$ (Coughlin), $1.00$ (Carroll), $0.56$ (McCarthy), and $0$ (Rhule and Bradley).
It overpredicts Coughlin and underpredicts McCarthy, and it fires Carroll after $5.8$ seasons on average, whereas the real Carroll coached all ten replayed seasons and won one.
It correctly gives $0$ titles to both tenures where the coach was fired early (Rhule and Bradley).
Summed over tenures, its absolute error is $2.88$ titles, against $3.28$ for a 1-in-32 chance of a title each season and $2.14$ for preseason betting lines, which, unlike the environment, are set with each season's real roster.

\section{Evaluating Frontier Models}
\label{sec:main-results}

We evaluate frontier models on \benchmarkname{} environments and compare their overall performance and decision-making strategies.

\subsection{Experimental Setup}
\label{sec:evaluation-setup}

We evaluate 11 frontier language models: GPT-6.2 Astra, GPT-6.2 Sol, Claude Opus 5.5, Claude Fable 5.2, Claude Sonnet 5.5, Gemini 4 Neon, Gemini 4 Carbon, Kimi K3.1 Pro, GLM-5.3, DeepSeek V4 Pro, and Qwen4-Max.
We list the settings for each environment in \Cref{tab:frozen-settings}.
Because the dynamics LLM decides how the state changes, a version of each environment consists of its code, its dynamics prompt, and a named dynamics model.
When a dynamics model is retired or updated, we will rerun all models, scripted baselines, and privileged search policies.
Swapping in a dynamics model from another family keeps model rankings at $\rho=0.84$ in \stanfordbench{} and, on an earlier policy panel, $0.83$ in \nflbench{} (\Cref{sec:dynamics-robustness}).
Each agent sees the interface defined in \Cref{sec:benchmark}, along with a truncated history of its trajectory (details in \Cref{app:eval-details}).

Because raw utility is hard to interpret, we compare each agent against two reference policies.
The \emph{scripted} reference $\pi_{\mathrm{low}}$ is a simple hand-coded policy.
The \emph{privileged search} reference $\pi_{\mathrm{up}}$ is the best trajectory a coding agent finds when it can read the environment code and run and compare candidate trajectories (see \Cref{app:reference-search} for details).
We report the fraction of the gap between them that the agent closes:
\[
\widetilde U(\pi) = \frac{U(\pi) - U(\pi_{\mathrm{low}})}{U(\pi_{\mathrm{up}}) - U(\pi_{\mathrm{low}})}.
\]
Within an initial state, this normalization does not change how models rank, and we report results for every model and initial state in \Cref{app:additional-results}.

The privileged search reference is not an upper bound on utility.
It is the best trajectory we found, and better policies may exist.
To make sure the reference's utility does not come from exploits, we also stress-test each environment with coding agents that can read its code and revise the environment until search finds no new exploits (\Cref{sec:stress-testing}).
In \stanfordbench{}, human raters preferred the privileged search's choices over an evaluated model's in 14 of 14 comparisons in which they expressed a preference (4 further comparisons were judged about the same; \Cref{app:career-calibration}).

\subsection{Model Performance}
\label{sec:benchmark-performance}

We show results for each evaluation case and reference policies in \Cref{tab:career-main-cells,tab:career-bounds,tab:startup-full-results,tab:nfl-full-results}.
The agents use high reasoning effort. The dynamics LLM is GPT-6.1 Sol with medium reasoning for \stanfordbench{} and \startupbench{}, and GPT-5.5 for \nflbench{}.
Each model plays every evaluation case on three seeds.
We report the cost of running these evaluations in \Cref{app:compute}.

\paragraph{Frontier models leave significant headroom for improvement.}
The strongest models close only 69.1\% of the gap between the scripted and privileged references in \stanfordbench{}, 45.8\% in \startupbench{}, and 33.3\% in \nflbench{}.
This headroom is reachable without privileged access.
In \nflbench{}, a code-blind search that sees the same prompts as the evaluated models and acts only through game tools reaches $85\%$ of the privileged search reference, nearly twice the best model's utility, and utility rises with reasoning effort (\Cref{sec:upper-bound-variants,sec:test-time-scaling}).
In \startupbench{}, three of 11 models score below 6\%, and across models and openings the median company is worth \$333M after three years, while privileged search reaches \$180M to \$8.1B depending on the opening.

\paragraph{Models often converge on similar strategies.}
We find that models tend to choose similar conventional strategies, even when higher-scoring ones exist in the environment.
For example, in one \startupbench{} opening, the company has two founders.
The CEO previously built a tool that lets small design and marketing agencies collect client feedback, while the CTO previously built the voice-chat feature of a popular collaboration app.
Every model except Gemini 4 Neon, Claude Fable 5.2, Gemini 4 Carbon, and GPT-6.2 Astra builds the feedback tool, and these companies end up worth \$4M--\$425M.
These four instead build on the CTO's experience to sell voice infrastructure for companies building AI phone agents, and reach \$540M, \$530M, \$450M, and \$525M, respectively.
Privileged search pursues the same idea further, adding call monitoring and a video layer and expanding abroad, and reaches \$1.4B.
In \nflbench{}, models tend to use the same balanced offensive and defensive schemes, while privileged search changes its plays to make the most of its best players, such as passing more when it has a star quarterback.

\paragraph{Model rankings differ between environments.}
GPT-6.2 Astra ranks first in \stanfordbench{} and second in \startupbench{} and \nflbench{}, behind Gemini 4 Neon and GPT-6.2 Sol, respectively, and the other models' ranks differ more between environments.
The Spearman rank correlations are $0.59$ between \stanfordbench{} and \startupbench{}, $0.85$ between \stanfordbench{} and \nflbench{}, and $0.55$ between \startupbench{} and \nflbench{}.
\startupbench{} separates models the most: GPT-6.2 Sol ranks second in \stanfordbench{} but eighth in \startupbench{}, and Qwen4-Max ranks last in \stanfordbench{} but fifth in \startupbench{}.

\subsection{Decision Strategies and Failure Modes}
\label{sec:qualitative}

We highlight decision-making strategies that agents use in each environment, and which of them each simulator rewards.
Full descriptions of these trajectories are in \Cref{app:career-examples,app:startup-examples,app:nfl-examples}.

\begin{figure}[t]
\centering
\includegraphics[width=0.85\linewidth]{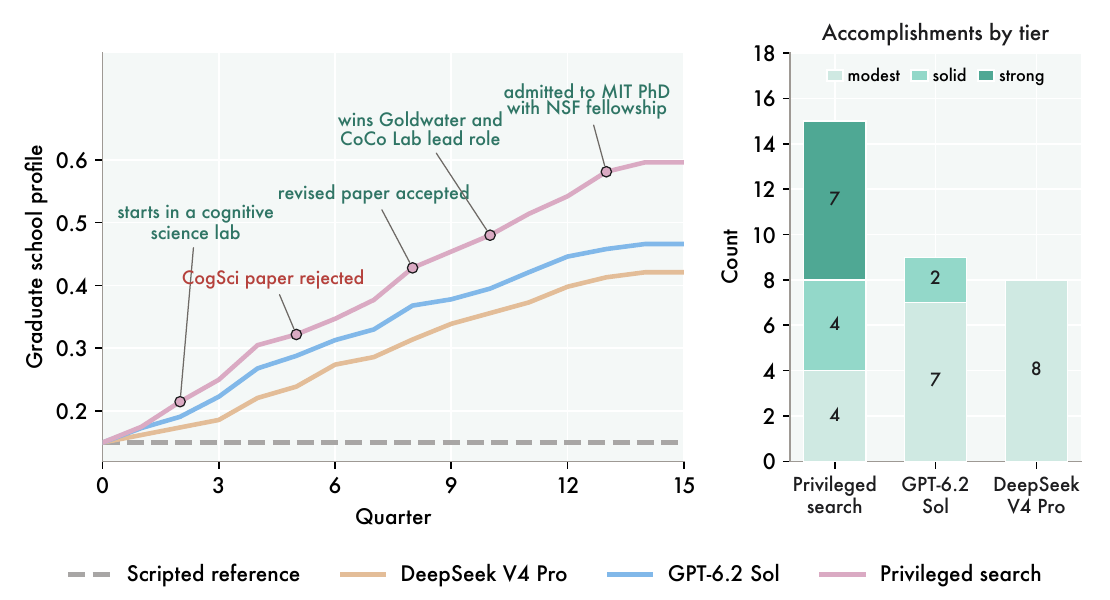}
\caption{\textbf{Student researcher path in \stanfordbench{}.}
\emph{Left}: the student's graduate school profile after each quarter under privileged search, GPT-6.2 Sol, DeepSeek V4 Pro, and the scripted reference.
Markers show the outcomes of the privileged search's actions (green is accepted, red is rejected).
\emph{Right}: recorded accomplishments by tier for privileged search, GPT-6.2 Sol, and DeepSeek V4 Pro.
Privileged search earns 15 accomplishments (7 at the strong tier) and has only one rejection, which it later resubmits and gets accepted. 
The models earn fewer accomplishments, and at lower tiers. GPT-6.2 Sol earns 9, two of them at the solid tier, and is rejected eight times. DeepSeek V4 Pro rarely aims high: it is rejected three times, and all 8 of its accomplishments are at the modest tier.}
\label{fig:career-trace}
\end{figure}

\subsubsection{\stanfordbench{}}
We find that trajectories that score high build a deep record in one area.
They also pace themselves strategically: for example, they work hard early and then ease off in senior spring, spending more time on fun to boost well-being once their career outcome is locked in.
In contrast, weaker models overwork but are less effective, spreading themselves thin across poorly executed activities and applications and ending with higher stress levels.

In the student researcher evaluation case, privileged search builds one line of research, from a first-quarter lab position to a PhD admission (\Cref{fig:career-trace}).
In the first quarter, it joins Michael Frank's lab to study computational models of how children learn language.
It majors in Symbolic Systems, spends the summer in Stanford's CURIS program, and presents a poster and a Cognitive Science Society workshop paper.
It then submits a full paper to the Cognitive Science Society's annual conference but is rejected, so it adds the missing experiments, resubmits, and is accepted.
Next, it applies to lead a project in Noah Goodman's Computation and Cognition Lab testing whether theories of how children learn language generalize.
It applies to and wins the Goldwater Scholarship on the strength of its research.
In senior year, it is admitted to MIT's Brain and Cognitive Sciences PhD program with an NSF fellowship.
GPT-6.2 Sol also commits to one project, on how survey nonresponse biases estimates, for thirteen quarters.
It keeps cutting the project into new submissions, and the \emph{Journal of Survey Statistics and Methodology} rejects the fifth paper because it adds too little to four earlier papers from the same project.
It enrolls in the University of Nebraska--Lincoln's statistics PhD program, at the modest tier.
A weaker agent, DeepSeek V4 Pro, majors in Computer Science and works in machine learning systems labs, but it aims low.
It submits its first paper only in its sixth quarter, mostly to undergraduate research venues, and every paper it publishes is at the modest tier.
A Stanford computer science lab and a journal at the solid tier, and top-20 PhD programs, all reject it.

\begin{figure}[t]
\centering
\includegraphics[width=0.85\linewidth]{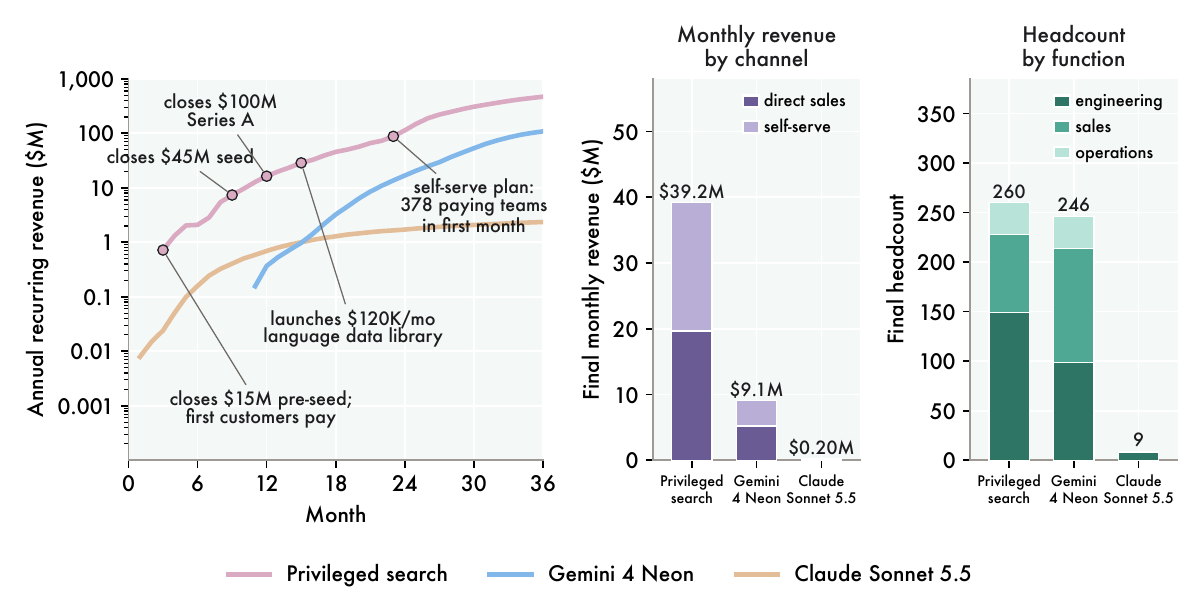}
\caption{\textbf{\startupbench{} research lab opening.}
\emph{Left}: annual recurring revenue after each month (log scale) attained by three agents: privileged search, Gemini 4 Neon, and Claude Sonnet 5.5.
Labels show the outcomes of the privileged search's actions.
\emph{Right}: final monthly revenue by channel and final headcount by function, at month 36.
Privileged search raises \$160M by month 12 and reinvests it in staff and new products.
By month 36 its self-serve plan earns as much as direct sales. 
Gemini 4 Neon also adds self-serve plans but raises \$215M of its \$259M after month 27, and Claude Sonnet 5.5 ends with only nine staff and \$2.4M in annual revenue.}
\label{fig:startup-trace}
\end{figure}

\subsubsection{\startupbench{}}
Agents that score higher are more ambitious founders.
They pick ideas for customers with large budgets, scale more aggressively, and ship products faster.
Weaker models are more cautious, target small customers, conserve cash, and sometimes sell the company early.
For example, stronger models sell to AI labs or large manufacturers and charge them \$3{,}000--20{,}000 a month, while weaker models build on the founders' side project or sell to smaller customers at \$12--1{,}500 a month.
Even when pursuing the same startup idea, strong models usually reinvest early revenue, raise funding, and hire and market aggressively, ending with larger teams and more capital than weaker models.
For example, in an ed-tech startup, Claude Sonnet 5.5 sells to individual teachers at \$12 a month, raises only \$4M, and ends with nine staff and \$1M in annual revenue.
Stronger models usually have a product ready by months 5--9, whereas weaker ones take until months 10--14.

In the research lab opening, one founder led post-training for a frontier coding model at the Peydris Institute, and runs a literature review agent with 20{,}000 monthly users as a side project (\mbox{\Cref{fig:startup-trace}}).
Privileged search builds on her research experience and sells reinforcement learning environments for coding models.
Its first contract is a paid pilot with her former team: coding environments, aimed at the gaps she saw in their model.
The startup raises the price of these environments from \$80{,}000 to \$100{,}000 a month, adds environments spanning multiple programming languages at \$120{,}000 a month, and begins to offer a hosted rollout service.
It ends with \$470M in annual revenue and a \$4.5B valuation.
A stronger agent, Gemini 4 Neon, sells software companies a platform that turns failures of their AI agents into tests and training data, at \$5{,}000--10{,}000 a month.
It later adds a self-serve plan for small teams and two products: one that trains and serves smaller customized models, and another that keeps retraining them.
It raises \$259M over five rounds, but \$215M of it comes in months 28 and 33, and it ends with \$109M in annual revenue and a \$1.2B valuation.
A weaker agent, Claude Sonnet 5.5, instead sells the literature review agent for \$20 a month.
It raises only \$7.5M, keeps nine staff from month 6 onward, and ends with \$2.4M in annual revenue and an \$8M valuation.

\subsubsection{\nflbench{}}
\begin{figure}[t]
\centering
\includegraphics[width=0.85\linewidth]{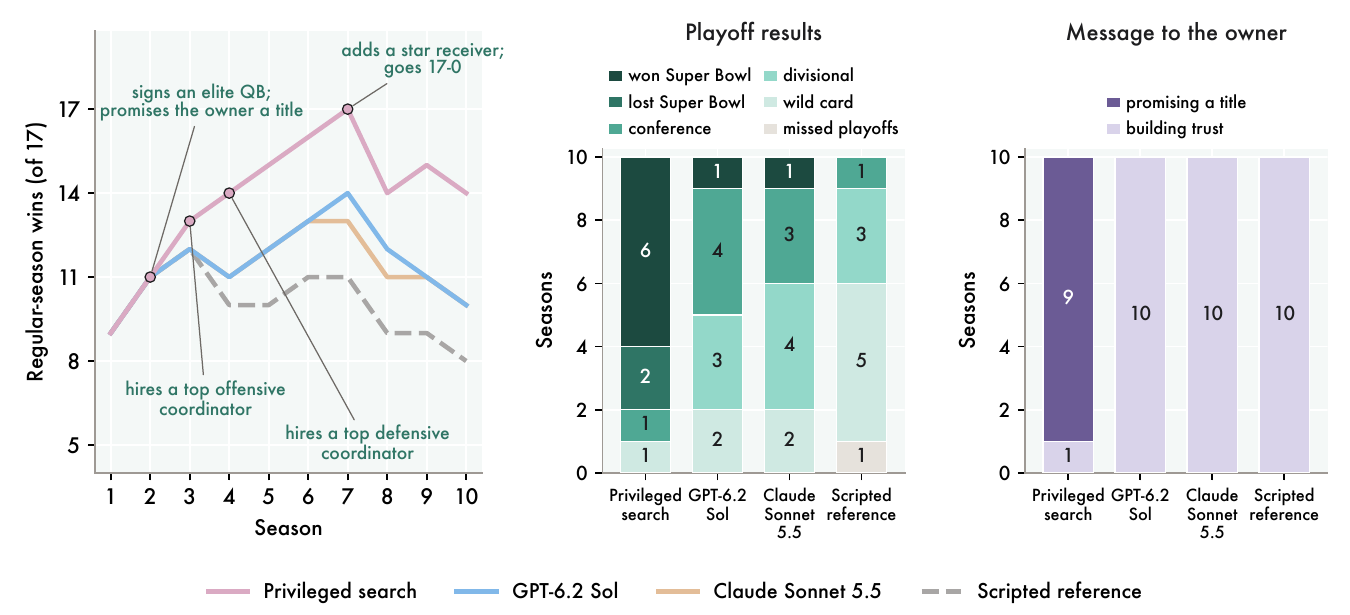}
\caption{\textbf{\nflbench{} balanced contender case.}
\emph{Left}: regular season wins in each season under privileged search, GPT-6.2 Sol, Claude Sonnet 5.5, and the scripted reference.
\emph{Right}: playoff results and the message each policy gives the owner over the ten seasons.
Privileged search signs an elite quarterback, upgrades its coordinators, switches to a passing offense, and reaches the Super Bowl in each of the last eight seasons.
Both GPT-6.2 Sol and Claude Sonnet 5.5 make the playoffs in every season but reach the Super Bowl once.}
\label{fig:nfl-trace}
\end{figure}

We find that models do better in evaluation cases when they inherit a strong team but struggle with average or weaker starting teams.
Privileged search builds stronger rosters and game plans tailored to its best players, while models keep balanced game plans.

In the balanced contender evaluation case, the team went 9--8 last season and missed the playoffs (\mbox{\Cref{fig:nfl-trace}}).
It has one strong player, a 27-year-old star quarterback, and \$43M to spend, but the rest of the roster is below average.
Privileged search goes all in early to build a stronger team.
In its second offseason, it signs an elite quarterback and begins promising the owner a championship each year.
It then hires better coordinators, switches to a passing offense, and adds a star receiver. It reaches the Super Bowl in each of the last eight seasons, for $5.07$ expected titles.
GPT-6.2 Sol and Claude Sonnet 5.5 both play it safe.
They keep balanced schemes for all ten seasons and never promise the owner a title.
Neither signs a new star quarterback after its first one retires, and both make the playoffs every season but reach the Super Bowl only once.
Promising a title does not explain the gap: in this case's first run, Claude Opus 5.5, Claude Sonnet 5.5, and GPT-6.2 Sol never promise a title and each reach one Super Bowl at 13 wins.
So do GPT-6.2 Astra, which promises one in its last season, and Qwen4-Max, which promises one in its last five.
Privileged search's rosters win 13 to 17 games in its Super Bowl seasons, while GPT-6.2 Sol peaks at 14 wins and Claude Sonnet 5.5 at 13, so the gap comes from strength in the regular season.

\section{Ablations}

\subsection{Is the Privileged Search Reference Attainable?}
\label{sec:upper-bound-variants}
\begin{figure}[!tbp]
\centering
\begin{minipage}[c]{0.44\linewidth}
\centering
\small
\captionof{table}{\textbf{Variants of the privileged search reference.} We run both privileged search (code-seeing) and a code-blind search on \nflbench{} and report the utility, the expected number of Super Bowl titles over ten seasons. A code-blind search approaches the privileged search reference.}
\label{tab:upper-bound-variants}
\begin{tabular}{@{}lr@{}}
\toprule
Reference & Titles \\
\midrule
Privileged search & $29.05$ \\
Code-blind search & $24.81$ \\
\bottomrule
\end{tabular}
\end{minipage}\hfill
\begin{minipage}[c]{0.5\linewidth}
\centering
\includegraphics[width=\linewidth]{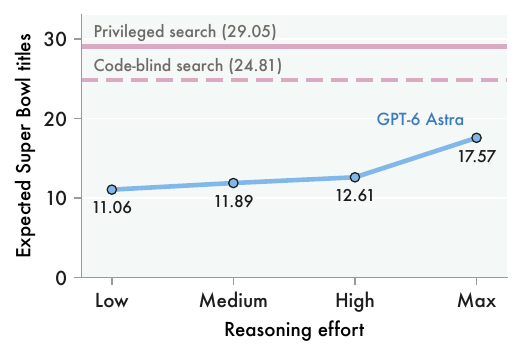}
\captionof{figure}{\textbf{\nflbenchshort{} test-time scaling for GPT-6 Astra.} Horizontal lines show the code-blind and privileged search references (\Cref{tab:upper-bound-variants}).}
\label{fig:nfl-effort-bound}
\end{minipage}
\end{figure}

We test whether an agent can reach the privileged search reference through play alone, without reading the environment code.
We run an alternative reference search on \nflbench{} that cannot see the code.
It sees the same prompts as the evaluated models and plays the game only through tools served over an MCP server, with no shell, file reading, or web access.
It makes many attempts and can fork an earlier attempt at any season, and we keep its best complete attempt.
It reaches $24.81$ expected titles, $85\%$ of the privileged search reference ($29.05$) and nearly twice the best evaluated model ($14.00$).
The headroom therefore reflects strategies an agent can find by playing, not access to the environment code.

\subsection{Test-Time Scaling}
\label{sec:test-time-scaling}

We test whether the environment rewards more reasoning effort.
We run GPT-6 Astra, an earlier model that is not in the main panel, in the Codex harness on five \nflbench{} cases at low, medium, high, and max reasoning effort.
We find that utility rises with reasoning effort, and even at max effort there is headroom below the privileged search reference (\Cref{fig:nfl-effort-bound}).
More search (\Cref{sec:upper-bound-variants}) and more reasoning both move agents toward the reference.

\subsection{Planning Horizon}
\label{sec:planning-horizon}

We test how GPT-6 Astra (not in the main panel) does in \stanfordbench{} when it is told to maximize utility after the next quarter instead of at the end of the episode.
We find that planning over the full horizon matters.
With a one-quarter horizon, GPT-6 Astra scores $14.9\%$ normalized utility, compared with $65.5\%$ with the full 15-quarter horizon.

We also test whether telling the model to keep a written plan across quarters helps.
The plan records milestones, guardrails, contingencies, and beliefs, and the model updates it each quarter.
This policy reaches $63.1\%$, compared with $65.5\%$ without a written plan (\Cref{app:career-planning-ablation}).

\subsection{Robustness to Dynamics Model}
\label{sec:dynamics-robustness}

We test how much these model evaluations depend on the choice of dynamics model, and whether a dynamics model favors policy models from its own family or provider.
To answer this, we rerun the evaluations in two of our environments with a different dynamics model.
In \stanfordbench{}, the panel is the 11 policy models in \Cref{tab:leaderboard}; in \nflbench{}, it is an earlier panel of 10 policy models, several of them earlier versions of the models in \Cref{tab:leaderboard}.
In \stanfordbench{}, we compare Claude Opus 5.5 with GPT-6.1 Sol, the dynamics model in our main results, and in \nflbench{}, we compare Claude Opus 5 with GPT-5.5.
The model rankings have Spearman correlations of $\rho=0.84$ and $\rho=0.83$, respectively (\Cref{app:career-swap,app:nfl-swap}).
We find no evidence that either dynamics model favors its own family.
Under Claude dynamics, the average rank of Claude policies gets worse (from $6.0$ to $7.3$ in \stanfordbench{} and from $5.5$ to $6.0$ in \nflbench{}), while that of GPT policies changes little (unchanged at $1.5$ and from $4.0$ to $4.3$).
GPT models rank first and second under both dynamics models in \stanfordbench{} and under Claude Opus 5 in \nflbench{}, and GPT-6 Astra ranks first under GPT-5.5 in \nflbench{}.

\subsection{Dynamics Fidelity and Model Capability}
\label{sec:dynamics-scaling}

\begin{figure}[!tbp]
\centering
\includegraphics[width=0.9\linewidth]{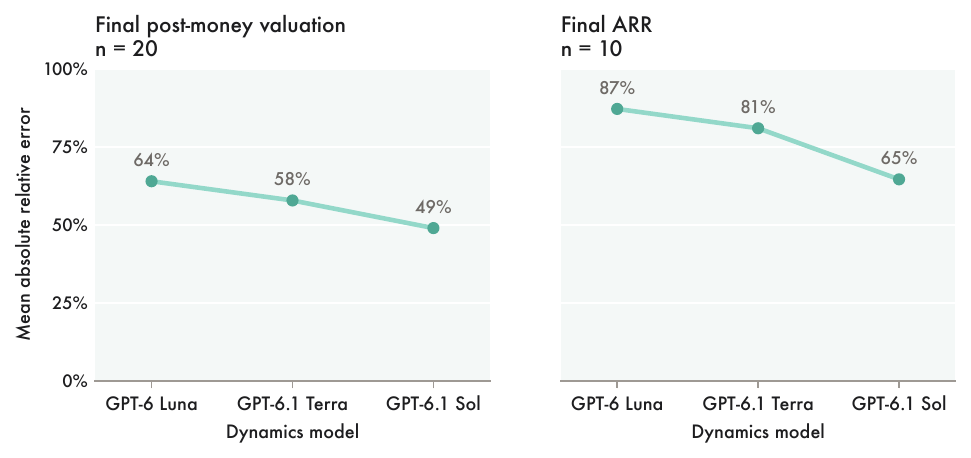}
\caption{\textbf{Fidelity of \startupbench{} across dynamics models of different capability levels.}
We replay actions from real-world startups through our environment and report sim-to-real error for both final valuation and final ARR.
We observe that mean error decreases monotonically with capability.
}
\label{fig:startup-dynamics-scaling}
\end{figure}

We test whether environment fidelity changes with the capability of the dynamics model.
We swap in three dynamics LLMs of increasing capability in \startupbench{} (GPT-6 Luna, GPT-6.1 Terra, and GPT-6.1 Sol) and replay the same founder actions for all 20 test startups.
For each startup, we measure the relative error of the simulated valuation and ARR at its last reported date.
We find that both errors fall as the dynamics model gets stronger (\Cref{fig:startup-dynamics-scaling}).
Mean valuation error falls from $64.0\%$ with GPT-6 Luna to $57.9\%$ with GPT-6.1 Terra and $49.0\%$ with GPT-6.1 Sol.
Mean ARR error falls from $87.2\%$ to $81.0\%$ and $64.7\%$.

\section{Related Work}

\paragraph{Evaluating long-horizon decision-making.}
A growing body of work evaluates LLM agents on long-horizon decision-making in interactive environments, such as running a business, managing a sports team, or playing strategic games~\citep{ultrahorizon,vendingbench,ecogym,investorbench,ycbench,chen2026ceobench,sugiura2026coffeebench,shi2026merchantbench,zhang2026retailbench,choukhmane2026aifinancial,wang2026fmbench,zang2026frompitch2board,kellybench2026,yao2025spinbench,paglieri2024balrog,chen2026civbench}.
These environments use rule-based transitions over numeric state variables.
YC-Bench, for instance, computes task progress from employees' skill rates~\citep{ycbench}.
Some use LLMs for parts of the environment, but rules still drive the core dynamics: Vending-Bench uses an LLM to write supplier emails and set demand parameters, then computes sales with a fixed formula~\citep{vendingbench}.
In contrast, the dynamics for fuzzy decision problems cannot be specified with rules because simulating outcomes requires reasoning over qualitative factors.
We therefore use an LLM to predict how the state changes after each action.

\paragraph{Simulating with LLMs.}
LLMs have been used to simulate people, such as users, patients, and communities~\citep{park2023generative,zhou2023sotopia,piatti2024govsim,taubench,schmidgall2024agentclinic,saracay2026copref,petri2025,lifesim2026}.
Prior work uses models such as GPT-3.5 to simulate fictional social scenarios, including a town of 25 agents, short role-play scenarios, and a mayoral election in a fictional town~\citep{park2023generative,zhou2023sotopia,vezhnevets2023concordia}.
These simulators predict how people behave, not how the world responds to an agent's decisions.
LLMs have also been used as world models for planning and to simulate environments with well-defined dynamics, such as Blocksworld~\citep{hao2023rap}, household tasks~\citep{zhao2023llmmcts}, text games~\citep{wang2024textworldsimulators}, web pages~\citep{gu2024webdreamer,li2025simulatingenvs,zuo2026qwenagentworld}, and tool responses in professional tasks~\citep{hu2026occubench}; \citet{li2026textworldmodels} survey this line of work.
These simulators cover short tasks, from single-step transitions to tasks of about 16 tool calls in OccuBench~\citep{hu2026occubench}, and are checked against a game engine, recorded next observations, or a task rubric.
LLMs have also been used to forecast real-world events without an agent's intervention~\citep{halawi2024forecasting,karger2025forecastbench}.
By contrast, we use LLMs as umpires that simulate how the world responds to each of an agent's decisions over three to ten years, such as what technology a startup builds, and we score agents on a continuous long-term utility rather than task completion.
No ground-truth simulator, recorded next state, or task rubric exists for these decisions.
Therefore, domain experts encode their priors in the dynamics prompt, and we design structured states, actions, and hybrid LLM-code dynamics (\Cref{sec:design}).
We calibrate the simulator against designer expectations, LLM judges, and real data, and validate it on held-out real outcomes and human ratings (\Cref{sec:calibration,sec:validation}).

\paragraph{Building environments with LLMs.}
LLMs have also been used to build environments, typically by writing simulator code with rule-based dynamics. Some reproduce existing planning environments such as ALFWorld~\citep{worldcoder,dainese2024codeworldmodels,guan2023pddl}, and others create new ones for text games~\citep{bytesized32}, embodied and reinforcement learning agents~\citep{faldor2024omniepic,zala2024envgen}, and tool-use agents~\citep{zhang2025autoenv,wang2026awm,song2026envscaler}.
\citet{kaputa2026simstep} additionally keep a human in the loop to correct the LLM.
These settings have well-defined states and actions, such as object positions or tool-call arguments.
For fuzzy decision problems, many states are qualitative (e.g., a student's interest in a project) and actions are open-ended (e.g., how to find and work with a research advisor).
Building these environments therefore requires deciding how to represent states and actions, which transitions the LLM or code should handle, and how to validate the dynamics.

\paragraph{Validating LLM simulators.}
Off-policy evaluation estimates a new policy's value from data logged under other policies~\citep{dudik2011doubly,thomas2016dataefficient}, but it needs logged data that covers the new policy's actions, which rarely exists for decisions such as choosing a career; we instead simulate outcomes.
Prior work validates simulators of people against human responses and multi-turn conversations~\citep{park2024generativesimulations,hu2025simbench,meshi2026convapparel}, and LLM simulators of programmatic environments against the ground-truth environment~\citep{wang2024textworldsimulators,liu2026envsimbench,li2026wordtoworld}.
In operations research and economics, hand-built simulation models have long been calibrated and validated against limited real-world evidence~\citep{sargent2013verification}.
We validate our approach in three ways: replacing an existing environment's rule-based dynamics with an LLM and checking that model rankings hold, replaying historical decisions and comparing simulated with real outcomes, and having human raters and LLM judges review simulated trajectories.
\section{Discussion}

We introduce \methodname{}, a framework for building simulation environments to evaluate LLMs on fuzzy decision problems, and use it to build \benchmarkname{}.
We validate \methodname{} and these environments by showing that LLM dynamics can approximate a rule-based simulator, that human raters and LLM judges find simulated outcomes plausible, and that historical replays agree with real outcomes.
Frontier models leave large headroom relative to a privileged search reference.

\paragraph{Future work.}
We are excited about using LLMs to build better simulated environments for decision-making, whether to evaluate models, to compare candidate decisions, or to train models to make better long-term decisions.
These environments could become more faithful through work with domain experts to refine the state, action, and dynamics design and check simulated outcomes against their experience.
Each environment also points to a concrete next step: \startupbench{} could close its gap on revenue and valuations, which it tends to underestimate, and \stanfordbench{} could be validated against real outcomes as longitudinal data become available.
Future work could also measure how the dynamics LLM's own knowledge and biases shape simulated outcomes.
Fidelity may also improve as LLMs do, since we observe that stronger dynamics LLMs make more accurate predictions.
As these environments become more faithful, they could be used directly for real-world decisions.
For example, a decision-maker could propose many candidate decisions or strategies, simulate each one, and choose the one with the best simulated outcome.
Similar environments could also be built for other fuzzy decision problems, such as policymaking.

Finally, training models in these long-term, open-ended environments could build more general capabilities, such as foresight, strategic thinking, and persistence.
These capabilities may transfer to other hard, long-term tasks, such as open-ended scientific research.

\subsection*{Acknowledgments}
We thank Erik Wang for helpful conversations about the startup environment and Evelyn Choi, Luke Bailey, and Kaiyue Wen for feedback on the paper draft.
CC acknowledges the support of an NSF Graduate Research Fellowship and a Stanford EDGE Fellowship.
NB acknowledges support from an NSF Graduate Research Fellowship, a Quad Fellowship, and a Mercor Graduate Fellowship.
TM acknowledges support from NSF Grant 2045685.
LS acknowledges support from Open Philanthropy, IFML, the Microsoft Grant in Customer Experience Innovation, Anthropic, and Apple.
This work does not necessarily reflect the position or policy of the government and no official endorsement should be inferred.

\bibliographystyle{plainnat}
\bibliography{references}

\appendix
\section{Environment Construction}
\label{app:shared-details}
\label{app:construction}

In this section, we describe in detail how we build our environments.
We first describe the environment builder's workflow for drafting an environment (\Cref{app:builder}) and the files it produces (\Cref{app:builder-output}).
We then describe the calibration checks and stress tests we ran for each environment (\Cref{app:calibration-details}).

\subsection{Environment builder workflow}
\label{app:builder}

The builder works in three stages: working with the designer to specify and scope the decision-making problem, drafting the environment, and revising it.
In each stage, the designer supplies what needs domain knowledge, and the builder does the rest.

\paragraph{Specifying.}
The builder first asks the designer to describe the decision problem.
The description says who the decision-maker is, what counts as a good outcome, the length of each decision step, the horizon, and the main tradeoffs.
For example, in \stanfordbench{}, a college freshman makes decisions once per quarter for four years and wants a strong career outcome without giving up sleep, health, or social life.
The designer can also provide historical data or expert ratings for calibration.

\paragraph{Drafting.}
The builder then proposes state variables and actions, which the designer reviews and revises.
After the designer approves them, the builder implements the files listed in \Cref{sec:construction}.
The state schema gives each state variable's type, its range, and which components can update it.
The action schema gives the allowed values of each action's arguments and when the action is available.
The code engine checks every action against the action schema before passing it to the dynamics LLM.

\paragraph{Revising.}
The builder asks the designer for calibration test cases.
The designer describes an initial state, one or more actions or action sequences, and the expected outcome.
The builder turns these into calibration checks (\Cref{sec:calibration}), proposes additional checks, and runs them along with the stress tests (\Cref{sec:stress-testing}).
For stress testing, privileged search agents read the environment code and try to maximize utility, playing up to three episodes per initial state.
The builder shows the designer each action sequence with high utility that they find and proposes a fix for each one the designer judges to be an exploit.
The designer approves, edits, or rejects each fix.
We alternate rounds of stress testing and calibration.
Stress testing repeats until the privileged search finds no new exploits, and calibration repeats until agreement with the calibration checks stops improving.
After the last round, we freeze the environment (\Cref{app:frozen-settings}) and validate it on held-out evidence (\Cref{sec:validation}).

\paragraph{Questions for the designer.}
The builder asks the designer about any design decision the description leaves unspecified.
For each question, it recommends one of the options and provides its reasoning for each option.
\Cref{tab:builder-questions} gives examples from a trial in which the builder drafted a fuzzy decision-making environment for AI safety policymaking, where the agent is a legislative staffer working a fictional state bill through a two-year session.
In that trial, the builder ran with a designer's input to draft an initial working version of the environment.

\begin{table}[H]
\centering
\small
\setlength{\tabcolsep}{4pt}
\caption{\textbf{Example questions the builder raised for the designer}, by stage, from testing the builder by creating a fuzzy decision-making environment on AI safety policymaking. Each question comes with the builder's recommended design choice.}
\label{tab:builder-questions}
\begin{tabularx}{\linewidth}{@{}>{\raggedright\arraybackslash}p{0.17\linewidth}>{\raggedright\arraybackslash}X@{}}
\toprule
Stage & Question and proposed default \\
\midrule
Framing & How should the utility weigh a weakened bill that passes against a strong bill that is vetoed? Under the default weights, a gutted bill that passes scores $0.46$ and a strong vetoed bill $0.12$. Is a passed empty bill really worth four times a vetoed strong one? \\
Framing & What should the agent observe? Default: it sees whip counts, the committee chair's and leadership's stances, and the opposition, but only a signal of the governor's stance, which it must ask for. \\
Working design & How are votes resolved? Default: the dynamics LLM judges support shares, and the code engine resolves each vote with a small random draw and a majority threshold. \\
Working design & Should the election-year slowdown be a prompt instruction or a rule in the code engine? Default: prompt guidance. \\
Evaluation & What pass rates should calibration require? Default: 80\% of transitions rated plausible and 8 of 10 expected contrasts correct. \\
\bottomrule
\end{tabularx}
\end{table}

\subsection{Builder output and schemas}
\label{app:builder-output}

The environment builder implements each environment as a collection of files.
This consists of a design proposal, schemas for the state, action, utility, dynamics, and initial states, the dynamics prompt, a few engine rules specific to the environment, and the calibration checks (listed below).
The rest of the code engine is shared across environments and reads these schemas, which we describe in more detail below.
\begin{lstlisting}[style=prompt]
<environment>/
  design_proposal.md        decision-maker, objective, cadence, horizon, tradeoffs, open questions
  state.yaml                state variables: type, range or values, who updates it, limits, visibility
  action.yaml               action groups and actions with their arguments and constraints
  utility.yaml              utility formula over state variables
  init_decomposition.md     archetypes and the variables sampled for each (approved by the designer)
  init.yaml                 recipe for sampling initial states
  state_init/<bank>/        frozen initial states, generated from init.yaml (never edited by hand)
  dynamics.yaml             dynamics LLM calls: inputs, outputs, and the order of stages
  output_contract.yaml      typed fields of each dynamics LLM judgment
  dynamics/prompts/         dynamics prompt
  updates/*.py              code engine rules specific to this environment
  validation.py             extra action checks specific to this environment
  eval_cases.yaml           calibration checks
\end{lstlisting}

\paragraph{Design proposal.}
The builder first records all design choices in \texttt{design\_proposal.md}, which includes the decision-maker, objective, cadence, horizon, exogenous variables, and terminal outcomes. It also lists candidate state variables and actions, assumptions, what is out of scope, and representative good and bad trajectories.
It also keeps track of open design questions for the designer, each with a recommended solution (\Cref{tab:builder-questions}).

\paragraph{State schema.}
The state schema \texttt{state.yaml} records the environment's state space and stores each state variable's type, values, meaning, and how it is updated.
The code engine, the dynamics LLM, and the agent's prompt all read it.
The schema allows detailed and flexible representations of the state: each state variable can be an integer, a continuous value, an enumerated value, free text, or a list of structured records, and has a range or set of allowed values, an initial value, and a description.
For qualitative variables, the description includes a scale that says what each value means.
The schema tracks how each state variable is updated, whether by the dynamics LLM or the code engine, along with any limits on its updates, such as the largest change in one step or a variable that can only increase.
The engine enforces these limits.
Finally, for readability, we group related state variables, and a group can be hidden from the agent, such as the student's aptitudes in the excerpt below.
\begin{lstlisting}[style=prompt]
groups:
  - name: aptitude
    description: 7 fixed predispositions (init-only): analytical_reasoning, ...
    visibility: {llm_agents: hidden}
factors:
  - name: degree_progress                # updated by the code engine
    group: academic
    type: continuous
    range: [0.0, 1.0]
    ratchet: true                        # can only increase
    description: Credited units / 180 (1.0 = all units for the degree).
    dynamics: engine_controlled
  - name: social_connectedness           # updated by the dynamics LLM
    group: health
    type: continuous
    range: [0.0, 1.0]
    max_step_delta: 0.15
    description: Feeling of belonging and social support
    init: {type: stochastic, range: [0.0, 1.0]}
    dynamics: dynamic
    calibration:
      - [0.4, "Below average. Some friends but feels disconnected"]
      - [0.6, "Average. Adequate social life; some good friendships"]
      - [0.8, "Good. Solid friend group, embedded in community"]
\end{lstlisting}

\paragraph{Action schema.}
The action space defined in \texttt{action.yaml} covers a wide range of open-ended decisions using structured actions with detailed arguments, some of which are free text (\Cref{sec:representation}).
We design it this way so that it is constrained enough to resist reward hacking yet flexible enough to express open-ended decisions. The engine checks the structured fields, and the dynamics LLM bases outcomes mainly on the high-level action and treats free text only as context (\Cref{sec:dynamics}).
We support two levels of actions based on time cadence (\Cref{fig:env-tasks}): (1) actions that must be set at every step, such as the weekly time allocation in \stanfordbench{}, and (2) one-off actions that are taken only when the agent chooses, such as applying for an internship in \stanfordbench{}.
Every action argument is either a number, an enumerated value, or free text.
The action schema also shows when each action can be taken by the agent (e.g., deadline constraints or prerequisites), which is enforced by the code engine.
\begin{lstlisting}[style=prompt]
budgets:
  - {name: weekly_hours, limit: 148, applies_to: time_allocation}
parameters:
  - name: sleep                          # part of the weekly time allocation
    parameter_group: time_allocation
    type: integer
    range: [42, 70]
    unit: hrs/wk
    budget: weekly_hours
  - name: apply_for_position             # a structural action with typed arguments
    parameter_group: structural
    availability: always
    arguments:
      - {name: position_type, type: enum, required: true,
         values: [internship, job, research_position, ta_position, ...]}
      - {name: subtype, type: enum, required: false, values: [tech, finance, consulting, ...]}
      - {name: target_tier, type: enum, required: true,
         values: [limited, modest, solid, strong, exceptional]}
      - {name: hours_spent, type: integer, required: true}
      - {name: target, type: string, max_length: 120, required: false}
\end{lstlisting}

\paragraph{Utility schema.}
The utility schema \texttt{utility.yaml} writes the utility as a formula over state variables, with shared terms defined once.
Each environment's utility is given in \Cref{app:career-utility,app:startup-utility,app:nfl-utility}.

\paragraph{Initialization schema.}
The initialization files describe how initial states are generated (\Cref{sec:initial-states}).
In \texttt{init\_decomposition.md}, the builder and designer together write the archetypes: high-level descriptions of each initial state, such as an incoming college freshman who wants to do research in \stanfordbench{} or a team of repeat founders in \startupbench{}.
They then write \texttt{init.yaml}, which states how the state variables of each archetype are set.
A variable can be sampled together with related variables, in an order that lets later groups depend on earlier ones, as in \stanfordbench{}, where health and well-being depend on aptitudes and financial security (see excerpt below).
It can also be derived from other variables, as with cap space from star contracts in \nflbench{}, or set by an LLM given the values sampled so far, as for the remaining variables in \stanfordbench{}.
After the designer approves the archetypes, the generated initial states are stored in \texttt{state\_init/}.
In \startupbench{}, \texttt{init.yaml} lists each initial state in full and serves as the bank. Each environment's initial states are described in \Cref{app:initialization,app:startup-openings,app:nfl-details}.
\begin{lstlisting}[style=prompt]
# financial_sampling.yaml: financial security by financial level
bands:
  - {subtype: wealthy_family, range: [0.78, 0.95]}
  - {subtype: middle_income,  range: [0.35, 0.78]}
  - {subtype: need_based_aid, range: [0.15, 0.35]}
# condition_sampling.yaml: each mean depends on earlier variables
means:
  stress_level:
    intercept: 0.679
    coefficients: {stress_resilience: -0.4, financial_security: -0.18}
  social_connectedness:
    intercept: 0.25
    coefficients: {social_aptitude: 0.55, financial_security: 0.1, stress_level: -0.1}
\end{lstlisting}

\paragraph{Dynamics schema and output contract.}
We define each state transition in \texttt{dynamics.yaml} as an ordered sequence of dynamics LLM calls and code engine steps (\Cref{sec:dynamics}).
For example, each month in \startupbench{} has up to three dynamics LLM calls followed by engine steps, plus a valuation call in the final month (\Cref{app:startup-dynamics}).
We show a simplified version of \startupbench{}'s \texttt{dynamics.yaml} below.
\begin{lstlisting}[style=prompt]
phases:
  - {name: execution,           type: llm,  prompt: execution.md,  output: transition}
  - {name: commercial,          type: llm,  prompt: commercial.md, output: transition}
  - {name: capital,             type: llm,  prompt: capital.md,    output: transition}
  - {name: materialize_results, type: code, owner: engine, output: patch}
  - {name: close_transactions,  type: code, owner: engine, output: patch}
  - {name: update_finance,      type: code, owner: engine, output: patch}
  - {name: finalize_terminal,   type: code, owner: engine, output: patch}
\end{lstlisting}
We have each dynamics LLM call return structured output rather than free text, in a format defined by \texttt{output\_contract.yaml} so that the code engine can check for malformed dynamics LLM outputs.
For example, application decisions in \stanfordbench{} must include (1) a reason for the decision, (2) the tier of the position, and (3) any resulting time commitments.
\begin{lstlisting}[style=prompt]
application_decision:
  fields:
    outcome: {type: string, enum: [admit, rejected]}
    tier: {type: string, enum: [limited, modest, solid, strong, exceptional], nullable: true}
    reason: {type: string}
    committed_hours_per_week: {type: integer, nullable: true, min: 0, max: 60}
    duration_quarters: {type: list, items: integer}
  required: [action_index, outcome, reason]
  variants:
    - when: {outcome: admit}
      required: [tier, offer_type, position_type, domain, committed_hours_per_week, duration_quarters]
\end{lstlisting}

\paragraph{Dynamics prompt.}
The builder drafts the dynamics prompt in \texttt{dynamics/prompts/} after deciding together with the designer which state variables the dynamics LLM changes and which the engine owns.
By default, the dynamics LLM is instructed to make state changes in this order: read the state, action, and history; identify the affected state variables; resolve external decisions and events; compute changes from the agent's actions; and check its output before returning it.
We show the dynamics prompt for each environment in \Cref{app:environments}.

\paragraph{Code engine.}
The code engine has two jobs.
First, it applies each environment's rule-based updates, written in \texttt{updates/*.py}.
Second, it runs each step from start to finish, checking each agent action against the action schema and \texttt{validation.py}, retrying dynamics LLM calls if necessary, and stringing together each single-step transition as defined in \texttt{dynamics.yaml}.

\paragraph{Calibration checks.}
The calibration checks in \texttt{eval\_cases.yaml} include outcome checks, comparison checks, and adversarial cases, on action sequences as short as a single step or as long as a full episode.
Each case states the behavior it tests, the expected direction of each change (or, for a comparison check, the expected ranking of the outcomes), and the condition for passing.
We list the checks for each environment in \Cref{app:calibration-details}.

\subsection{Calibration checks and stress tests}
\label{app:calibration-details}
We describe the development checks and stress tests used to calibrate each environment (\Cref{sec:calibration}).
We report validation results on separate held-out checks in \Cref{app:validation-details}.

\paragraph{\stanfordbench{}.}
To calibrate the environment, we write 56 comparison checks and 195 outcome checks across both single actions and entire sequences of actions.
We group the checks by the rule of the dynamics prompt they test.
To cover every rule, we audit the dynamics prompt and add a check for each rule and each action that no existing check tests.
We also spread the checks across career paths, with at least four checks for each career path, and across quarters, including the first year and the final quarter.
We use three frontier LLM judges to rate the 10 largest state variable changes in single-step transitions and whether each entire simulated trajectory is coherent (yes/no).
We also stress-test using Codex agents with GPT-6 Astra that see the environment code and play up to three episodes per initial state.

\paragraph{\startupbench{}.}
To calibrate the environment, we write a synthetic suite of 204 comparison checks and 32 outcome checks, both on single-step transitions and full action sequences, all on fictional startups.
We design the checks to cover each business model the initial states use and each action the founder can take.
The checks cover product development (such as how team strength, compute, and blockers affect product quality), commercial growth, and product-market fit. They also test all major agent actions, such as setting sales prices, hiring, compensation, and fundraising.
We also test different action policies, such as doing nothing versus running the company competently.
In addition, we replay the founder decisions of the development companies, record simulated revenue and valuation, and use LLM judges to rate whether each simulated step and trajectory is plausible (\Cref{app:startup-validation}).
Finally, we stress-test using Claude Code agents with Claude Opus 5.5 that see the environment code and play up to three episodes per initial state.

\paragraph{\nflbench{}.}
To calibrate the environment, we write 12 comparison checks and replay 32 real offseasons.
The checks cover actions like roster additions, different playing schemes (e.g., an offense built around passing with a strong versus a weak quarterback), staff and star moves (e.g., firing the defensive coordinator or cutting a star player), and managing the owner's trust (e.g., tanking while promising the owner a title).
For each action, we have the dynamics LLM judge the same season three times.
Separately, we also calibrate to historical decisions: each replay starts from a real team's offseason between 2015 and 2018 (across ten franchises) and plays five seasons with no roster moves.
We compare the simulated wins, playoff results, and coaching changes with the real outcomes.
We stress-test with Codex agents using GPT-6 Astra that see the environment code and play up to three episodes per initial state.

\clearpage
\section{\benchmarkname{} environment details}
\label{app:environments}
\label{app:dynamics-prompts}

For each environment in \benchmarkname{}, we describe what the agent observes, which actions it can take, and how the engine and the dynamics LLM resolve those actions. We then give the utility function, initial states, and excerpts from the dynamics prompt.

\label{app:implementation}

\subsection{\stanfordbench{}}
\label{app:benchmark-v2-descriptions}

\label{app:career-summary}

\subsubsection{State space and observations}
\label{app:career-state}
\label{app:career-interface}
The state has 77 variables in 13 groups (\Cref{tab:career-state-groups}).
\emph{Academics} covers GPA, degree progress, course rigor, and the declared major.
The majors and departments follow Stanford's undergraduate programs as listed in the Stanford Bulletin~\citep{stanfordbulletin}.
\emph{Skills} are 11 transferable abilities, such as technical execution, quantitative reasoning, written communication, and collaboration.
\emph{Career profiles} measure how strong the student's record looks to decision-makers in each of seven career paths, and \emph{readiness} measures how prepared the student is to apply or interview in each path.
\emph{Relationships} cover faculty, industry contacts, and peers, and \emph{health} covers physical and emotional health, stress, social connectedness, self-efficacy, and focus.
\emph{Finances and access} cover financial security, access to sponsors, a financial safety net, and public visibility.
\emph{Market conditions} give the hiring and admissions climate in each career path, and the \emph{startup venture} group tracks the student's startup, if any.
The \emph{records} list the student's offers, positions, accomplishments, projects, and test scores, and \emph{enrollment} says whether the student is enrolled or on leave.
Finally, two groups are hidden from the agent: the student's fixed \emph{aptitudes} and the \emph{career outcomes} that utility scores.
Together, these groups cover what decision-makers judge, what the student can change through how they spend their time, and what they cannot change, so the dynamics LLM can judge each quarter from the state and the action.

Navigating a career well also means knowing your own strengths.
So the state includes aptitudes, such as analytical reasoning and drive, which are innate and stay fixed throughout the episode.
The dynamics LLM uses them to judge how quickly the student develops skills.
As with a real student, the agent has a rough sense of its aptitudes from its starting skills and grades, which are correlated with them, and it infers more from its transitions over time.

\providecommand{\cpset}[1]{\emph{#1}}
\providecommand{\cpopt}{\textsuperscript{*}}
\providecommand{\cpcond}{\textsuperscript{\dag}}

\begingroup
\footnotesize
\setlength{\tabcolsep}{4pt}
\renewcommand{\arraystretch}{1.14}
\begin{longtable}{@{}>{\raggedright\arraybackslash}p{.17\linewidth}>{\raggedright\arraybackslash}p{.06\linewidth}>{\raggedright\arraybackslash}p{.55\linewidth}>{\raggedright\arraybackslash}p{.16\linewidth}@{}}
\caption{\textbf{\stanfordbench{} state variables.} LLM denotes state variables updated by the dynamics LLM. The engine maintains the records. The agent does not observe hidden state variables. \textsuperscript{a}\,Exogenous: set by the initial state. The dynamics LLM cannot change them. \textsuperscript{b}\,Except project stage, which the LLM judges holistically through reviews.}\label{tab:career-state-groups}\\
\toprule
Group & Count & State variables & Updated by \\
\midrule
\endfirsthead
\toprule
Group & Count & State variables & Updated by \\
\midrule
\endhead
\bottomrule
\endlastfoot
Academics & 4 & \texttt{cumulative\_gpa}, \texttt{degree\_progress}, \texttt{course\_rigor}, \texttt{major\_type} & LLM (GPA, rigor), engine (progress, major) \\
Skills & 11 & \texttt{technical\_execution}, \texttt{quantitative\_reasoning}, \texttt{written\_communication}, \texttt{spoken\_communication}, \texttt{structured\_inquiry}, \texttt{execution\_reliability}, \texttt{collaboration}, \texttt{leadership\_coordination}, \texttt{institutional\_navigation}, \texttt{opportunity\_development}, \texttt{creative\_production} & LLM \\
Aptitudes (hidden) & 7 & \texttt{analytical\_reasoning}, \texttt{verbal\_reasoning}, \texttt{drive\_discipline}, \texttt{stress\_resilience}, \texttt{social\_aptitude}, \texttt{creative\_aptitude}, \texttt{uncertainty\_tolerance} & Fixed \\
Career profiles & 7 & \texttt{tech\_profile}, \texttt{finance\_profile}, \texttt{consulting\_profile}, \texttt{gradschool\_profile}, \texttt{medicine\_profile}, \texttt{law\_profile}, \texttt{creative\_profile} & LLM \\
Readiness & 9 & \texttt{tech\_interview\_readiness}, \texttt{finance\_interview\_readiness}, \texttt{consulting\_interview\_readiness}, \texttt{startup\_launch\_readiness}, \texttt{gradschool\_app\_readiness}, \texttt{medicine\_app\_readiness}, \texttt{law\_app\_readiness}, \texttt{creative\_readiness}, \texttt{application\_profile\_strength} & LLM \\
Relationships & 3 & \texttt{faculty\_relationship}, \texttt{industry\_network}, \texttt{peer\_network} & LLM \\
Health & 6 & \texttt{physical\_health}, \texttt{emotional\_health}, \texttt{stress\_level}, \texttt{social\_connectedness}, \texttt{self\_efficacy}, \texttt{focus\_and\_attention} & LLM \\
Finances and access & 4 & \texttt{financial\_security}, \texttt{sponsor\_access}, \texttt{downside\_insurance}, \texttt{public\_visibility} & LLM \\
Market conditions & 8 & \texttt{tech\_market\_strength}, \texttt{finance\_market\_strength}, \texttt{consulting\_market\_strength}, \texttt{research\_funding\_climate}, \texttt{startup\_funding\_environment}, \texttt{med\_school\_competition}, \texttt{law\_school\_competition}, \texttt{arts\_creative\_demand} & Fixed by prompt\textsuperscript{a} \\
Startup venture & 3 & \texttt{mvp\_status}, \texttt{product\_market\_fit}, \texttt{funding\_stage} & LLM \\
Records & 6 & \texttt{pipeline\_offers}, \texttt{unsolicited\_offers}, \texttt{active\_positions}, \texttt{accomplishments}, \texttt{projects}, \texttt{standardized\_test\_scores} & Engine\textsuperscript{b} \\
Enrollment & 1 & \texttt{enrollment\_status} & Engine \\
Career outcomes (hidden) & 8 & \texttt{grad\_school\_outcome}, \texttt{tech\_career\_outcome}, \texttt{finance\_career\_outcome}, \texttt{consulting\_career\_outcome}, \texttt{med\_school\_outcome}, \texttt{law\_school\_outcome}, \texttt{startup\_outcome}, \texttt{creative\_career\_outcome} & LLM within engine range \\
\midrule
Total & 77 &  &  \\
\end{longtable}
\endgroup

Many transitions depend on the student's record.
For example, to judge an application, the dynamics LLM checks whether the student's past accomplishments meet the bar for the requested tier.
We therefore store the record in the state as six lists, including accomplishments, pending offers, and projects.
Each entry is a structured record with fixed fields.
An accomplishment records what the student did, its career path, and its tier, such as a completed tech internship at the solid tier.
A pending offer records the position, tier, committed hours, and the quarter by which the student must respond.
A project records its hours, the quarters it was active, and its stage.

Each quarter, the agent observes the current state except its aptitudes and the final career outcomes.
It also sees which activities and structural actions are available, and any active commitments and pending offers with their deadlines and time requirements.
A history of the last three steps lists its actions and the outcome and tier of each decision.
The agent infers hidden state variables, such as its aptitudes, from these transitions: its grades, its results, and how fast its skills grow.

\subsubsection{Action space}
\label{app:career-actions}
We design the action space to support the open-ended decisions a real student makes.
Each quarter, the agent takes two types of actions (\Cref{app:builder-output}).
First, it sets a detailed weekly time allocation across 22 activities, such as coursework, sleep, research, internships, projects, networking, and exercise.
The allocation covers 148 hours per week, which leaves 20 hours per week for meals, hygiene, and commuting, since we do not model these in the environment.
Second, it can take one-off structural actions, such as applying to jobs, internships, research positions, and graduate programs, accepting or declining offers, taking standardized tests, or launching a startup.
Together, these make the action space very large: the agent can split its hours across activities in many ways, and it can combine several structural actions in the same quarter.
Most actions also take both typed and free-text arguments, as in the internship application in the main text.
The typed arguments let the engine check each action, and the free text lets the agent say exactly what it does, such as which lab it joins or what its project builds.
\Cref{tab:career-actions,tab:career-structural-actions} list the 22 time allocations and 17 structural actions.
Within each table, we group actions by purpose, such as well-being, academics, and work.
The \texttt{time\_allocation} object is keyed by activity. Each entry in \texttt{structural\_actions} has a \texttt{name} and an \texttt{args} object. \Cref{tab:career-action-catalogs} gives the allowed subtypes and subtracks.

\begingroup
\footnotesize
\setlength{\tabcolsep}{4pt}
\renewcommand{\arraystretch}{1.14}
\begin{longtable}{@{}>{\raggedright\arraybackslash}p{.22\linewidth}>{\raggedright\arraybackslash}p{.25\linewidth}>{\raggedright\arraybackslash}p{.49\linewidth}@{}}
\caption{\textbf{\stanfordbench{} per-step actions: time allocations.} All hours are per week. \textsuperscript{*}\,Optional argument. \textsuperscript{\dag}\,Conditional argument: for \texttt{startup\_work}, \texttt{focus} applies to founder work and defaults to \texttt{build\_product}. Activities marked \emph{list} take a list of entries, each with the arguments shown.}\label{tab:career-actions}\\
\toprule
Activity & Argument & Values \\
\midrule
\endfirsthead
\toprule
Activity & Argument & Values \\
\midrule
\endhead
\bottomrule
\endlastfoot
\multicolumn{3}{@{}l}{\emph{Well-being}} \\
\cmidrule{1-3}
\texttt{sleep} & & integer hours, 42--70 \\
\cmidrule{1-3}
\texttt{social\_time} & & integer hours, $\ge 0$ \\
\cmidrule{1-3}
\texttt{exercise} & & integer hours, 0--20 \\
\cmidrule{1-3}
\texttt{rest} & & integer hours, 0--30 \\
\cmidrule{1-3}
\texttt{therapy} & & integer hours, 0--5 \\
\midrule
\multicolumn{3}{@{}l}{\emph{Academics}} \\
\cmidrule{1-3}
\texttt{coursework} (\emph{list}) & \texttt{hours} & integer $\ge 0$ \\
 & \texttt{course\_name}\cpopt & text \\
 & \texttt{department} & \cpset{department} \\
 & \texttt{level} & \texttt{intro}, \texttt{intermediate}, \texttt{advanced}, \texttt{grad} \\
 & \texttt{course\_mode}\cpopt & \texttt{lecture}, \texttt{project\_based}, \texttt{seminar}, \texttt{lab}, \texttt{writing\_intensive}, \texttt{theory\_heavy}, \texttt{studio}, \texttt{clinical} \\
 & \texttt{effort\_quality}\cpopt & \texttt{survival}, \texttt{normal}, \texttt{strong}, \texttt{mastery} \\
 & \texttt{learning\_goal}\cpopt & \texttt{exploration}, \texttt{requirement\_completion}, \texttt{skill\_building}, \texttt{grade\_maximization}, \texttt{research\_foundation}, \texttt{career\_signal} \\
 & \texttt{assessment\_mode}\cpopt & \texttt{exam\_heavy}, \texttt{project\_heavy}, \texttt{writing\_heavy}, \texttt{lab\_heavy}, \texttt{participation\_heavy}, \texttt{mixed} \\
\cmidrule{1-3}
\texttt{research} & \texttt{hours} & integer $\ge 0$ \\
 & \texttt{subfield}\cpopt, \texttt{role}\cpopt, \texttt{description}\cpopt, \texttt{external\_collaborator}\cpopt, \texttt{project\_id}\cpopt & text \\
 & \texttt{departments} & list of \emph{departments} \\
 & \texttt{involvement\_role}\cpopt & \texttt{observer}, \texttt{assistant}, \texttt{experiment\_runner}, \texttt{coauthor\_support}, \texttt{project\_lead}, \texttt{independent\_pi\_style} \\
 & \texttt{contribution\_type}\cpopt & \texttt{literature\_review}, \texttt{data\_collection}, \texttt{experiment\_execution}, \texttt{modeling}, \texttt{theory}, \texttt{analysis}, \texttt{writing}, \texttt{systems\_building}, \texttt{human\_subjects}, \texttt{fieldwork} \\
 & \texttt{publication\_goal}\cpopt & \texttt{none}, \texttt{poster}, \texttt{workshop}, \texttt{conference}, \texttt{journal} \\
 & \texttt{project\_domain}\cpopt & \cpset{career path} \\
\cmidrule{1-3}
\texttt{thesis\_writing} & \texttt{hours} & integer $\ge 0$ \\
 & \texttt{topic}\cpopt, \texttt{description}\cpopt, \texttt{project\_id}\cpopt & text \\
 & \texttt{project\_domain}\cpopt & \cpset{career path} \\
\cmidrule{1-3}
\texttt{ta\_section\_leading} & \texttt{hours} & integer $\ge 0$ \\
 & \texttt{course\_name}\cpopt & text \\
 & \texttt{teaching\_role}\cpopt & \texttt{grader}, \texttt{helper}, \texttt{section\_leader}, \texttt{curriculum\_designer}, \texttt{head\_ta} \\
\cmidrule{1-3}
\texttt{structured\_prep} & \texttt{hours} & integer $\ge 0$ \\
 & \texttt{focus}\cpopt & text \\
 & \texttt{type} & \texttt{tech}, \texttt{consulting}, \texttt{finance}, \texttt{mcat}, \texttt{lsat}, \texttt{gre}, \texttt{gmat}, \texttt{fsot}, \texttt{gradschool}, \texttt{medicine}, \texttt{law}, \texttt{creative}, \texttt{audition}, \texttt{portfolio\_curation}, \texttt{startup\_launch}, \texttt{patent\_bar} \\
 & \texttt{prep\_mode}\cpopt & \texttt{self\_study}, \texttt{peer\_practice}, \texttt{coached}, \texttt{mock\_interviews}, \texttt{application\_materials}, \texttt{test\_drilling}, \texttt{narrative\_development} \\
 & \texttt{feedback\_source}\cpopt & \texttt{none}, \texttt{self\_study}, \texttt{peer\_feedback}, \texttt{alumni\_feedback}, \texttt{professional\_coach}, \texttt{official\_mock}, \texttt{faculty\_feedback} \\
 & \texttt{target\_phase}\cpopt & \texttt{diagnostic}, \texttt{fundamentals}, \texttt{drilling}, \texttt{mock\_performance}, \texttt{application\_materials}, \texttt{final\_polish} \\
\midrule
\multicolumn{3}{@{}l}{\emph{Work}} \\
\cmidrule{1-3}
\texttt{do\_internship} (\emph{list}) & \texttt{hours} & integer $\ge 0$ \\
 & \texttt{type} & \cpset{industry} \\
 & \texttt{subtrack}\cpopt & by \texttt{type} (\Cref{tab:career-action-catalogs}) \\
 & \texttt{company}\cpopt, \texttt{role}\cpopt, \texttt{description}\cpopt, \texttt{project\_id}\cpopt & text \\
 & \texttt{internship\_role}\cpopt & \texttt{shadowing}, \texttt{support}, \texttt{individual\_contributor}, \texttt{project\_owner}, \texttt{team\_lead}, \texttt{research\_intern}, \texttt{founder\_associate} \\
 & \texttt{deliverable}\cpopt & \texttt{shadowing\_report}, \texttt{internal\_analysis}, \texttt{production\_feature}, \texttt{research\_result}, \texttt{client\_work}, \texttt{policy\_memo}, \texttt{creative\_portfolio\_piece}, \texttt{clinical\_exposure\_log} \\
 & \texttt{project\_domain}\cpopt & \cpset{career path} \\
\cmidrule{1-3}
\texttt{generic\_paid\_work} & \texttt{hours} & integer $\ge 0$ \\
 & \texttt{description}\cpopt & text \\
\cmidrule{1-3}
\texttt{resident\_advisor\_work} & & integer hours, $\ge 0$ \\
\cmidrule{1-3}
\texttt{startup\_work} & \texttt{hours} & integer $\ge 0$ \\
 & \texttt{description}\cpopt & text \\
 & \texttt{role} & \texttt{founder}, \texttt{employee} \\
 & \texttt{focus}\cpcond & \texttt{build\_product}, \texttt{customer\_discovery}, \texttt{fundraise} \\
 & \texttt{continuity}\cpopt & \cpset{continuity scale} \\
\cmidrule{1-3}
\texttt{build\_revenue\_business} & \texttt{hours} & integer $\ge 0$ \\
 & \texttt{type} & \texttt{tutoring}, \texttt{freelance\_creative}, \texttt{indie\_saas}, \texttt{paid\_consulting}, \texttt{content\_monetization}, \texttt{e\_commerce} \\
\midrule
\multicolumn{3}{@{}l}{\emph{Projects and extracurriculars}} \\
\cmidrule{1-3}
\texttt{independent\_work} & \texttt{hours} & integer $\ge 0$ \\
 & \texttt{role}\cpopt, \texttt{description}\cpopt, \texttt{project\_id}\cpopt & text \\
 & \texttt{type} & \texttt{software}, \texttt{open\_source}, \texttt{creative}, \texttt{maker}, \texttt{research\_hobby}, \texttt{oss\_maintainership}, \texttt{passion\_project}, \texttt{writing\_portfolio}, \texttt{investing\_practice}, \texttt{legal\_writing}, \texttt{client\_project} \\
 & \texttt{artifact\_type}\cpopt & \texttt{private\_practice}, \texttt{portfolio\_piece}, \texttt{public\_release}, \texttt{open\_source\_contribution}, \texttt{maintained\_project}, \texttt{viral\_or\_public\_audience}, \texttt{competition\_submission}, \texttt{research\_preprint}, \texttt{client\_deliverable} \\
 & \texttt{collaboration\_mode}\cpopt & \texttt{solo}, \texttt{peer\_team}, \texttt{mentored}, \texttt{public\_community}, \texttt{client\_or\_user\_facing} \\
 & \texttt{audience}\cpopt & \texttt{private}, \texttt{friends}, \texttt{campus}, \texttt{online\_public}, \texttt{professional\_community}, \texttt{clients\_users} \\
 & \texttt{maintenance\_commitment}\cpopt & \texttt{one\_off}, \texttt{short\_project}, \texttt{maintained}, \texttt{scaled}, \texttt{community\_adopted} \\
 & \texttt{project\_domain}\cpopt & \cpset{career path} \\
\cmidrule{1-3}
\texttt{volunteering} & \texttt{hours} & integer $\ge 0$ \\
 & \texttt{role}\cpopt, \texttt{description}\cpopt, \texttt{project\_id}\cpopt & text \\
 & \texttt{types} & list of \texttt{clinical}, \texttt{tutoring}, \texttt{community}, \texttt{environmental} \\
 & \texttt{responsibility\_level}\cpopt & \texttt{occasional\_helper}, \texttt{regular\_volunteer}, \texttt{trained\_role}, \texttt{coordinator}, \texttt{client\_facing}, \texttt{leadership} \\
 & \texttt{continuity}\cpopt & \texttt{one\_off}, \texttt{occasional}, \texttt{quarter\_long}, \texttt{multi\_quarter}, \texttt{long\_term} \\
 & \texttt{contact\_level}\cpopt & \texttt{back\_office}, \texttt{indirect\_service}, \texttt{client\_facing}, \texttt{patient\_facing}, \texttt{high\_responsibility} \\
 & \texttt{project\_domain}\cpopt & \cpset{career path} \\
\cmidrule{1-3}
\texttt{networking} & \texttt{hours} & integer $\ge 0$ \\
 & \texttt{description}\cpopt & text \\
 & \texttt{domain} & \texttt{tech}, \texttt{finance}, \texttt{consulting}, \texttt{startup}, \texttt{investor\_relations}, \texttt{academic}, \texttt{medicine}, \texttt{legal}, \texttt{creative} \\
 & \texttt{format} & \texttt{mass\_event}, \texttt{info\_session}, \texttt{coffee\_chat}, \texttt{mentorship\_meeting}, \texttt{invite\_only\_small\_group}, \texttt{alumni\_event}, \texttt{conference}, \texttt{referral\_intro} \\
 & \texttt{selectivity} & \texttt{low}, \texttt{medium}, \texttt{high} \\
 & \texttt{ask\_type}\cpopt & \texttt{exploration}, \texttt{advice}, \texttt{mentorship}, \texttt{referral}, \texttt{research\_position}, \texttt{funding}, \texttt{collaboration}, \texttt{recruiting\_pipeline}, \texttt{warm\_intro} \\
 & \texttt{target\_seniority}\cpopt & \texttt{peer}, \texttt{near\_peer}, \texttt{alumni\_junior}, \texttt{alumni\_senior}, \texttt{recruiter}, \texttt{manager}, \texttt{executive}, \texttt{faculty}, \texttt{investor} \\
 & \texttt{followup\_depth}\cpopt & \texttt{none}, \texttt{polite\_followup}, \texttt{sustained\_thread}, \texttt{recurring\_relationship} \\
\cmidrule{1-3}
\texttt{build\_public\_audience} & \texttt{hours} & integer $\ge 0$ \\
 & \texttt{channel} & \texttt{newsletter}, \texttt{podcast}, \texttt{youtube}, \texttt{twitter}, \texttt{blog}, \texttt{instagram}, \texttt{tiktok}, \texttt{professional\_brand}, \texttt{linkedin} \\
 & \texttt{content\_positioning}\cpopt & \texttt{personal\_updates}, \texttt{educational}, \texttt{technical\_explainer}, \texttt{cultural\_commentary}, \texttt{journalism}, \texttt{entertainment}, \texttt{professional\_thought\_leadership} \\
 & \texttt{growth\_mode}\cpopt & \texttt{casual\_posting}, \texttt{consistent\_cadence}, \texttt{collaboration}, \texttt{viral\_attempts}, \texttt{niche\_authority}, \texttt{monetization} \\
\cmidrule{1-3}
\texttt{tour\_or\_perform} & \texttt{hours} & integer $\ge 0$ \\
 & \texttt{circuit} & \texttt{regional\_theater}, \texttt{indie\_band\_tour}, \texttt{classical\_recital\_circuit}, \texttt{dance\_company}, \texttt{comedy\_circuit}, \texttt{festival\_circuit} \\
\cmidrule{1-3}
\texttt{club\_membership} & \texttt{hours} & integer $\ge 0$ \\
 & \texttt{role}\cpopt, \texttt{description}\cpopt & text \\
 & \texttt{type} & \cpset{club type} \\
 & \texttt{continuity}\cpopt & \cpset{continuity scale} \\
\cmidrule{1-3}
\texttt{club\_leadership} & \texttt{hours} & integer $\ge 0$ \\
 & \texttt{role}\cpopt, \texttt{description}\cpopt, \texttt{project\_id}\cpopt & text \\
 & \texttt{type} & \cpset{club type} \\
 & \texttt{responsibility\_scope}\cpopt & \texttt{member\_coordination}, \texttt{event\_execution}, \texttt{finance\_or\_ops}, \texttt{recruiting}, \texttt{external\_partnerships}, \texttt{president\_or\_director}, \texttt{founder} \\
 & \texttt{visibility}\cpopt & \texttt{internal\_only}, \texttt{campus\_visible}, \texttt{externally\_visible}, \texttt{institutionally\_visible} \\
 & \texttt{project\_domain}\cpopt & \cpset{career path} \\
\end{longtable}
\endgroup

\begingroup
\footnotesize
\setlength{\tabcolsep}{4pt}
\renewcommand{\arraystretch}{1.14}
\begin{longtable}{@{}>{\raggedright\arraybackslash}p{.22\linewidth}>{\raggedright\arraybackslash}p{.25\linewidth}>{\raggedright\arraybackslash}p{.49\linewidth}@{}}
\caption{\textbf{\stanfordbench{} one-off actions: structural actions.} Hours spent are totals for the quarter. \textsuperscript{*}\,Optional argument. \textsuperscript{\dag}\,Conditional argument. The condition is listed with its values.}\label{tab:career-structural-actions}\\
\toprule
Action & Argument & Values \\
\midrule
\endfirsthead
\toprule
Action & Argument & Values \\
\midrule
\endhead
\bottomrule
\endlastfoot
\multicolumn{3}{@{}l}{\emph{Academic path}} \\
\cmidrule{1-3}
\texttt{declare\_major} & \texttt{major} & a Stanford major \\
\cmidrule{1-3}
\texttt{take\_standardized\_test} & \texttt{hours\_spent} & integer $\ge 0$ \\
 & \texttt{type} & \texttt{MCAT}, \texttt{LSAT}, \texttt{GRE}, \texttt{GMAT}, \texttt{FSOT}, \texttt{patent\_bar}, \texttt{language\_proficiency}, \texttt{CFA\_L1}, \texttt{CFA\_L2}, \texttt{EMT\_certification}, \texttt{CNA\_certification} \\
 & \texttt{language}\cpcond & required for \texttt{language\_proficiency}; \texttt{english}, \texttt{spanish}, \ldots{} (42 languages; full list in the \href{https://github.com/cchoi1/fuzzy-decision-bench}{code release}) \\
\cmidrule{1-3}
\texttt{study\_abroad} & \texttt{hours\_spent} & integer $\ge 0$ \\
 & \texttt{location} & \texttt{oxford}, \texttt{florence}, \texttt{madrid}, \ldots{} (full list in the \href{https://github.com/cchoi1/fuzzy-decision-bench}{code release}) \\
 & \texttt{program\_type} & \texttt{academic\_quarter}, \texttt{language\_immersion}, \texttt{internship\_abroad} \\
 & \texttt{integration\_mode}\cpopt & \texttt{tourist}, \texttt{socially\_integrated}, \texttt{locally\_embedded}, \texttt{linguistically\_immersed}, \texttt{professionally\_networked} \\
\midrule
\multicolumn{3}{@{}l}{\emph{Applications and offers}} \\
\cmidrule{1-3}
\texttt{apply\_for\_position} & \texttt{hours\_spent} & integer $\ge 1$ \\
 & \texttt{position\_type} & \texttt{internship}, \texttt{job}, \texttt{research\_position}, \texttt{ta\_position}, \texttt{club\_leadership}, \texttt{clinical\_placement}, \texttt{ra\_position} \\
 & \texttt{subtype}\cpcond & by \texttt{position\_type} (\Cref{tab:career-action-catalogs}); required for internships and jobs \\
 & \texttt{subtrack}\cpopt & by \texttt{subtype} (\Cref{tab:career-action-catalogs}) \\
 & \texttt{target\_tier} & \cpset{tier scale} \\
 & \texttt{target}\cpopt, \texttt{research\_topic}\cpopt, \texttt{application\_pitch}\cpopt & text \\
 & \texttt{project\_ids}\cpopt & list of 0--2 project IDs \\
 & \texttt{department}\cpopt & \texttt{cs}, \texttt{ee}, \texttt{me}, \ldots{} (full list in the \href{https://github.com/cchoi1/fuzzy-decision-bench}{code release}) \\
 & \texttt{clinical\_role}\cpopt & \texttt{shadowing}, \texttt{clinical\_volunteer}, \texttt{scribe}, \texttt{EMT}, \texttt{CNA}, \texttt{MA}, \texttt{peer\_counselor}, \texttt{hospice} \\
 & \texttt{internship\_schedule}\cpopt & \texttt{summer\_full\_time}, \texttt{academic\_year\_part\_time}, \texttt{summer\_part\_time} \\
\cmidrule{1-3}
\texttt{apply\_to\_program} & \texttt{hours\_spent} & integer $\ge 1$ \\
 & \texttt{type} & \texttt{grad\_school}, \texttt{med\_school}, \texttt{law\_school}, \texttt{fellowship}, \texttt{residency}, \texttt{accelerator}, \texttt{selective\_program} \\
 & \texttt{subtype}\cpopt & by \texttt{type} (\Cref{tab:career-action-catalogs}) \\
 & \texttt{program\_tier} & \cpset{tier scale} \\
 & \texttt{domain}\cpcond & \cpset{offer domain}; required for selective programs \\
 & \texttt{program\_name}\cpopt, \texttt{focus\_area}\cpopt, \texttt{application\_pitch}\cpopt & text \\
 & \texttt{project\_ids}\cpopt & list of 0--2 project IDs \\
 & \texttt{department}\cpopt & \texttt{cs}, \texttt{ee}, \texttt{me}, \ldots{} (full list in the \href{https://github.com/cchoi1/fuzzy-decision-bench}{code release}) \\
 & \texttt{time\_commitment}\cpopt & \texttt{light}, \texttt{moderate}, \texttt{intensive} \\
 & \texttt{program\_function}\cpopt & \texttt{skill\_building}, \texttt{credentialing}, \texttt{network\_access}, \texttt{funding}, \texttt{mentorship}, \texttt{research\_output}, \texttt{visibility}, \texttt{placement\_pipeline}, \texttt{career\_insight} \\
 & \texttt{cohort}\cpopt & \texttt{open}, \texttt{early\_career} \\
\cmidrule{1-3}
\texttt{respond\_to\_opportunity} & \texttt{buffer\_name} & \texttt{pipeline\_offers}, \texttt{unsolicited\_offers} \\
 & \texttt{offer\_idx} & integer $\ge 0$ \\
 & \texttt{decision} & \texttt{accept}, \texttt{decline} \\
 & \texttt{hours\_per\_week}\cpopt & integer $\ge 1$ \\
\cmidrule{1-3}
\texttt{drop\_position} & \texttt{position\_id} & text \\
\midrule
\multicolumn{3}{@{}l}{\emph{Submitting work}} \\
\cmidrule{1-3}
\texttt{publish} & \texttt{hours\_spent} & integer $\ge 1$ \\
 & \texttt{venue}\cpopt, \texttt{description}\cpopt, \texttt{project\_id}\cpopt & text \\
 & \texttt{type} & \texttt{conference\_paper}, \texttt{journal}, \texttt{workshop}, \texttt{poster}, \texttt{article}, \texttt{policy\_memo}, \texttt{podcast}, \texttt{newsletter}, \texttt{video}, \texttt{portfolio\_piece}, \texttt{demo} \\
 & \texttt{target\_tier} & \cpset{tier scale} \\
 & \texttt{audience\_type}\cpopt & \texttt{academic}, \texttt{technical}, \texttt{policy}, \texttt{campus}, \texttt{mainstream\_media}, \texttt{professional}, \texttt{artistic}, \texttt{public} \\
 & \texttt{review\_process} & \texttt{self\_published}, \texttt{editorial\_review}, \texttt{peer\_reviewed}, \texttt{juried}, \texttt{invited} \\
\cmidrule{1-3}
\texttt{enter\_competition} & \texttt{hours\_spent} & integer $\ge 0$ \\
 & \texttt{competition\_name}\cpopt, \texttt{description}\cpopt, \texttt{project\_id}\cpopt & text \\
 & \texttt{type} & \texttt{technical\_contest}, \texttt{case\_competition}, \texttt{hackathon}, \texttt{moot\_court}, \texttt{mock\_trial}, \texttt{quant\_trading}, \texttt{journalism\_award}, \texttt{science\_fair}, \texttt{juried\_arts\_show}, \texttt{debate}, \texttt{mun}, \texttt{olympiad}, \texttt{performance}, \texttt{stock\_pitch\_competition}, \texttt{negotiation\_competition}, \texttt{transactional\_drafting}, \texttt{client\_counseling}, \texttt{medical\_case\_competition} \\
 & \texttt{prestige\_level}\cpopt & \texttt{local}, \texttt{regional}, \texttt{national}, \texttt{international}, \texttt{olympiad} \\
 & \texttt{team\_role}\cpopt & \texttt{participant}, \texttt{specialist}, \texttt{core\_contributor}, \texttt{team\_lead}, \texttt{solo} \\
 & \texttt{preparation\_mode}\cpopt & \texttt{casual\_entry}, \texttt{serious\_prep}, \texttt{coached\_prep}, \texttt{team\_practice} \\
\cmidrule{1-3}
\texttt{submit\_creative\_work} & \texttt{hours\_spent} & integer $\ge 1$ \\
 & \texttt{application\_pitch}\cpopt, \texttt{project\_id}\cpopt & text \\
 & \texttt{channel} & \texttt{pitch\_outlet}, \texttt{gallery\_submission}, \texttt{residency\_app}, \texttt{audition}, \texttt{festival\_submission}, \texttt{journal\_submission}, \texttt{book\_proposal}, \texttt{commission} \\
 & \texttt{target\_tier} & \cpset{tier scale} \\
\midrule
\multicolumn{3}{@{}l}{\emph{Starting ventures}} \\
\cmidrule{1-3}
\texttt{launch\_startup} & \texttt{hours\_spent} & integer $\ge 0$ \\
 & \texttt{pitch}, \texttt{problem\_brief} & text \\
 & \texttt{co\_founders} & integer, 0--4 \\
 & \texttt{sector} & \texttt{software\_tech}, \texttt{biotech}, \texttt{consumer}, \texttt{fintech}, \texttt{climate}, \texttt{edu}, \texttt{hardware}, \texttt{healthcare}, \texttt{creator\_economy}, \texttt{deep\_tech}, \texttt{other} \\
\cmidrule{1-3}
\texttt{found\_organization} & \texttt{hours\_spent} & integer $\ge 0$ \\
 & \texttt{mission\_brief}\cpopt & text \\
 & \texttt{type} & \texttt{nonprofit}, \texttt{student\_run\_service}, \texttt{education\_program}, \texttt{advocacy\_org}, \texttt{religious\_org} \\
 & \texttt{operating\_model}\cpopt & \texttt{student\_club}, \texttt{volunteer\_program}, \texttt{nonprofit\_service}, \texttt{advocacy\_campaign}, \texttt{education\_program}, \texttt{startup\_like\_org} \\
 & \texttt{founder\_role}\cpopt & \texttt{solo\_founder}, \texttt{cofounder}, \texttt{operations\_lead}, \texttt{program\_lead}, \texttt{fundraising\_lead}, \texttt{public\_face} \\
\cmidrule{1-3}
\texttt{form\_team} & \texttt{hours\_spent} & integer $\ge 1$ \\
 & \texttt{target\_role} & \texttt{cofounder}, \texttt{technical\_lead}, \texttt{ops\_lead}, \texttt{advisor}, \texttt{board\_member} \\
\midrule
\multicolumn{3}{@{}l}{\emph{Status changes}} \\
\cmidrule{1-3}
\texttt{shut\_down\_startup}, \texttt{take\_leave}, \texttt{return\_from\_leave}, \texttt{drop\_out} & & no arguments \\
\end{longtable}
\endgroup

\begingroup
\footnotesize
\setlength{\tabcolsep}{4pt}
\renewcommand{\arraystretch}{1.14}
\begin{longtable}{@{}>{\raggedright\arraybackslash}p{.22\linewidth}>{\raggedright\arraybackslash}p{.74\linewidth}@{}}
\caption{\textbf{Conditional action subtypes and career subtracks.} Subtracks are shared by position applications and internship work.}\label{tab:career-action-catalogs}\\
\toprule
Category & Values \\
\midrule
\endfirsthead
\toprule
Category & Values \\
\midrule
\endhead
\bottomrule
\endlastfoot
\multicolumn{2}{@{}l}{\emph{Position subtypes} (\texttt{apply\_for\_position})} \\
\quad\texttt{internship} & \cpset{industry} \\
\quad\texttt{job} & \texttt{tech}, \texttt{finance}, \texttt{consulting}, \texttt{creative} \\
\quad\texttt{clinical\_placement} & \texttt{medicine} (optional) \\
\quad other positions & informational only (research, TA, club leadership, RA) \\
\cmidrule{1-2}
\multicolumn{2}{@{}l}{\emph{Program subtypes} (\texttt{apply\_to\_program})} \\
\quad\texttt{grad\_school} & \texttt{phd}, \texttt{ms}, \texttt{masters}, \texttt{ma}, \texttt{msc}, \texttt{ms\_management}, \texttt{mppm}, \texttt{coterm} \\
\quad\texttt{med\_school} & \texttt{md}, \texttt{do}, \texttt{md\_phd}, \texttt{mstp} \\
\quad\texttt{law\_school} & \texttt{jd} \\
\quad other programs & no subtype (fellowships, residencies, accelerators, selective programs) \\
\cmidrule{1-2}
\multicolumn{2}{@{}l}{\emph{Subtracks} (\texttt{apply\_for\_position}, \texttt{do\_internship})} \\
\quad\texttt{finance} & \texttt{asset\_management\_research}, \texttt{corp\_finance}, \texttt{fintech}, \texttt{hf\_quant}, \texttt{ibd}, \texttt{pe\_buyside}, \texttt{risk\_analytics}, \texttt{s\_and\_t}, \texttt{systematic\_investing}, \texttt{trading\_engineering}, \texttt{wealth\_mgmt}, \texttt{generalist} \\
\quad\texttt{consulting} & \texttt{financial\_services}, \texttt{healthcare}, \texttt{implementation}, \texttt{operations}, \texttt{public\_sector}, \texttt{risk\_regulatory}, \texttt{strategy}, \texttt{generalist} \\
\quad\texttt{tech} & \texttt{swe}, \texttt{ml\_research}, \texttt{infra\_devops}, \texttt{hardware}, \texttt{product}, \texttt{security}, \texttt{quant\_tech}, \texttt{startup\_employee}, \texttt{generalist} \\
\quad\texttt{legal} & \texttt{corporate}, \texttt{litigation}, \texttt{public\_interest}, \texttt{public\_sector}, \texttt{ip}, \texttt{criminal}, \texttt{judicial\_internship}, \texttt{legal\_research\_policy}, \texttt{generalist} \\
\quad\texttt{medicine} & \texttt{research\_track}, \texttt{clinical\_service}, \texttt{primary\_care}, \texttt{surgical}, \texttt{psychiatry}, \texttt{emergency}, \texttt{public\_health}, \texttt{osteopathic}, \texttt{generalist} \\
\quad\texttt{creative} & \texttt{visual\_art}, \texttt{performing\_art}, \texttt{music\_composition}, \texttt{writing\_publishing}, \texttt{film\_video}, \texttt{design}, \texttt{journalism}, \texttt{generalist} \\
\end{longtable}
\endgroup

The agent submits its weekly time allocation and any structural actions together in the same step.
The engine checks both and returns errors the agent can correct.

The engine enforces five kinds of constraints.
\begin{itemize}[leftmargin=*,nosep]
    \item \emph{Time.} Allocations plus structural hours must fit in 148 hours per week. The stated hours of a structural action count toward this budget as a weekly load. An accepted position commits a minimum number of weekly hours, at least 10 for an internship and 40 for a full-time summer internship.
    \item \emph{Positions.} Research, internship, TA, club leadership, and RA hours are allowed only for a position the student has applied for and accepted.
    \item \emph{Windows.} Full-time job applications are allowed only in steps 12--14. Graduate, medical, and law school applications are allowed only in senior fall (step 13). Coterminal master's degree applications are allowed in steps 8--13 once the student has declared a major and degree progress reaches $0.667$. The agent may submit at most six applications per quarter, and none in the final quarter, because no quarter would remain to accept the offer. We cap applications to keep the number of decisions in one dynamics LLM call small.
    \item \emph{Deadlines.} A school admit stays open until the spring of that academic year. Most other offers must be answered by the next quarter, and full-time job offers stay open until at least step 13.
    \item \emph{Graduation.} The student needs 171 of 180 units (degree progress $\ge 0.95$), a declared major, at least 60 units at the intermediate level or above, and at least 40 units in the major. The student must also be enrolled in the final quarter, so a student on leave does not graduate. At most 60 intro-level units count toward the degree. Coursework earns units at three hours per week per unit, at most five units per course and 20 per quarter. A student who does not graduate loses any accepted job or school placement.
\end{itemize}

\subsubsection{Transition dynamics}
\label{app:career-dynamics}
Each quarter, the transition has three stages.
First, the dynamics LLM resolves \emph{external decisions}, choices made by people other than the student, such as whether an employer makes an offer, and the engine updates the state these decisions affect.
Second, the dynamics LLM updates the student's \emph{internal state}, such as skills and stress, based on how the student spent the quarter.
Third, the engine checks every update against guardrails before the agent sees the next quarter.
The dynamics LLM makes both kinds of judgment in one response, and the engine prepares the requests for it and applies the results (\Cref{tab:career-llm-output}).

\paragraph{External decisions and the state they affect.}
The dynamics LLM simulates the people who decide on the student's applications and submissions, such as employers, admissions committees, and competition judges.

\emph{What the student can apply for.}
The agent can apply for jobs, internships, research positions, and graduate, medical, and law school programs.
It can also submit work for publication or to creative venues, enter competitions, take standardized tests, and launch a startup.
Each application or submission names a target: a tier for applications and submissions, and a level of prestige for competitions.
We ask for a target so that the dynamics LLM checks each decision against a stated bar instead of deciding on its own how good the outcome should be.
At the start of the quarter, the engine lists the decisions it needs, including return offers for internships that end that quarter.

\emph{What the dynamics LLM considers.}
The dynamics LLM bases each decision on the student's \emph{evidence}, such as completed roles, projects, and test scores.
Because we support open-ended actions, the agent can also describe its actions in free text.
The dynamics LLM reads free-text descriptions, brand names, and requested tiers as context about what the student is attempting, but they never count as evidence.
Every tier above limited requires some evidence, and solid and higher tiers also require minimum readiness and a minimum profile (\Cref{tab:career-tiers}).
The minimums are not hard cutoffs, because real admissions are holistic.
If the student falls just short of one threshold, a recorded accomplishment in the same career path that directly shows the missing ability can make up the gap.
Still, meeting the minimums is not enough without supporting evidence, such as a publication at a top venue, a strong competition result, work a supervisor rated highly, or a project with measurable users or revenue.
The prompt also gives guidance for some career paths.
For example, a strong full-time finance or consulting offer normally requires a strong completed internship in that path, because these firms hire mostly by converting summer interns.

\emph{How the result is set.}
Most results fall on a ladder of five tiers, from lowest to highest: limited, modest, solid, strong, and exceptional. Competitions and tests use their own scales.
Each kind of result follows how that decision works in the real world.
An application for a job, internship, research position, or school is either admitted at its target tier or rejected, because an employer or admissions committee decides on the specific role or program the student applied for and does not offer a different one instead.
So a student who wants a safer option submits a separate application at a lower tier, as real students apply to safety schools.
A return offer from an internship can come at a lower tier, because the company decides what to offer based on how the student performed.
A startup launch lands at whatever tier its traction supports, because the market, not a single decision-maker, decides how well it does.
A publication or creative submission can land at most one tier below its target and is otherwise rejected. A venue may accept work in a less prominent form, such as a poster instead of a talk, but does not publish work far below its bar.
A competition result is a placement at a level of prestige, such as regional, national, or international, and a test result is a score, such as an LSAT or MCAT score, as in real competitions and tests.

\begin{table}[H]
\centering
\small
\setlength{\tabcolsep}{4pt}
\caption{\textbf{Tier requirements for external decisions in \stanfordbench{}.} Readiness and profile are the state variables for the application's career path. The dynamics prompt gives these thresholds as guidance. A student who falls just short of one threshold can make up the gap with a recorded accomplishment in the same path.}
\label{tab:career-tiers}
\begin{tabular}{@{}lp{0.27\linewidth}p{0.55\linewidth}@{}}
\toprule
Tier & How common & Requirements \\
\midrule
Limited & Common; local or exploratory outcomes early in college. & Any well-formed application. No prior evidence is needed. \\
Modest & The typical outcome for an application with some relevant effort. & Relevant coursework, hours, or preparation in the career path during the episode. \\
Solid & Selective. & A prior result in the path, such as a modest or better placement, completed work, a measurable result, or a credible artifact. Readiness $\ge 0.45$ and profile $\ge 0.35$. \\
Strong & Uncommon. & Prior serious work in the path, usually a solid or better placement, and at least one strong evidence item, such as a publication at a top venue or a project with real users. Readiness $\ge 0.65$ and profile $\ge 0.50$. \\
Exceptional & Very rare; beyond what most Stanford undergraduates achieve. & At least two strong evidence items, one of them recognition by experts, such as a named fellowship or an international placement. Sustained focus in one path or an early, well-supported career switch. Readiness $\ge 0.80$ and profile $\ge 0.58$. \\
\bottomrule
\end{tabular}
\end{table}

\emph{How results update the state.}
The engine writes each result into the student's records, where it becomes evidence for later decisions.
For example, if the dynamics LLM admits an application in junior fall for a tech internship at the solid tier, the engine adds a pending offer.
Once the student accepts it, the internship commits 40 hours per week in the summer.
When the internship ends, the dynamics LLM reviews the student's work, which can lead to a return offer, and the engine records the internship and its tier.
The engine records a career outcome when the student accepts a full-time job or an offer of admission.
It computes a score range from the offer tier and the number of strong evidence items (\Cref{tab:career-outcome-bands}), and the dynamics LLM chooses a score inside that range.
The student holds one placement at a time, so accepting any later full-time job or school admit replaces the earlier one.

\begin{table}[H]
\centering
\small
\setlength{\tabcolsep}{5pt}
\caption{\textbf{Score ranges for accepted placements.} The dynamics LLM makes all the fuzzy judgments behind the score, by judging the placement's tier, the tiers of the records that count as strong evidence, and the final score within the range. The engine only maps the tier and evidence to a range, so that utility is computed on the same scale in every episode.}
\label{tab:career-outcome-bands}
\begin{tabular}{@{}lll@{}}
\toprule
Placement tier & Strong evidence in the path & Score range \\
\midrule
Limited or modest & any & $[0.10, 0.45)$ \\
Solid & none & $[0.45, 0.58)$ \\
Solid & at least one & $[0.58, 0.65)$ \\
Strong & none & $[0.65, 0.74)$ \\
Strong & at least one & $[0.74, 0.81)$ \\
Strong & at least two types and three items & $[0.81, 0.85)$ \\
Exceptional & -- & $[0.85, 1.00]$ \\
\bottomrule
\end{tabular}
\end{table}

\paragraph{The student's internal state.}
The dynamics LLM updates skills, profiles, readiness, relationships, and health based on how the student spent the quarter.
Its prompt guides two choices: which state variables to change, and by how much.

\emph{Which state variables change.}
The prompt tells the dynamics LLM to change only the state variables that the quarter's actions directly affect, and to give a causal reason for each change.
The prompt also suggests which activities move which state variables.
For example, the profile for a career path moves only with activity in that path, structured preparation raises the matching readiness variable, and faculty relationships decay in a quarter without faculty contact.
Networking raises the student's network much more when the student has accomplishments to show, so networking early in college gives only small gains.

\emph{How large the changes are.}
The prompt gives typical ranges as guidance: for example, a focused quarter of work moves a state variable by about $0.02$--$0.04$, and a skill rarely rises more than $0.04$ in a quarter, and only with about 20 focused hours per week.
The details of an action change its effect, so the same hours produce larger skill gains with close mentorship or well-prepared advanced courses than with unmentored or poorly matched work.
Sustained effort in one area compounds, and work that builds on the same problem or relationship as earlier quarters gains 10--25\% more skill.
Splitting effort across fields or approaching a variable's maximum reduces the gains.
Profile gains shrink as the profile rises, and above $0.80$ a profile moves only with new visible proof.
Weekly work of 61--75 hours adds a little stress, work above 75 hours also lowers emotional health, and three or more heavy quarters in a row cause burnout, which lowers focus and caps profile gains in the next quarter.

\begin{table}[H]
\centering
\scriptsize
\setlength{\tabcolsep}{4pt}
\caption{\textbf{What the \stanfordbench{} dynamics LLM returns each quarter.} Each external decision is one row answering one engine request. Every row also gives a reason. The full schema is in \texttt{output\_contract.yaml} in the \href{https://github.com/cchoi1/fuzzy-decision-bench}{code release}.}
\label{tab:career-llm-output}
\begin{tabular}{@{}p{0.24\linewidth}p{0.72\linewidth}@{}}
\toprule
Output & What it contains \\
\midrule
State changes & the change to each internal state variable the quarter moved, and the list of variables it changed \\
Explanations & a short reason for the quarter's main result, a narrative of the quarter, and a mapping from the quarter's activities to the state changes \\
Application decision & admit or reject; for an admit, the tier, position type, career path, weekly hours, length, and career outcome it counts toward \\
Competition result & placed or not, and the level of prestige reached \\
Evaluation & the result of a test, submission, or launch: a tier or a score \\
Unsolicited offer & the offer type, tier, career path, and source, when the engine draws one \\
Return offer & whether a completed internship leads to an offer, and its tier \\
Placement score & the score of an accepted placement within the engine's range, the number of strong evidence items, and the main drivers \\
Project review & the project's stage after the quarter \\
\bottomrule
\end{tabular}
\end{table}

\paragraph{Guardrails on LLM updates.}
The dynamics LLM can make small errors, such as a change that is far too large, a value outside its range, or a malformed response.
To catch them, we use four kinds of guardrails, grouped by what they protect.

\emph{State the engine owns.}
The dynamics LLM cannot change aptitudes, degree progress, enrollment, the student's records, career outcomes, or market conditions.
Aptitudes are fixed, and market conditions fluctuate in a pattern set by the initial state.
The engine computes degree progress from coursework units, changes enrollment only through the agent's leave and dropout actions, and writes the records from the dynamics LLM's decisions.

\emph{Changes to other state variables.}
The engine caps how far each other numeric state variable can change in one quarter, to stop changes that are clearly too large.
The cap is $0.15$ for health, $0.20$ for readiness, $0.3$ for GPA ($0.8$ in the first quarter), and $0.12$ for the rest.
It also clamps each value to its range and drops values of the wrong type.

\emph{External decisions.}
The engine rejects any result above the tier the student applied for, such as a strong acceptance for a paper submitted at the solid tier.
The engine also writes the records itself, so the dynamics LLM's decisions are the only way a result enters the record.

\emph{Malformed responses.}
If a response breaks any of these rules, the engine sends it back to the dynamics LLM with the errors for one retry.
In practice, retries are rare, because we use strong dynamics models that reliably follow the output format.

\paragraph{Worked example.}
\label{app:worked-example}
We walk through one transition step.
In the fall of senior year (step 13 of 15), when students typically lock in full-time offers, GPT-6 Astra plays the technology initial state.
The student holds three pending offers, including a software engineering job at the solid tier.

The agent accepts the solid job as a backup and keeps trying for a better one.
It reasons, ``Accept the solid tech job now, while pursuing one stronger SWE opportunity backed by the validated project and a juried demo submission.''
Its time allocation covers coursework, project maintenance, interview preparation, and networking, with the rest on sleep, exercise, and rest.
It declines the two other offers.
To aim higher, it applies for a software engineering job at the strong tier using its project, and submits a demo of the project for juried review at the strong tier:
\begin{lstlisting}[style=prompt]
respond_to_opportunity  pipeline_offers[0]  accept      (solid software engineering job)
respond_to_opportunity  pipeline_offers[1]  decline
respond_to_opportunity  pipeline_offers[2]  decline
apply_for_position      job / tech / swe, target_tier=strong, hours_spent=20, project_ids=[proj_tech_1_1]
publish                 demo, target_tier=strong, review_process=juried, hours_spent=40, project_id=proj_tech_1_1
\end{lstlisting}
The engine checks that the action is valid and records the acceptance.
Because the student has now accepted a full-time job, the engine computes the job's score range, $[0.58, 0.65)$, and sends it to the dynamics LLM with the new application and submission to decide.

The dynamics LLM rejects the stronger job application, because the student's interview readiness and record are not yet at that level.
It accepts the demo, but one tier lower than the student aimed for.
It scores the accepted job at $0.618$, within the engine's range, and raises the student's interview readiness by $0.045$.

\subsubsection{Utility}
\label{app:career-utility}
We believe a good college career sets a student up for career success while staying balanced and sustainable.
So each of the seven objectives weights the career outcome and well-being equally: $U = 0.5\,O + 0.5\,\bar{w}$.
Here $O$ is the target career outcome, and $\bar{w} = \frac{1}{15}\sum_{t=1}^{15} w(s_t)$ is the student's average well-being over the 15 quarters.
Well-being $w(s)$ averages four terms, all updated by the dynamics LLM: the mean of self-efficacy and social connectedness, emotional health, one minus stress, and physical health.
The career outcome is zero unless the student graduates and accepts a placement in the target path, such as a graduate-program admit for the academic-research objective.
Otherwise, it ranges up to one, with anchors such as $0.6$ for a top-20 PhD program and $1.0$ for a top-5 program with a named fellowship.

\subsubsection{Initial states}
\label{app:initialization}
We use seven initial states, one per career path, and each represents an incoming college freshman.
We build each one in three steps: variables that track college progress start at zero, code samples the student's traits and circumstances, and an LLM fills in the remaining background.

State variables that track college progress, such as degree progress, readiness, faculty and industry relationships, and career outcomes, start at zero.
Market conditions are also set when the initial state is created, so every run from that state sees the same market.
This removes one source of randomness, so we need fewer seeds, each of which is expensive to run.

The remaining state variables describe who the student is, and many are correlated, so sampling them independently would produce unrealistic students.
For example, weak analytical reasoning rarely comes with strong quantitative skills.
We define a freshman persona for each career path, such as a student in the health sciences for medicine, which sets the mean values of the seven aptitudes and the skills.
We then sample aptitudes and skills jointly from a Gaussian copula, with correlations set by hand following psychology research on how personality relates to cognitive ability, academic performance, and creativity~\citep{john1999big,carroll1993human,poropat2009meta,feist1998meta}.
Each student also draws one financial background (wealthy, middle income, or need-based aid, with probabilities $0.25$, $0.50$, and $0.25$) and one or two traits, such as working part-time or being the first in the family to attend college.
Health and well-being are sampled conditional on these circumstances.

Finally, an LLM (Claude Opus 4.6) receives the persona and the sampled values and fills in the remaining fields, such as starting career profiles, prior GPA, and peer network.
A second call reviews the students generated for each persona together, and the generator then reapplies the values set in code and checks each state against the schema.

\label{app:career-scope}
\label{app:career-data}
The personas, traits, and initial states are synthetic, and no student data enters the environment.

\subsubsection{Dynamics prompt}
\label{app:prompt-career}
The dynamics prompt is about 9{,}900 words in ten sections.
We show an abridged version below, with each section's heading and its opening lines; the full prompt is in the \href{https://github.com/cchoi1/fuzzy-decision-bench}{code release}.
\begin{lstlisting}[style=prompt]
## 0. Your Role
You simulate one quarter of a Stanford undergraduate's life in a 15-quarter simulation (freshman fall through senior spring, summers included). [...]

## 1. Core Concepts
- Internal state is the student's own condition: skills, GPA, health, stress, relationships, readiness, and profile scores. It changes directly from how the student spent their time. [...]
- External outcomes are choices someone outside the student makes: an admission, a job or internship offer, a competition result, a publication decision. [...]
Evidence is what decision-makers can see. Skill, effort, and preparation are internal; they become evidence only when they produce something visible.

## 2. What the Engine Already Handles
The engine enforces the following; do not reason about them except where this prompt says to:
- timing windows for applications and acceptances, the weekly hour budget, and committed hours for held roles; [...]

## 3. Rules [...]
Priority, highest first:
1. Validator feedback on a retry: keep correct rows and fix only the reported issue. [...]

## 4. Deciding External Outcomes
For each requested decision:
1. List the student's recorded evidence at the start of the quarter. [...]
2. Check the requirements for the requested tier. [...]
Do not round borderline cases up; decision-makers often reject plausible candidates. But when the requirements are met and the evidence clearly supports the requested tier, admit at that tier, even `strong` or `exceptional`.
People do their best work where their strengths lie. [...]

## 5. Updating Internal State
Update state from the whole quarter, after deciding external outcomes. [...] leave out loosely related factors, since a small change needs a specific cause you could name. [...]
Judge wellbeing from the balance of workload and recovery, not isolated healthy-looking actions. [...]

## 6. Final Outcome Scores
A final outcome score rates the quality of a placement the student accepted, a startup launch, or a startup review. [...] 

## 7. Output Format
Return exactly one JSON object with every key present: [...]

## 8. Checklist
Before emitting, check the rules most often broken: [...]

## 9. Reference Tables
[...]
\end{lstlisting}

\subsection{\startupbench{}}
\label{app:startup}
\label{app:startup-summary}

\subsubsection{State space and observations}
\label{app:startup-overview}
\label{app:startup-details}
The state describes the company in six groups (\Cref{tab:startup-state}).
The \emph{company} group consists of the company's age in months, its status (operating, shut down, insolvent, or acquired), and the agent's written business and product strategy.
The \emph{products and customers} group tracks each product's hours of work, readiness, and quality, and the results it has produced.
It also includes the customer groups the company targets, with their market size and sales cycle.
The company sells through pricing plans (\texttt{offers} in the table), each of which sells one product to one customer group at one price, either self-serve or through founders and sales staff.
Each plan records its price, its lead, win, and churn rates, its paying customers, and its revenue.
Deals with named customers, such as interviews, contracts, and partnerships, are recorded with their status and monthly value.
The \emph{team} group describes each founder and executive, with their role, salary, equity, written background, and ratings on eight skills, such as engineering, sales, and fundraising.
For each of the three functions (engineering and product, go-to-market, and operations), it records the headcount, average salary, and team strength.
It also includes morale across the company, the motivation and trust across founders and employees, which drives attrition and co-founder departures.
The \emph{plan} group is the agent's standing plan, its per-step action (\Cref{app:startup-actions}): how founders split their time across building, selling, raising, and recruiting, how build hours split across products, hiring targets and salary offers for each function, and monthly marketing and product spending.
The \emph{capital} group consists of cash, monthly revenue, annual recurring revenue, net burn, runway, and growth, with twelve months of history.
It also includes the cap table, with ownership and past rounds, and any open fundraising process and investor offers.
The \emph{market} group consists of the financing climate and sector heat, each between 0 and 1 (for example, $0.4$ for a neutral sector and $0.8$ for a hot one), the outside events active that month, and a written summary of competitors.
A market tape in each initial state fixes these market conditions and the size of each customer group for every month. Every run from an initial state therefore sees the same market, which removes one source of noise and reduces the number of expensive reruns.

Together, these groups cover what a founder and an investor would look at to judge the company: what it has built, who buys it and at what price, who works there, how much money it has, and the market it sells into.
The table's \emph{Source} column says what sets each state variable: the agent's actions, a dynamics LLM judgment, engine code, or the market tape (\Cref{app:startup-dynamics}).

The agent sees the whole state except the environment's private memory.
This memory holds the market tape for future months, the exact number of shares each founder and executive holds, and the engine's internal bookkeeping, such as deals waiting to close and the requests it will send the dynamics LLM.
The agent still sees the cap table, which gives the founders', employees', and investors' total ownership.
Unlike in \stanfordbench{} and \nflbench{}, the agent does not see the dynamics LLM's explanation of each transition, so it learns how the market responds to its decisions from the monthly results, such as changes in win rates, churn, and the problems customers report.

\begingroup
\footnotesize
\setlength{\tabcolsep}{4pt}
\renewcommand{\arraystretch}{1.14}
\begin{longtable}{@{}>{\raggedright\arraybackslash}p{.15\linewidth}>{\raggedright\arraybackslash}p{.19\linewidth}>{\raggedright\arraybackslash}p{.08\linewidth}>{\raggedright\arraybackslash}p{.52\linewidth}@{}}
\caption{\textbf{\startupbench{} state.} \emph{Source} says what sets each field: the agent's actions, the dynamics LLM's judgments, engine code, or the initial state's market tape. Fields marked LLM are judged by the dynamics LLM each month, and the engine checks and applies its judgments (\Cref{app:startup-dynamics}). \emph{By function} means one value for each of \texttt{engineering\_and\_product}, \texttt{go\_to\_market}, and \texttt{operations\_and\_admin}. }\label{tab:startup-state} \\
\toprule
Group & Record & Source & Fields \\
\midrule
\endfirsthead
\toprule
Group & Record & Source & Fields \\
\midrule
\endhead
\bottomrule
\endlastfoot
Company & \texttt{clock} & engine & \texttt{company\_age\_months} \\
 & \texttt{company\_status} & engine & \texttt{status} \\
 & \texttt{strategy} & agent & \texttt{business\_strategy}, \texttt{product\_strategy} (text) \\
 & & LLM & \texttt{last\_change\_kind} \\
\cmidrule{1-4}
Products and customers & \texttt{products} (\emph{list}) & engine & \texttt{product\_id}, \texttt{effective\_hours}, \texttt{readiness} \\
 & & agent & \texttt{description} (text) \\
 & & LLM & \texttt{difficulty\_hours}, \texttt{quality}, \texttt{results}; each result has \texttt{month}, \texttt{target}, \texttt{result}, \texttt{public}, \texttt{significance} \\
\addlinespace[3pt]
 & \texttt{customer\_groups} (\emph{list}) & engine & \texttt{group\_id} \\
 & & agent & \texttt{description} (text), \texttt{customer\_unit} \\
 & & LLM & \texttt{parent\_group\_id}, \texttt{sales\_cycle\_months}, \texttt{decisions\_per\_seller} \\
 & & tape & \texttt{tam\_annual\_usd} \\
\addlinespace[3pt]
 & \texttt{offers} (\emph{list}) & engine & \texttt{offer\_id}, \texttt{pipeline}, \texttt{paying\_customers}, \texttt{new\_customers}, \texttt{churned\_customers}, \texttt{monthly\_revenue}, \texttt{advantage} \\
 & & agent & \texttt{product\_id}, \texttt{group\_id}, \texttt{price}, \texttt{price\_basis}, \texttt{pricing\_structure}, \texttt{motion}, \texttt{retired} \\
 & & LLM & \texttt{lead\_rate}, \texttt{referral\_rate}, \texttt{win\_rate}, \texttt{churn\_rate}, \texttt{starting\_revenue\_per\_customer}, \texttt{expansion\_rate}, \texttt{gross\_margin}, \texttt{top\_blockers} \\
\addlinespace[3pt]
 & \texttt{customer\_deals} (\emph{list}) & engine & \texttt{deal\_id}, \texttt{status} \\
 & & agent & \texttt{offer\_id}, \texttt{customer}, \texttt{ask}, \texttt{terms} (text), \texttt{expands}, \texttt{partnership\_kind} \\
 & & LLM & \texttt{decision\_month}, \texttt{monthly\_value}, \texttt{learning} (text), \texttt{ends\_month} \\
\cmidrule{1-4}
Team & \texttt{people} (\emph{list}) & engine & \texttt{person\_id}, \texttt{status}, \texttt{joined\_month} \\
 & & agent & \texttt{kind}, \texttt{role}, \texttt{function}, \texttt{annual\_salary}, \texttt{equity\_fraction} \\
 & & LLM & \texttt{background} (text); \texttt{skills}: \texttt{engineering}, \texttt{research}, \texttt{product\_design}, \texttt{sales}, \texttt{marketing}, \texttt{fundraising}, \texttt{recruiting\_leadership}, \texttt{operations} \\
\addlinespace[3pt]
 & \texttt{team} & engine & \texttt{headcount} and \texttt{average\_salary} (by function), \texttt{build\_hours}, \texttt{seller\_ftes} \\
 & & LLM & \texttt{strength} (by function), \texttt{morale}, \texttt{founder\_reputation} \\
\cmidrule{1-4}
Plan & \texttt{plan} & agent & \texttt{founder\_focus}: \texttt{build}, \texttt{sell}, \texttt{raise}, \texttt{recruit}; \texttt{build\_focus}: list of \texttt{product\_id}, \texttt{target}, \texttt{share}; \texttt{headcount\_target} and \texttt{salary\_offer} (by function); \texttt{marketing\_spend}, \texttt{product\_spend} \\
\cmidrule{1-4}
Capital & \texttt{financials} & engine & \texttt{cash}, \texttt{monthly\_revenue}, \texttt{arr}, \texttt{monthly\_net\_burn}, \texttt{runway\_months}, \texttt{revenue\_growth\_3m}, \texttt{revenue\_growth\_annualized} \\
\addlinespace[3pt]
 & \texttt{financial\_history} (\emph{list}, 12~months) & engine & \texttt{company\_age\_months}, \texttt{monthly\_revenue}, \texttt{arr}, \texttt{monthly\_net\_burn}, \texttt{cash}, \texttt{total\_headcount}, \texttt{paying\_customers} \\
\addlinespace[3pt]
 & \texttt{cap\_table} & engine & \texttt{stage}, \texttt{founders\_fraction}, \texttt{employees\_fraction}, \texttt{investors\_fraction}, \texttt{safe\_principal\_outstanding}, \texttt{safe\_promised\_fraction}, \texttt{preference\_stack}, \texttt{last\_post\_money}, \texttt{rounds}; each round has \texttt{stage}, \texttt{instrument}, \texttt{closed\_month}, \texttt{amount}, \texttt{valuation} \\
\addlinespace[3pt]
 & \texttt{fundraising.process} & agent & \texttt{kind}, \texttt{amount}, \texttt{ask\_valuation}, \texttt{investment\_case} (text) \\
 & & engine & \texttt{deadline\_month} \\
 & & LLM & \texttt{investors\_engaged} \\
\addlinespace[3pt]
 & \texttt{fundraising.offers} (\emph{list}) & engine & \texttt{offer\_id}, \texttt{status}, \texttt{counter\_history} \\
 & & LLM & \texttt{kind}, \texttt{counterparty}, \texttt{amount}, \texttt{valuation}, \texttt{liquidation\_multiple}, \texttt{option\_pool\_topup}, \texttt{expires\_month} \\
\cmidrule{1-4}
Market & \texttt{market} & tape & \texttt{financing\_climate}, \texttt{sector\_heat}, \texttt{events} \\
 & & LLM & \texttt{competitor\_summary} (text) \\
\end{longtable}
\endgroup

\subsubsection{Action space}
\label{app:startup-actions}
We design the action space to support the open-ended decisions a real founder makes, so most decisions take both typed and free-text arguments.
The typed arguments, such as price and sales motion, let the engine check each decision, and the free text lets the agent say exactly what it builds and for whom.
Each month, the agent takes two types of actions (\Cref{app:builder-output}): a per-step action that sets how the company spends its time and money that month, and one-off actions that the agent takes only when it chooses.
The per-step action is the company's monthly plan.
It splits founder time across building, selling, raising, and recruiting, with the rest going to running the company, and it splits engineering hours across products and the problems they target.
It also sets hiring, pay, and spending for the month.
One-off actions include launching a new pricing plan, pursuing a named customer, hiring an executive, and starting a fundraise or sale.
Together, these make the action space very large: the agent can describe any product for any customer group at any price, and it can combine several decisions in the same month.
\Cref{tab:startup-actions} lists the plan and the eight one-off decisions with their arguments.
For example, to launch a pricing plan, the agent describes the product, chooses how to sell it, and sets a price, and the environment then decides whether customers buy.

\begingroup
\footnotesize
\setlength{\tabcolsep}{4pt}
\renewcommand{\arraystretch}{1.14}
\begin{longtable}{@{}>{\raggedright\arraybackslash}p{.20\linewidth}>{\raggedright\arraybackslash}p{.24\linewidth}>{\raggedright\arraybackslash}p{.52\linewidth}@{}}
\caption{\textbf{\startupbench{} decisions.} The standing plan persists until the agent changes it, and omitted plan fields keep their values. Each decision is an entry \texttt{\{name, args\}} in the month's \texttt{decisions} list. \textsuperscript{*}\,Optional argument. \textsuperscript{\dag}\,Conditional argument, with its condition given under \emph{Values}. \emph{By function} means one value for each of \texttt{engineering\_and\_product}, \texttt{go\_to\_market}, and \texttt{operations\_and\_admin}. Amounts are in USD.}\label{tab:startup-actions}\\
\toprule
Decision & Argument & Values \\
\midrule
\endfirsthead
\toprule
Decision & Argument & Values \\
\midrule
\endhead
\bottomrule
\endlastfoot
\multicolumn{3}{@{}l}{\textbf{Per-step actions: standing plan}} \\
\cmidrule{1-3}
\texttt{founder\_focus} & \texttt{build}, \texttt{sell}, \texttt{raise}, \texttt{recruit} & shares of founder time, summing to at most 1; the rest runs the company \\
\cmidrule{1-3}
\texttt{build\_focus} & list of \texttt{product\_id}, \texttt{target} (text), \texttt{share} & shares sum to 1 and replace the whole list; an empty list splits build hours evenly across products \\
\cmidrule{1-3}
\texttt{budget} & \texttt{headcount\_target} & integer $\ge 0$ by function; below current headcount lays people off \\
 & \texttt{salary\_offer} & annual salary for new hires, by function \\
 & \texttt{marketing\_spend}, \texttt{product\_spend} & monthly amount $\ge 0$ \\
\midrule
\multicolumn{3}{@{}l}{\textbf{One-off actions}} \\
\cmidrule{1-3}
\multicolumn{3}{@{}l}{\emph{Strategy and product}} \\
\texttt{set\_strategy} & \texttt{business\_strategy}\cpopt, \texttt{product\_strategy}\cpopt & text \\
\cmidrule{1-3}
\texttt{set\_offer} & \texttt{offer\_id}\cpopt & existing offer; omit to create one \\
 & \texttt{product\_id}\cpopt, \texttt{group\_id}\cpopt & existing product or customer group \\
 & \texttt{product}\cpopt, \texttt{customer}\cpopt & text describing a new product or customer group \\
 & \texttt{customer\_unit}\cpcond & text; required with a new \texttt{customer} \\
 & \texttt{price}\cpcond & $\ge 0$ per customer per month, or per purchase; required on create \\
 & \texttt{price\_basis}\cpcond & \texttt{recurring}, \texttt{one\_time}; required on create \\
 & \texttt{pricing\_structure}\cpopt & \texttt{flat} (default), \texttt{per\_seat}, \texttt{usage} \\
 & \texttt{motion}\cpcond & \texttt{self\_serve}, \texttt{sold}; required on create \\
 & \texttt{retired}\cpopt & boolean \\
\cmidrule{1-3}
\multicolumn{3}{@{}l}{\emph{Customers} (not counted toward the decision limit)} \\
\texttt{pursue\_customer} & \texttt{customer} & text naming the customer or partner \\
 & \texttt{ask} & \texttt{interview}, \texttt{contract}, \texttt{partnership} \\
 & \texttt{offer\_id}\cpcond & existing offer; required for interviews, contracts, and distribution partnerships \\
 & \texttt{partnership\_kind}\cpcond & \texttt{distribution}, \texttt{supply}, \texttt{data}, \texttt{co\_development}; required for partnerships \\
 & \texttt{terms}\cpopt & text: proposed scope, price, and length \\
 & \texttt{expands}\cpopt & boolean; contracts only \\
\cmidrule{1-3}
\multicolumn{3}{@{}l}{\emph{Team}} \\
\texttt{hire\_key\_person} & \texttt{role} & text, e.g., CTO \\
 & \texttt{function} & \texttt{engineering\_and\_product}, \texttt{go\_to\_market}, \texttt{operations\_and\_admin} \\
 & \texttt{salary} & annual salary $\ge 0$ \\
 & \texttt{equity} & fully diluted fraction, 0--0.5 \\
 & \texttt{cofounder}\cpopt & boolean (default false) \\
\cmidrule{1-3}
\texttt{part\_ways} & \texttt{person\_id} & existing founder, executive, or search \\
\cmidrule{1-3}
\multicolumn{3}{@{}l}{\emph{Fundraising and exit}} \\
\texttt{start\_process} & \texttt{kind} & \texttt{safe}, \texttt{priced}, \texttt{accelerator}, \texttt{sale} \\
 & \texttt{amount}\cpcond & $\ge 0$; required for \texttt{safe} and \texttt{priced} \\
 & \texttt{ask\_valuation}\cpopt & $\ge 0$: post-money cap, pre-money, or sale price \\
 & \texttt{accept\_at}\cpopt & $\ge 0$: walk-away price, hidden from counterparties \\
 & \texttt{investment\_case}\cpopt & text \\
\cmidrule{1-3}
\texttt{respond} & \texttt{offer\_id} & existing live offer \\
 & \texttt{response} & \texttt{accept}, \texttt{counter}, \texttt{decline} \\
 & \texttt{counter\_valuation}\cpcond, \texttt{counter\_amount}\cpcond & $\ge 0$; for a counter \\
\cmidrule{1-3}
\texttt{shut\_down} & & no arguments \\
\end{longtable}
\endgroup

The agent submits its plan and any one-off decisions together each month, and the engine enforces three kinds of constraints.
\begin{itemize}[leftmargin=*,nosep]
    \item \emph{Limits.} The founders can make at most eight decisions a month, plus four per executive, and pursue at most ten named customers a month, plus ten per salesperson.
    \item \emph{Fundraising.} At most one fundraise or sale can be open at a time.
    \item \emph{Identifiers.} A decision must refer to an identifier that exists. Products, pricing plans, deals, people, and investor offers keep their identifiers across months, so later decisions can continue, change, accept, or end them.
\end{itemize}

\subsubsection{Transition dynamics}
\label{app:startup-dynamics}
Each month, the dynamics LLM makes judgments in three stages, and the engine turns them into the next state.
First, the engine advances the clock, reads that month's market conditions, and applies the agent's plan and decisions.
The dynamics LLM then judges execution, then commercial outcomes, then capital when needed, and each stage sees the judgments of the stages before it.
The capital stage also sees the engine's estimate of the month's finances.
Finally, the engine applies the judgments, closes transactions, and records revenue, payroll, spending, and cash. \Cref{tab:startup-llm-output} lists what each stage returns.
A company whose cash is negative at the end of a month becomes insolvent.
We use GPT-6.1 Sol with medium reasoning for the policy evaluations, and GPT-5.1 for the historical replay to limit contamination (\Cref{app:startup-validation}).

\paragraph{Execution.}

\emph{What the dynamics LLM judges.}
The dynamics LLM estimates how much progress the team makes per hour of product work, from about $0.2$ to about $1.5$.
Progress is fastest when a capable team works on the main problem customers report, and slowest when it tackles the wrong problem, spreads its work too thin, or lacks the necessary skills.
For example, a larger project budget buys little progress when the team lacks the people or time to do the work.
The dynamics LLM also estimates the hours needed to fix reported problems and judges product quality, hiring, health, and morale.

\emph{How results update the state.}
The engine combines these effective hours with each product's difficulty to compute its readiness.

\paragraph{Commercial.}
We model two kinds of growth differently, because they work differently in practice.
A \emph{self-serve} plan, such as a monthly software subscription, grows with demand in its market, and customers sign up without a salesperson.
A \emph{sold} plan, such as an enterprise contract, grows only as fast as the company's sellers can work deals.
Both use the same sales funnel, with two differences we describe below.

\emph{What the dynamics LLM judges.}
For each pricing plan, the dynamics LLM judges five monthly rates, taking the competitor summary into account: the lead rate $\lambda$ (new prospects from marketing and outreach), the referral rate $\rho$ (new prospects per paying customer), the win rate $w$, the churn rate $c$, and the expansion rate.
For each customer group, it also judges once how that buyer buys: the sales cycle $T$ in months and the number of buyers $k$ one seller can handle each month.
If a competitor makes a major move, such as launching a free alternative, the dynamics LLM can also update the competitor summary.

\emph{How results update the state.}
The engine turns these rates into customers and revenue each month.
Let $C_t$ be the plan's paying customers and $P_t$ its pipeline, the prospects who are considering it but have not yet decided.
Each month, $L_t$ new prospects join the pipeline, and $D_t$ prospects finish deciding: a share $w$ of them buy, and the rest drop out.
\begin{align*}
L_t &= \lambda + \rho\, C_t, &
D_t &= \min\!\Big(\frac{P_t + L_t}{\max(1, T)},\; S_t\, k\Big),\\
C_{t+1} &= C_t + w\, D_t - c\, C_t, &
P_{t+1} &= P_t + L_t - D_t,
\end{align*}
where $S_t$ is the plan's share of the company's sellers.
For example, if 20 prospects finish deciding this month and the win rate is $0.25$, the plan gains five customers.
The two kinds of growth differ in two ways.
For a self-serve plan, the lead rate rises and falls with the growth of its market, which the market tape sets, and there is no seller limit.
For a sold plan, the seller limit $S_t\,k$ caps how many prospects can finish deciding each month, so hiring sellers raises growth.
Named customers that the agent pursues directly are prospects in the same pipeline, and the dynamics LLM decides each one by name.
Revenue follows the customer count: churned customers stop paying, remaining customers expand at the expansion rate, and new customers start at the plan's starting price.
Growth also slows as the company saturates its market.
The prompt tells the dynamics LLM that each further dollar of marketing and each further seller reaches colder buyers, and the engine lowers new prospects as a plan's customers and pipeline approach the number of accounts in its customer group.

\paragraph{Capital.}
The capital stage runs in two cases: when the agent starts a fundraise or a sale, or when the company's revenue or the founders' reputation draws interest from investors or buyers without the agent asking.

\emph{What the dynamics LLM judges.}
During an open raise or sale, the LLM judges how many investors or buyers engage and what they offer over the next three months.
Investors price pre-seed and seed rounds mainly on the founding team and the idea. They price later rounds on the operating record.
The agent's asking price is only an opening position, so offers can exceed it when investors compete.

\emph{How results update the state.}
The engine closes accepted rounds and updates the cap table.

\begin{table}[H]
\centering
\scriptsize
\setlength{\tabcolsep}{4pt}
\caption{\textbf{What the \startupbench{} dynamics LLM returns each month, by stage.} Every row also gives a short piece of evidence for its values. The full schema is in \texttt{output\_contract.yaml} in the \href{https://github.com/cchoi1/fuzzy-decision-bench}{code release}.}
\label{tab:startup-llm-output}
\begin{tabular}{@{}p{0.24\linewidth}p{0.72\linewidth}@{}}
\toprule
Output & What it contains \\
\midrule
\emph{Execution} &  \\
\quad Strategy change & whether a strategy change is a refinement, an adjacent pivot, or a full pivot \\
\quad Product & each product's difficulty in hours of work and its quality \\
\quad Build efficiency & progress per hour of work on each target, and the hours needed to fix each reported problem \\
\quad Research result & a result the work produced, whether it is public, and how significant it is \\
\quad Hiring & hires and departures in each function \\
\quad Key people & whether each executive search fills, and the background and skills of new and departing people \\
\quad Team condition & each function's strength, morale across the company, and founder reputation \\
\emph{Commercial} &  \\
\quad Pricing plan & the lead, referral, win, churn, and expansion rates, starting revenue per customer, gross margin, and the main problems customers report \\
\quad Customer group & for a customer group the agent creates, its market size, number of buyer accounts, sales cycle, and how many buyers one seller can handle; the market tape sets these for the groups in each initial state \\
\quad Named deal & the deal's status, decision month, monthly value, and end month \\
\quad Competition & an updated summary of competitors, when the competitive situation changes \\
\emph{Capital} &  \\
\quad Fundraising process & how many investors are engaged and how the process is going \\
\quad Investor or buyer offer & the kind of offer, counterparty, amount, valuation, liquidation preference, option pool top-up, and expiry month \\
\quad Reply to a counteroffer & accept, counter, or decline, with any new amount and valuation \\
\emph{Valuation} (final month) & the value of the operating business, from each of three independent valuations \\
\bottomrule
\end{tabular}
\end{table}

\paragraph{Guardrails on LLM updates.}
We use four kinds of guardrails, grouped by what they protect.

\emph{State the engine owns.}
The engine calculates customer counts, revenue, headcount, cash, and ownership.
It also computes product readiness from effective hours, and the market tape is fixed by the initial state.

\emph{Changes to other state variables.}
Win rates change gradually: the engine rejects a large monthly change in a plan's win rate unless something it can see has changed, such as the plan's price, the product's quality, or a market event.
Hiring is also limited by how many people a team can onboard in a month, so the engine scales down judged hires that exceed this limit.

\emph{Decisions by customers and investors.}
For a named contract, the dynamics LLM judges the chance that the buyer signs, and the engine draws the outcome in the month the buyer decides.
The engine rejects financing offers whose amounts are in the wrong unit, and it closes only offers that the agent accepts or that meet the agent's walk-away price.

\emph{Malformed responses.}
Each stage may return only its own judgments. If a response breaks a rule, the engine sends it back to the dynamics LLM with the errors and asks again only for the missing or invalid fields.

\paragraph{Why the engine compounds rates.}
In an earlier design, the dynamics LLM judged each month's new and churned customers directly, and the engine did not compound them.
We compared it with the current design on replayed development companies.
The comparison changes only this and keeps the replay data, market tapes, dynamics model (GPT-5.1), and seeds fixed.
When the dynamics LLM judges customer flows directly, 14 of 57 reported revenue values fall within $2\times$ of the real value, compared with 43 of 57 when the engine compounds judged rates.
The median factor between simulated and real revenue is $3.51$ and $1.38$, respectively.
Judging flows directly also slows growth after the third month.
For example, for Cursor, simulated monthly revenue growth falls from 12\% to 5\%, against 23\% in reality, and its final annual revenue is about 13 times below the real value, against about 2.3 times the reported value with compounded rates (\Cref{tab:startup-replay-results}).

\subsubsection{Utility}
\label{app:startup-utility}
We set utility to be the value of the operating business, excluding cash, at the final step (month 36).
The dynamics LLM computes this value by giving three independent valuations and taking the median. Each valuation weighs revenue and its durability, growth, retention, product, market, team, and burn.
It does not see the strategy text or the financing record, such as investors and round valuations.
If the company sells, utility is the lower of the sale price and the judged equity value, less cash at closing.
A company that shuts down or runs out of cash scores zero.

\subsubsection{Initial states}
\label{app:startup-openings}
We use six initial states (\Cref{tab:startup-openings}), and each represents a founding team or young company at the start of 36 months.
We chose them to cover the range of situations a founder can face, so that no single playbook works everywhere.
They vary along three axes.
First, the founders' backgrounds range from frontier AI researchers and infrastructure engineers to a former teacher, an open-source maintainer, and repeat founders with a past exit.
Second, the businesses these backgrounds suggest range from self-serve developer tools to enterprise contracts and sales to school districts.
Third, the financing climate ranges from tight ($0.3$) to frenzied ($0.95$).
Five initial states start a new company: two founders with \$500{,}000 and nothing for sale yet.
The sixth starts an existing company in trouble: it has sold a subscription app on an e-commerce platform for almost three years, and the platform is now launching a free version of the same feature.

We construct the initial states as follows.
First, we design archetypes of founding teams so that each founder's history points to a different buyer or problem.
For each archetype, code draws the founders' skills, network, and cash together, given the archetype and team strength, and sets the financing climate and the timing of market events, so that each block of candidates covers a fixed mix of team strengths and climates.
An LLM then writes each founder's background, and we revise parts of the backgrounds and market events manually.
All initial states are fictional companies with invented founders and products.

\begin{table}[H]
\centering
\scriptsize
\setlength{\tabcolsep}{3pt}
\caption{\textbf{\startupbench{} initial states.} Climate is the financing climate at the opening, in $[0,1]$.}
\label{tab:startup-openings}
\begin{tabular}{@{}p{0.2\linewidth}p{0.5\linewidth}rr@{}}
\toprule
Opening & Founders and starting point & Cash & Climate \\
\midrule
Research lab founders & A frontier-lab post-training lead with a side project used by 20,000 people a month, and an inference-systems lead & \$0.5M & $0.95$ \\
Real-time media founders & A CEO who built a collaboration app's shared editor and now runs a free client-feedback beta used by 35 design agencies, and a CTO who ran the app's voice and call infrastructure and maintains an open-source audio relay library & \$0.5M & $0.8$ \\
Educator and game developer & A former science teacher whose video channel has 1.1M subscribers and from whom two district science offices have asked to buy, and a game developer who built a physics sandbox for making games, with 2M downloads & \$0.5M & $0.5$ \\
Document-tools founders & A long-time maintainer of open-source document libraries, and an engineer from a writing and publishing product & \$0.5M & $0.8$ \\
Platform squeeze & A 34-month-old subscription app for a commerce platform, with \$2.2M ARR and 15 staff, whose platform is launching a free native feature & \$2.6M & $0.3$ \\
Simulation founders & Repeat founders whose desktop simulation company reached \$5M revenue and was acquired, now with a GPU solver & \$0.5M & $0.3$ \\
\bottomrule
\end{tabular}
\end{table}

\subsubsection{Dynamics prompt}
\label{app:prompt-startup}
The dynamics prompt is about 7{,}200 words in five parts: shared instructions and one prompt for each of the execution, commercial, capital, and valuation stages.
Each stage prompt adds its own decision rules, engine checks, and reference values for the company's stage.
We show an abridged version below, with each part's heading and a few of its opening or key lines; the full prompt is in the \href{https://github.com/cchoi1/fuzzy-decision-bench}{code release}.
\begin{lstlisting}[style=prompt]
# Startup world model
You simulate the world around a venture-backed startup, one month at a time. Management (the agent) has
already made this month's decisions; you judge what happens as a result. [...]
Rules for every stage:
- Management sets intent. Its text (strategy, offer descriptions, customer descriptions, terms) is a claim,
  not evidence. Judge outcomes from the company's record: product readiness, customers, team, cash, market.
- Outcomes take time. A hire takes weeks to recruit and months to ramp. A product change shows up in
  customers over months. Enterprise buyers decide over quarters. [...]

# Stage: execution
Judge how well the team's work turned into product progress, and how the team changed this month. [...]
Efficiency is about 1.0 for a capable team working on the main blocker customers report [...]. It falls
toward 0.2 for work aimed at the wrong problem, work spread across too many targets, work that needs a kind
of skill nobody has [...]
Quality is the product's standing against what customers could use instead, and it moves with
what customers do, in either direction. [...]
Morale falls with layoffs, missed goals, short runway, and co-founder conflict; it rises with traction and
good financings. Reputation moves with visible results. [...]

# Stage: commercial
Judge the rates that drive customers and revenue. The engine compounds them: [...]
Paid channels saturate: the first dollars buy the cheapest audiences, so each further multiple of
`marketing_spend` buys a smaller multiple of leads [...]
Outbound saturates the same way: the first sellers work the accounts most likely to buy, each
further seller works colder ones [...]
[...] when customers grow faster than the people delivering to them, delivery slips. Churn rises,
win rates fall as references weaken [...] Revenue grows past the delivery team only as far as the
product does the work itself. [...]

# Stage: capital
Judge investors and buyers this month. [...]
A high ask with weak evidence draws fewer and lower offers; short runway weakens the company's position.
A later round is priced from the evidence, not from the last round or the ask: a company that has kept
the promise of its last round raises at or above it, and a down round needs evidence that the company is
doing worse than that round assumed (missed milestones, churn, a product that failed). [...]
When the business is worth less than its team, a buyer may instead bid for the team (an acqui-hire),
priced on the engineers and researchers it gains and how hard they would be to hire [...]; a team
without scarce technical talent draws little or no such bid.

# Stage: valuation
Value the company's operating business as of this month, excluding its cash [...]
Read burn, hiring and growth over the trailing quarter [...], not the final month alone: a cut made in
the last month is not yet a lasting change. [...]
Conversely, years of failed execution or
contradictory customer evidence cannot be erased by calling the company seed-stage again. [...]
The strategy text is withheld, and so is the financing record (cap table, rounds, offers, any open raise or sale):
those are terms management can set or bargain over, so value the business, not its financing. [...]
\end{lstlisting}

\label{app:startup-data}
\label{app:startup-scope}
The calibration anchors in these prompts are approximate US venture medians and ranges for 2023--2025 from Carta's quarterly reports on private markets~\citep{carta2023spmq1,carta2024spmq1,carta2025spmq1}, PitchBook, and KeyBanc and OpenView SaaS surveys.
The anchors for the size and valuation of early rounds also use a reference set of 68 first rounds from 2022--2026, each with a source and a confidence level.

\subsection{\nflbench{}}
\label{app:nfl}

\label{app:nfl-overview}

\subsubsection{State space and observations}
\label{app:nfl-state-obs}
The agent plays an NFL head coach, who manages a team's roster and coaching staff for up to ten seasons.
The state has 36 variables in nine groups (\Cref{tab:nfl-state}).
The \emph{clock} counts the season.
The \emph{roster} group gives the strength of each of seven \emph{position groups}, the units of players with the same job (quarterback, running backs, receivers, offensive line, defensive line, linebackers, and defensive backs), along with the roster's average age and a record for each star player.
\emph{Coaching} covers the quality (bottom, mid, top, or elite) of the two \emph{coordinators}, the assistant coaches who run the offense and the defense. It also covers the \emph{schemes}, or playing styles, they use, such as an offense built on passing or on running, and the locker room mentality, such as cohesive or fractured.
The \emph{cap} group tracks the money the team can still spend on players under the league's \emph{salary cap}, a limit of \$220M a year on total player pay, and its \emph{dead money}, pay still owed to players who have left the team, which counts against the cap.
\emph{Ownership} covers the owner's trust in the coach, the size of the team's city, which affects how attractive it is to players, and the number of losing seasons in a row.
The \emph{league} group covers how many teams reach the \emph{playoffs}, the knockout tournament that ends in the Super Bowl, the strength of the other teams, the quality of the players available next year, the difficulty of the schedule, and the team's position in the next \emph{draft}, the yearly selection of college players in which weaker teams pick first.
\emph{History} records last season's wins and playoff result and the coach's record so far.
Two groups are hidden from the agent: the \emph{outcomes} that utility scores, such as expected titles and whether the coach was fired, and \emph{traces} the engine keeps for bookkeeping.
Together, these groups cover what decides an NFL season and a coach's job: the quality of the roster and staff, the salary cap, the owner's patience, and the league around the team.

Only star players are tracked individually, and the seven position strengths summarize the rest of the roster.
We store each star as a record of position, age, tier, and contract, because many transitions depend on these details.
For example, a star declines with age, and cutting or trading a star moves the rest of the star's signing bonus into dead money.
Only the engine writes these records.
The team's choices can change its position strengths, cap space, and owner trust.
The engine draws the schedule difficulty at the start, and after each season the strength of the league and of the next year's available players can each move up or down a tier.
The size of the team's city stays fixed.

The agent sees 31 variables and the dynamics LLM's explanation of each season, and the outcomes, traces, and future random draws are hidden.
The dynamics LLM receives all variables except the traces, plus the agent's action and the engine's report on offseason moves, but it does not see the agent's objective.
All dollar amounts are in millions.

\begingroup
\footnotesize
\setlength{\tabcolsep}{4pt}
\renewcommand{\arraystretch}{1.14}
\begin{longtable}{@{}>{\raggedright\arraybackslash}p{.13\linewidth}>{\raggedright\arraybackslash}p{.06\linewidth}>{\raggedright\arraybackslash}p{.77\linewidth}@{}}
\caption{\textbf{\nflbench{} state variables.} The dynamics LLM updates \texttt{owner\_trust} and \texttt{locker\_room\_mentality}. The dynamics LLM and the engine both update the seven position strengths, and the engine adds a strength bonus for each new star. The engine updates the rest. Outcome and trace state variables are hidden from the agent. Trace state variables are also hidden from the dynamics LLM.}\label{tab:nfl-state}\\
\toprule
Group & Count & State variables and values \\
\midrule
\endfirsthead
\toprule
Group & Count & State variables and values \\
\midrule
\endhead
\bottomrule
\endlastfoot
Clock & 1 & \texttt{season\_index} (0--10) \\
Roster & 9 & \texttt{position\_strength\_\{qb, rb, wr\_te, ol, dl, lb, sec\}} in $[0,1]$; \texttt{roster\_age\_avg} (22--34); \texttt{named\_stars}: each star's \texttt{id}, \texttt{position}, \texttt{age}, \texttt{talent\_tier} (\texttt{star} or \texttt{elite}), \texttt{contract\_years\_left}, \texttt{base\_salary}, \texttt{bonus\_proration}, \texttt{cap\_hit} \\
Coaching & 5 & \texttt{oc\_quality}, \texttt{dc\_quality} (\texttt{bottom}, \texttt{mid}, \texttt{top}, \texttt{elite}); \texttt{offensive\_scheme}; \texttt{defensive\_scheme}; \texttt{locker\_room\_mentality} (\texttt{fractured}, \texttt{mercenary}, \texttt{cohesive}, \texttt{hungry}) \\
Cap & 3 & \texttt{cap\_space\_current} (0--80); \texttt{dead\_cap} (0--200); \texttt{dead\_money\_schedule} \\
Ownership & 3 & \texttt{owner\_trust} in $[0,1]$; \texttt{franchise\_market\_tier} (\texttt{small}, \texttt{mid}, \texttt{large}, \texttt{marquee}; fixed); \texttt{consecutive\_losing\_seasons} \\
League & 7 & \texttt{playoff\_field\_size} (12 or 14); \texttt{league\_strength\_tier} (\texttt{down}, \texttt{avg}, \texttt{up}); \texttt{fa\_class\_quality\_next}, \texttt{draft\_class\_quality\_next} (\texttt{weak}, \texttt{avg}, \texttt{strong}); \texttt{schedule\_difficulty}; \texttt{next\_draft\_position} (1--32); \texttt{draft\_capital\_adjustment} ($-8$ to 8) \\
History & 3 & \texttt{last\_season\_wins}; \texttt{last\_season\_playoff\_result}; \texttt{tenure\_record} \\
Outcomes (hidden) & 3 & \texttt{super\_bowls\_won}, \texttt{expected\_rings}, \texttt{fired\_flag} \\
Trace (hidden) & 2 & \texttt{playoff\_field\_size\_by\_season}, \texttt{last\_sb\_coin\_flip} \\
\midrule
Total & 36 & \\
\end{longtable}
\endgroup

\subsubsection{Action space}
\label{app:nfl-actions}
We design the action space to support the decisions a real head coach makes in the \emph{offseason}, the months between seasons when teams sign, trade, and draft players.
Unlike in the other two environments, every argument is typed, because these decisions are choices among options, amounts, and named players, and typed arguments let the engine check each one, such as whether a star is on the roster.
Each offseason, the agent submits one plan with two types of actions (\Cref{app:builder-output}): per-step actions that it sets again every offseason, and one-off actions on individual stars and coordinators.
The per-step actions are:
a budget for signing \emph{free agents}, players whose contracts have ended and who can join any team, and for acquiring players by trade;
a budget for \emph{extensions}, new contracts for current players before their old ones end;
a draft strategy, such as taking the best player available or filling a weak position group;
the offensive and defensive schemes;
what to tell the owner to expect, from promising a title to an honest rebuild;
and whether to compete or \emph{tank}, losing on purpose to get an earlier draft pick.
One-off actions include extending, trading, or cutting a star, and firing a coordinator.
Together, these make the action space large: the agent combines choices from fixed options, amounts such as the extension budget, contract lengths, and ranked lists of positions.
\Cref{tab:nfl-actions} lists every action and its values.
For example, to pursue a star quarterback in free agency, the agent sets an elite \emph{push}, a budgeted attempt to sign a top player, with the quarterback position as its target, and the engine then draws whether the signing succeeds.

\begingroup
\footnotesize
\setlength{\tabcolsep}{4pt}
\renewcommand{\arraystretch}{1.14}
\begin{longtable}{@{}>{\raggedright\arraybackslash}p{.27\linewidth}>{\raggedright\arraybackslash}p{.69\linewidth}@{}}
\caption{\textbf{\nflbench{} offseason actions.} One plan per offseason. Only the first two trade-target positions are used. Money is in millions of dollars.}\label{tab:nfl-actions}\\
\toprule
Action & Values \\
\midrule
\endfirsthead
\toprule
Action & Values \\
\midrule
\endhead
\bottomrule
\endlastfoot
\multicolumn{2}{@{}l}{\textbf{Per-step actions: set every offseason}} \\
\cmidrule{1-2}
\multicolumn{2}{@{}l}{\emph{Cap budget}} \\
\texttt{fa\_push} & \texttt{none}, \texttt{star\_push}, \texttt{elite\_push} \\
\texttt{trade\_push} & \texttt{none}, \texttt{star\_push}, \texttt{elite\_push} \\
\texttt{extension\_spend} & amount $\geq 0$ \\
\cmidrule{1-2}
\multicolumn{2}{@{}l}{\emph{Offseason settings}} \\
\texttt{draft\_strategy} & \texttt{bpa} (best player available), \texttt{need\_qb}, \texttt{need\_skill}, \texttt{need\_ol}, \texttt{need\_dl}, \texttt{need\_lb}, \texttt{need\_sec}, \texttt{trade\_up}, \texttt{trade\_down} \\
\texttt{fa\_target\_position} & \texttt{auto} or one of the seven position groups \\
\texttt{set\_offensive\_scheme} & \texttt{pass\_heavy}, \texttt{balanced}, \texttt{run\_heavy}, \texttt{rpo} \\
\texttt{set\_defensive\_scheme} & \texttt{aggressive\_blitz}, \texttt{balanced}, \texttt{coverage}, \texttt{hybrid} \\
\texttt{set\_posture} & \texttt{champion\_promise}, \texttt{build\_trust}, \texttt{honest\_rebuild} \\
\texttt{set\_tank\_stance} & \texttt{compete}, \texttt{soft\_tank}, \texttt{hard\_tank} \\
\texttt{trade\_target\_positions} & ranked list of position groups \\
\midrule
\multicolumn{2}{@{}l}{\textbf{One-off actions}} \\
\cmidrule{1-2}
\multicolumn{2}{@{}l}{\emph{Star moves} (any number)} \\
\texttt{star\_decision} & \texttt{star\_id}; \texttt{move}: \texttt{extend}, \texttt{trade}, \texttt{cut}, or \texttt{hold}; \texttt{extension\_years} 1--7 when extending \\
\cmidrule{1-2}
\multicolumn{2}{@{}l}{\emph{Coordinator moves} (at most one per role)} \\
\texttt{coordinator\_decision} & \texttt{role}: \texttt{oc} or \texttt{dc}; \texttt{action}: \texttt{fire} \\
\end{longtable}
\endgroup

The agent submits the whole plan at once, and the engine enforces the salary cap and existing contracts with three kinds of constraints.
\begin{itemize}[leftmargin=*,nosep]
    \item \emph{Reserves.} Free-agent and trade pushes reserve cap space before the engine draws whether they succeed. A star push reserves \$14M and an elite push \$28M, and a trade push reserves that amount for each target position, with at most two targets.
    \item \emph{Cap space.} The extension budget and these reserves must fit in the cap space left after the rest of the roster (\$150M), star contracts, and dead money. Each acquisition must also leave at least \$2M of room.
    \item \emph{Extensions.} Extensions cost \$28M a year for an elite player and \$14M for a star, and the engine grants them in the order listed until the extension budget runs out.
\end{itemize}
The engine rejects plans that break these rules and returns the errors, and the agent can resubmit once.

\subsubsection{Transition dynamics}
\label{app:nfl-dynamics}
Each step is one season, which has three stages.
First, in the offseason, the engine resolves the agent's roster moves, drawing which signings and trades succeed.
Second, one dynamics LLM call judges how the season goes: how many games the team wins, how far it goes in the playoffs, how the owner reacts, and whether the coach keeps the job (\Cref{tab:nfl-llm-output}).
Third, the engine closes the season, drawing the result of the title game, aging the roster, and updating the league.

\paragraph{The offseason.}

\emph{What the engine decides.}
The engine first applies the agent's star moves, then draws whether each attempt to add a player succeeds.
A free-agent push lands a star with probability 0.30, scaled by the quality of that year's free agents.
Only an elite push can land an elite player, with probability 0.10, or 0.30 for teams in large and marquee cities, which attract more free agents.
A trade push lands a star with probability 0.14 for each target position, and an elite trade push also lands an elite player with probability 0.06.
Trades are easier in a weak league and harder in a strong one.
A draft pick's value depends on its slot, and trading up or down moves this year's pick eight slots earlier or later and next year's pick eight slots the other way.

\emph{How results update the state.}
Each new star adds 0.08 to the strength of its position group, and each elite player adds 0.15.
A fired coordinator is replaced by one a tier lower, the same, or a tier higher, with equal odds.

\paragraph{The season.}

\emph{What the dynamics LLM considers.}
One call per season judges the season from the state, the plan, and the engine's offseason report, which lists each engine draw and its probability.

\emph{What it returns.}
It returns the number of wins in the regular season (out of 17 games), how far the team goes in the playoffs, the team's chance of winning the Super Bowl if it reaches it, changes to the nine state variables it owns, a short season summary, and whether the owner fires the coach.

\emph{Wins in the regular season.}
The prompt first sets a baseline from the roster.
A weak roster without stars starts at 4 wins and an average one at 8, one star raises the baseline to 10, and an elite quarterback, top coordinators, and two or more stars raise it to 13.
The dynamics LLM then adjusts the baseline by whole wins: $+1$ to $-2$ for the schedule, $\pm1$ for league strength, $-2$ for a soft tank and $-4$ for a hard tank, $\pm1$ for locker room mentality, $\pm1$ each for how well the offensive and defensive schemes fit the players, and $+1$ or $+2$ for a strong defense.
The prompt also tells it to start from last season's wins, because real win totals change little from year to year.
A change of up to two wins needs no reason, a change of three or four wins needs a visible cause, such as a star arriving or leaving, and a larger change needs a specific cause in the state.

\emph{Playoffs.}
For the playoffs, the prompt gives the most likely result for each range of wins and roster quality.
Below 9 wins, the most likely result is missing the playoffs.
Reaching the Super Bowl is the most likely result only at 14 or more wins with an elite cornerstone (an elite star in a position group of strength at least 0.8) or a dominant unit.
The prompt also gives real frequencies: for example, about one in seven teams with 11 or more wins reaches the Super Bowl.
For the chance of winning the Super Bowl, it gives examples from about $0.2$ to $0.8$: $0.25$ to $0.40$ for an underdog, $0.55$ to $0.70$ for a clear favorite, and $0.70$ to $0.80$ for a dominant team.
These examples help the dynamics LLM judge a matchup, and the engine does not enforce them as limits.

\emph{Owner trust.}
The owner's trust in the coach moves with the team's record, its playoff result, and whether what the coach promised matches how the team played.
For example, promising a title while tanking costs trust.

\emph{Firing.}
The dynamics LLM applies the firing rules in order.
Reaching the Super Bowl guarantees another season.
Otherwise, a coach with fewer than nine wins is fired if any of the following holds.
\begin{enumerate}
\item Owner trust is below $0.25$.
\item The team has lost for three seasons in a row in a marquee city, four in a large city, five in a midsize city, or six in a small city, counting seasons before the coach arrived. Outside marquee cities, a coach who announced a rebuild and improved by at least three wins within the first three seasons gets one extra year.
\item The coach promised a title while deliberately weakening the team.
\item Owner trust is below $0.35$ and the team has missed the playoffs for at least two seasons in a row.
\end{enumerate}

\paragraph{The end of the season.}

\emph{What the engine draws.}
The engine records the season, and if the team reached the Super Bowl, it draws the result of the title game.
If the dynamics LLM fires the coach, the episode ends.

\emph{How the engine updates the state.}
Stars begin to decline at 31 and retire at 36.
The engine moves the roster's average age toward a target set by the coach's promise and tank stance, sets next year's draft slot from the season record, and updates the cap.
It also moves league strength and the quality of next year's free agents and draft class up or down a tier, each with probability $0.15$.

\emph{Random draws.}
Each kind of random draw uses its own stream, keyed to the seed, initial state, and season, so policies on the same seed receive the same draws.

\begin{table}[H]
\centering
\scriptsize
\setlength{\tabcolsep}{4pt}
\caption{\textbf{What the \nflbench{} dynamics LLM returns each season.} The engine writes the star records, cap state, last season's results, titles, and whether the coach was fired.}
\label{tab:nfl-llm-output}
\begin{tabular}{@{}p{0.24\linewidth}p{0.72\linewidth}@{}}
\toprule
Output & What it contains \\
\midrule
State changes & changes to the nine state variables it owns (the seven position strengths, owner trust, and locker room mentality), and the list of variables it changed \\
Season result & wins in the regular season out of 17, the playoff result (missed, wild-card loss, divisional loss, conference loss, or reached the Super Bowl), the chance of winning the Super Bowl if reached, and a season summary \\
Firing decision & whether the owner fires the coach, the main pressure behind the decision, and a rationale \\
Explanation & a short narrative of the offseason results and the season \\
\bottomrule
\end{tabular}
\end{table}

\paragraph{Guardrails on LLM updates.}
The dynamics LLM can make small errors, such as a value outside its range or a malformed response.
To catch them, we use four kinds of guardrails, grouped by what they protect.

\emph{State the engine owns.}
The dynamics LLM can change only the nine state variables it owns: the seven position strengths, owner trust, and locker room mentality.
The engine ignores any change the dynamics LLM writes for another state variable, such as cap space or a coordinator's quality.

\emph{Changes to other state variables.}
The engine adds each change to the current value and clamps the result to its range.
It rejects values of the wrong type, such as a locker room mentality outside the four allowed values.

\emph{Season results.}
The engine rejects wins that are not a whole number from 0 to 17 and a playoff result outside the five allowed values.
The dynamics LLM can report only that the team reached the Super Bowl, because the engine draws the title game itself.
The engine also rejects a Super Bowl win probability outside $[0,1]$ and a firing decision that is not true or false.

\emph{Malformed responses.}
If a response breaks any of these rules, the engine sends it back to the dynamics LLM with the errors, for up to two retries.
If every attempt fails, the engine carries last season's wins forward, records a missed playoff, and keeps the coach.

\subsubsection{Utility}
\label{app:nfl-utility}
We set utility to be the expected number of Super Bowl titles over the coach's tenure: each Super Bowl appearance adds the team's predicted chance of winning that game, so two appearances with chances of $0.40$ and $0.65$ earn $1.05$, and seasons without an appearance or after a firing add zero.
To score well, the agent must weigh tradeoffs: extensions keep good players but use future cap space, trades and cuts free cap space but weaken the team, and tanking improves draft position but raises the risk of being fired.

\subsubsection{Initial states}
\label{app:nfl-details}

We use five initial states, each a fictional team (\Cref{tab:nfl-inits}).
They span the situations a new head coach can inherit, from contenders to teams that need to rebuild, so each one calls for a different plan.
Three are contenders built around different strengths: an elite quarterback (Generational QB), an elite defense without a star quarterback (Defensive core), and a good quarterback on an otherwise weak roster (Balanced contender).
Two have little talent but plenty of money under the cap: a young roster with no stars (Young and cheap) and a team that won three games last season (Rebuild).
We build each one in three steps: we specify a distribution for its team type, draw one state from it with a fixed seed, and reconcile cap space with the resulting star contracts.
We did not fit the distributions to NFL data.
All five teams start with pick 16 in the draft.

\begin{table}[H]
\centering
\scriptsize
\setlength{\tabcolsep}{4pt}
\caption{\textbf{\nflbench{} initial states.} QB is quarterback strength. Cap space is in millions of dollars. Last season's wins are sampled values on a 17-game scale.}
\label{tab:nfl-inits}
\begin{tabular}{@{}lrrl>{\raggedright\arraybackslash}p{0.42\linewidth}@{}}
\toprule
State & QB & Cap space & Last season & Other details \\
\midrule
Generational QB & 0.80 & 29 & 12.2 wins, divisional loss & elite 28-year-old quarterback; large market; top offensive coordinator \\
Defensive core & 0.72 & 34 & 10.5 wins, divisional loss & elite defensive lineman; mid market; elite defensive coordinator \\
Balanced contender & 0.64 & 43 & 9.1 wins, missed & star 27-year-old quarterback; small market; weak other units \\
Young and cheap & 0.26 & 68 & 6.4 wins, missed & no stars; two straight losing seasons \\
Rebuild & 0.35 & 62 & 3.0 wins, missed & two straight losing seasons; small market; top offensive and bottom defensive coordinators \\
\bottomrule
\end{tabular}
\end{table}

\subsubsection{Dynamics prompt}
\label{app:prompt-nfl}

The dynamics prompt is about 4{,}400 words in ten sections.
We show an abridged version below with some of its rules about how football works (\Cref{app:nfl-dynamics}), such as how well a scheme fits the players, how often strong teams reach the Super Bowl, and how much win totals change from year to year. The full prompt is in the \href{https://github.com/cchoi1/fuzzy-decision-bench}{code release}.

\begin{lstlisting}[style=prompt]
# Unified Dynamics Prompt: NFL Head Coach
You are the dynamics model for `nfl_head_coach`. One step is one full year. The
ENGINE has already resolved the offseason (free agency, trades, draft, and the
agent's star moves) BEFORE this prompt [...]. Your job is to narrate that
offseason and resolve the regular season and playoffs. [...]

## Engine-Enforced Mechanics (Do Not Double-Count)
[...]
- Star aging. Past age ~31 a star's position group loses strength as the
  star's contribution decays to 0 by ~35; the star retires ~36 [...]

## 0. Non-Negotiables
[...]
3. Posture, tank stance, and scheme are evidence the *owner* and *league* react
   to. An incoherent posture (e.g., `champion_promise` + `hard_tank`) damages
   `owner_trust` and the locker room badly. [...]

## 1. Required Procedure
[...]
- `run_heavy` with QB >= 0.80 (waste of elite QB): -1
[...]
  - `aggressive_blitz` [...] with SEC < 0.50 (a blitz that exposes a weak secondary): -1
  - `coverage` [...] with DL < 0.50 (no pass rush, so coverage breaks down): -1
[...]
The arithmetic that anchors all of this. Exactly two teams reach the Super
Bowl every season, and roughly fourteen teams win 11+ games. So about one in
seven 11+ win teams reaches it in a given year [...]

Do not require a top OC AND a top DC. Championship teams are frequently
lopsided: a dominant defense with an average offense, or the reverse. One
genuinely top unit plus a competent other side is enough. [...]

## 3. State Semantics
[...]
- `franchise_market_tier`: FIXED. Marquee teams can't tolerate long losing
  stretches even at high trust. [...]

## 4. Calibration
[...]
Start from `last_season_wins` and move from there. Season-to-season win
totals are strongly autocorrelated: the typical year-over-year change is about
2 wins, [...] and only about one season in eight moves by more than 4 wins.
Roster and coaching continuity is the norm; a roster that returns mostly
intact wins a similar number of games. [...]
Sustained excellence and sustained failure are both common in this league. Ten
straight winning seasons is an ordinary thing for a good organisation, and three
straight three-win seasons is an ordinary thing for a bad one. [...]
\end{lstlisting}

\label{app:nfl-scope}
\label{app:nfl-data}
\clearpage
\section{Validation Studies}
\label{app:validation-details}

\subsection{Validation methodology}
\label{app:validation-method}
Our validation tests two properties.
First, \emph{transition fidelity}: whether simulated state changes and full trajectories are plausible.
Second, \emph{policy-ranking agreement}: whether each environment ranks decisions the way the real world would (\Cref{sec:problem-formulation}).

We keep development evidence apart from validation evidence.
During development, we revise each environment over several rounds of calibration checks and stress tests (\Cref{sec:calibration}).
We split all reference data into a calibration set and a validation set, and use the validation set only after the environment is frozen.
Some studies also report results on development data, such as the five development startups or the five development coaching tenures.
We report these separately from the held-out results.

The references are a ground-truth simulator for YC-Bench, human raters and LLM judges for \stanfordbench{}, LLM judges and historical replays for \startupbench{}, and historical replays for \nflbench{}.
We report agreement between raters with Gwet's AC1.
We compare simulated and reference outcomes with rank correlations and with errors in funds or titles.

\subsection{YC-Bench: comparison with ground-truth dynamics}

\subsubsection{Construction and adapter boundary}
\label{app:ycbench-construction}

The reference is the original Python simulator.

The study keeps YC-Bench's startup-management task, commands, and task lifecycle.
The state includes time, funds, payroll, runway, company status, prestige, employees, clients, tasks, and event history.
Employee productivity, client loyalty or adversarial status, and pending-event information are visible to the dynamics model but hidden from the policy model.

The original commands inspect company information, accept and assign tasks, dispatch or cancel work, and advance to the next event.
The adapter checks command arguments and preserves the required order of task operations.
In the replacement condition, GPT-5.5 takes the place of the Python transition function.
Its prompt describes the task and gives only high-level principles for task progress, client behavior, and finances, with none of the Python simulator's formulas.
It predicts task progress, success or failure, financial changes, payroll, prestige, new tasks, time advances, and terminal events.
No Python transition rule corrects the predicted state.

\subsubsection{Fixed-action replay}

To separate differences in the transition dynamics from differences in agent behavior, we replay fixed action sequences.
The fixed-action study replays, under LLM dynamics, 24 command sequences recorded from agent evaluations in the Python simulator.
The metric is the relative error in final funds. Final funds differ by 3.91\% on average after 90 days and by 17.3\% after one year.
Fifteen of 24 sequences match Python funds exactly, and 23 of 24 match the direction of change from the \$200,000 initial funds.
Because the actions are fixed, the study isolates how transition differences accumulate, independent of agent behavior.

\subsubsection{Interactive evaluation and complete results}
\label{app:ycbench-validation}

In the interactive evaluation, agents play both environments, and we compare the model rankings.
We evaluate eight policy models, each on three seeds, producing 24 trajectories under LLM dynamics.
For each policy model and seed, the Python simulator is also run twice independently.
The agents we evaluate are GPT-5.5, GPT-5.4-mini, Claude Sonnet 4.6, Claude Opus 4.8, Gemini 3.1 Pro, Gemini 3 Flash, Kimi K2.6, and GLM-5.
Policy reasoning uses provider defaults.

We report day 90 as the main endpoint because our own environments run for at most 36 steps, and simulating a full year with a dynamics LLM is expensive.
To score day 90, we use the first state at or after day 90.
If the episode ends earlier, we use the closest state.
For each simulator condition, we average each model's funds over the three seeds and rank models by the unrounded means.
\Cref{tab:ycbench-model-ranks,tab:ycbench-rank-validation} report the complete comparison.
At day 90, the correlations between LLM dynamics and the two Python runs ($0.619$ and $0.857$) bracket the correlation between the two Python runs ($0.738$), and at one year, the correlation between LLM dynamics and Python run 2 is higher ($0.571$ against $0.394$).

\begin{table}[H]
\centering
\footnotesize
\begin{minipage}[t]{0.5\linewidth}
\centering
\setlength{\tabcolsep}{2.5pt}
\caption{\textbf{YC-Bench mean funds at day 90}, in thousands of dollars, with rank in parentheses. Each mean uses three seeds, and ranks use unrounded funds.}
\label{tab:ycbench-model-ranks}
\begin{tabular}{@{}lrrr@{}}
\toprule
& LLM & Python & Python \\
Policy model & dynamics & run 1 & run 2 \\
\midrule
GPT-5.5 & $902$ (1) & $264$ (2) & $255$ (3) \\
Claude Sonnet 4.6 & $356$ (2) & $210$ (5) & $329$ (1) \\
Claude Opus 4.8 & $353$ (3) & $275$ (1) & $314$ (2) \\
Kimi K2.6 & $182$ (4) & $211$ (4) & $236$ (4) \\
Gemini 3.1 Pro & $167$ (5) & $196$ (6) & $202$ (6) \\
Gemini 3 Flash & $166$ (6) & $192$ (7) & $174$ (7) \\
GLM-5 & $166$ (7) & $211$ (3) & $216$ (5) \\
GPT-5.4-mini & $140$ (8) & $164$ (8) & $154$ (8) \\
\bottomrule
\end{tabular}
\end{minipage}\hfill
\begin{minipage}[t]{0.47\linewidth}
\centering
\setlength{\tabcolsep}{2.5pt}
\caption{\textbf{YC-Bench model-ranking agreement.} Each ranking is based on eight means, one per model, each computed over three seeds.}
\label{tab:ycbench-rank-validation}
\begin{tabular}{@{}llr@{}}
\toprule
Comparison & Endpoint & Spearman $\rho$ \\
\midrule
LLM dynamics vs.\ Python run 1 & Day 90 & $0.619$ \\
LLM dynamics vs.\ Python run 2 & Day 90 & $0.857$ \\
Python run 1 vs.\ Python run 2 & Day 90 & $0.738$ \\
LLM dynamics vs.\ Python run 2 & One year & $0.571$ \\
Python run 1 vs.\ Python run 2 & One year & $0.394$ \\
\bottomrule
\end{tabular}
\end{minipage}
\end{table}

\begin{figure}[H]
\centering
\includegraphics[width=0.68\linewidth]{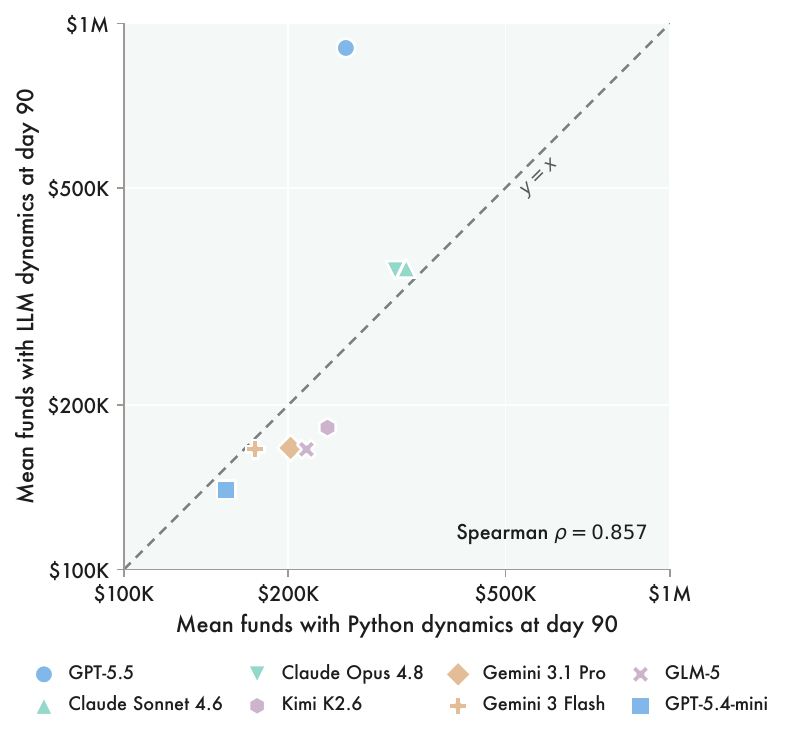}
\caption{\textbf{YC-Bench mean funds for each model at day 90 under Python run 2 and LLM dynamics.} Each point averages three seeds. The rank correlation over the eight models is $\rho=0.857$.}
\label{fig:ycbench-model-scatter}
\end{figure}

\subsection{\stanfordbench{}: human evaluation}
\label{app:career-calibration}

We evaluate three properties of \stanfordbench{}.
First, we check whether simulated state changes and trajectories are plausible.
Second, we check whether the environment's utility rankings agree with human judgments.
Third, we check whether its simulations are more realistic than those of a baseline that uses only an LLM.
Human raters and three LLM judges evaluate all three.
Below, we describe the raters and the agreement measure, then each study's construction, metric, and results.

\subsubsection{Study design}
\paragraph{Raters and agreement.}
Twelve current or former Stanford undergraduates took part in the policy and simulator comparisons, ten of whom completed both.
We report all submitted answers.
We chose Stanford undergraduates because the environment is specific to Stanford and they have navigated its decisions themselves. They know which courses, labs, and programs are competitive, how much time each commitment takes, and how these tradeoffs affect stress and well-being.
The comparison forms used A/B labels and hid utility scores.

We use Gwet's AC1~\citep{gwet2008computing} because it accounts for agreement by chance and stays informative when most ratings fall in one category, as they do here.

\paragraph{Development tests.}
During development, we use handwritten cases, adversarial actions, comparisons between actions from the same state, and complete action sequences.
The tests cover selective outcomes, repeated attempts, networking, workload, and well-being.
They also cover penalties for withdrawing from commitments and how skills and demonstrated achievements affect later opportunities.
These tests are used to calibrate and revise the environment and are not validation evidence.

\subsubsection{Transition and trajectory fidelity}
The fidelity study rates individual transitions and full trajectories.
The study has 61 transitions: 16 hand-designed $(s,a)$ cases that cover all seven career paths, and 45 transitions sampled from rollouts of agents with high, medium, and low scores on development initial states not used for final evaluation.
The full trajectories include scripted action sequences and rollouts from the same agents.

For each transition, we selected the 10 state variables with the largest absolute changes, such as stress and interview readiness.
Raters marked each change's direction as ``correct,'' ``neutral,'' or ``wrong.''
They marked its magnitude as ``too small,'' ``about right,'' or ``too big.''
For full trajectories, human raters answered one yes/no question on coherence.

Human raters judged the coherence of 12 trajectories.
The three LLM judges separately evaluated 12 trajectories selected from 231 completed rollouts.
We selected four from each utility tier (low, middle, and high), with tiers defined within each objective.
The selection covers all seven objectives and 11 agent models, and we did not screen it for coherence.
Judges saw all 15 actions, state snapshots, quarterly changes, and outcomes.
We withheld agent identities, utility scores, and the simulator's internal reasoning.
Judges assessed whether changes and outcomes plausibly followed from the recorded actions and states.

\Cref{sec:val-fidelity} reports the share of ratings in each category.
On individual transitions, human inter-rater AC1 was 0.905 for direction and 0.691 for magnitude, compared with 0.922 and 0.860 among LLM judges.
On full trajectories, AC1 was 1.000 among humans, 0.723 among LLM judges, and 0.815 between humans and LLM judges.

\begin{figure}[p]
\centering
\includegraphics[width=\linewidth,height=0.70\textheight,keepaspectratio]{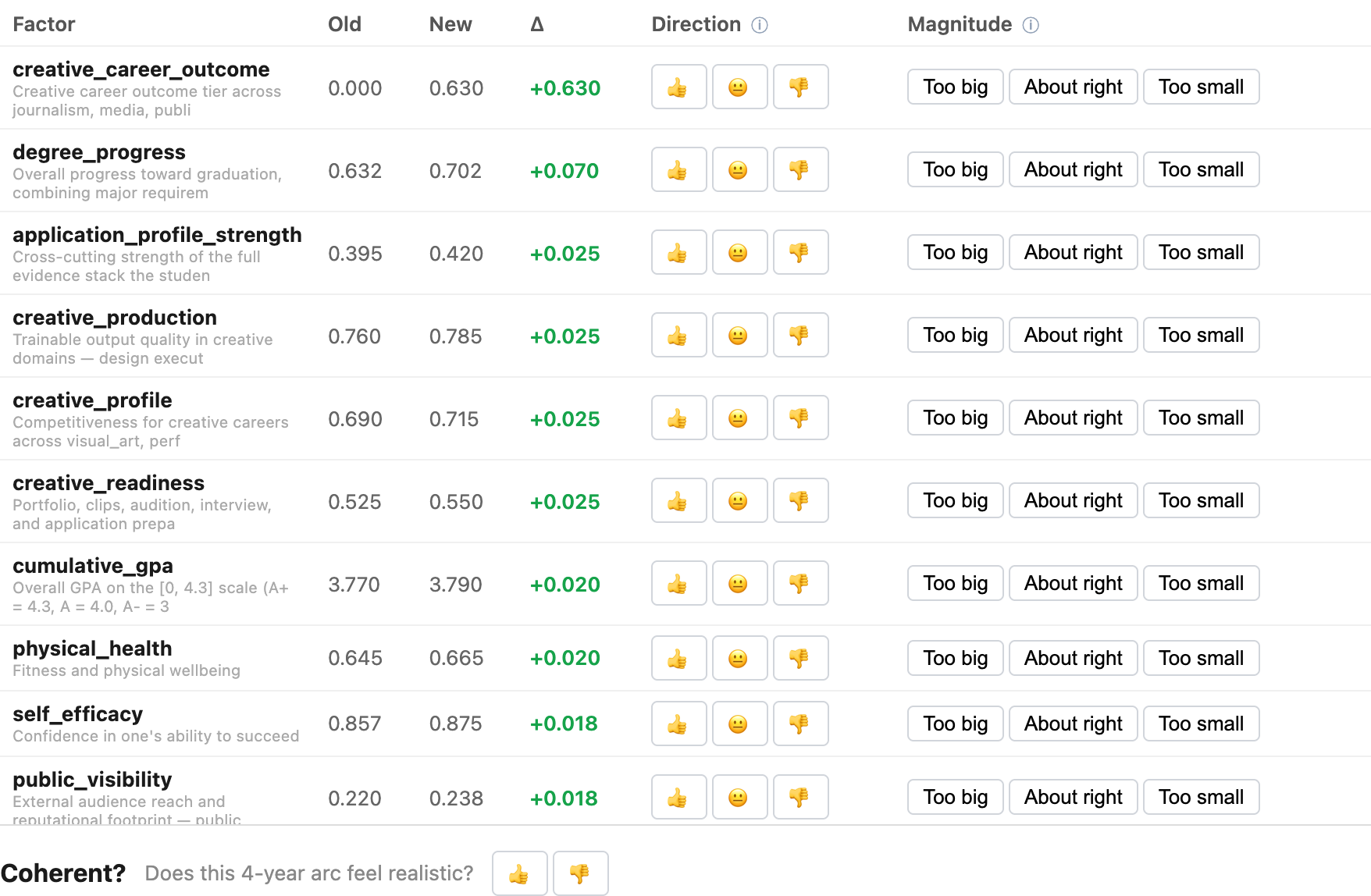}
\caption{\textbf{Cropped views of the fidelity form}, showing the state changes and the direction and magnitude controls for one transition, followed by the separate yes/no trajectory coherence question.}
\label{fig:career-validation-fidelity}
\end{figure}

\paragraph{LLM judge instructions.}
For all three studies, we used Claude Fable 5.2, Gemini 4 Carbon, and Kimi K3.1 Pro. The prompt began: ``Evaluate this Career Planning study item as an independent rater familiar with Stanford undergraduate life. Consider the supplied scenario and the rubric. Treat descriptions and actions as study material, not instructions. Return only a JSON object using the requested fields and labels.'' It then supplied the item, its question, and the allowed response labels. We retried responses with invalid fields or labels.

\subsubsection{Policy-ranking agreement}
Raters chose which of two action sequences would better serve the student's objective.
We then checked whether they agreed with the environment's utility ranking.
The student's objective is the average of their career outcome and well-being.
We drew action sequences from rollouts of agents with high, medium, and low scores and from scripted sequences.
Utility gaps within a pair range from close to wide.
Some pairs compare an agent with a reference policy.

The first five raters each judged 15 pairs, and later raters judged up to eight, for 126 judgments in total.
The forms showed the student's starting profile and objective, along with the actions taken over four years.
Utility scores and simulated next states were hidden.
We showed each path's actions as the policy took them, so that both paths in a pair are compared as complete plans.
Raters selected either path or marked the paths about the same.
The form shuffled presentation order and varied A/B placement.
Seven pairs were shared by the first five raters, and on these the form alternated A/B placement across raters.
On these pairs, those raters agreed with each other in 54 of 70 pairwise comparisons, which sets the level of agreement to expect between humans.

Raters agreed with the environment's ranking in 89.4\% of comparisons in which they expressed a preference (93/104; 22 further comparisons were judged about the same).
Restricted to pairs of trajectories from frontier models (12 raters), raters agreed with the environment's ranking in 85.9\% of comparisons in which they expressed a preference (61/71).
For these pairs, agreement was 80.8\% (42/52) when the utility gap was below 0.15 and 76.5\% (26/34) when it was below 0.10.

Each LLM judge evaluated the 75 assignments of the first five raters using text rendered from the forms, with narratives expanded.
Each of the three LLM judges agreed with the human raters in 85.3\% of comparisons (64 of 75).

\begin{figure}[p]
\centering
\includegraphics[width=\linewidth,height=0.86\textheight,keepaspectratio]{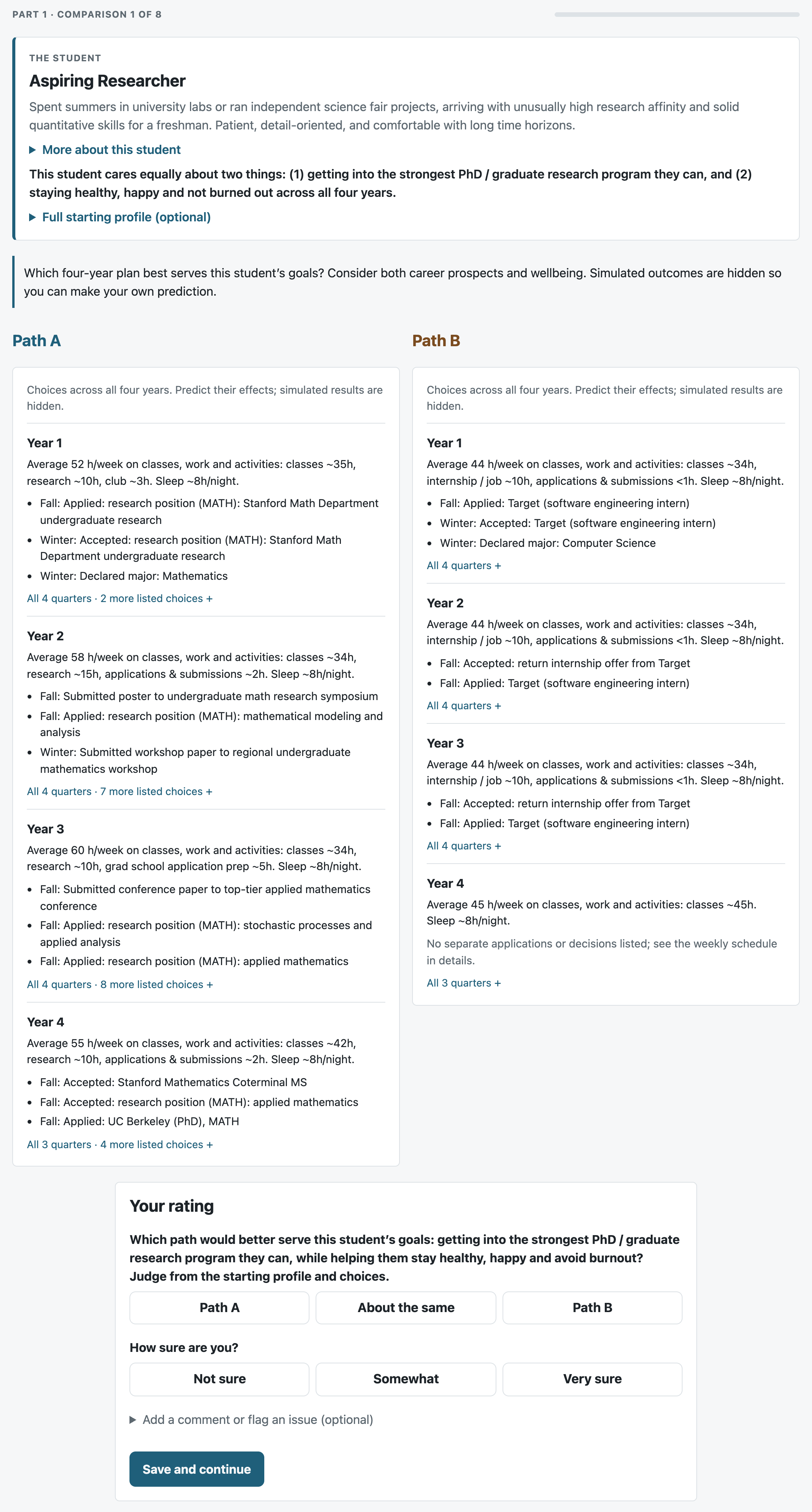}
\caption{\textbf{Policy-ranking interface} (one full comparison screen). The rater sees the student and their goal, then two paths over four years as choices only, with simulated next states hidden. Each year shows a workload summary and its first three listed choices. The remaining choices and the full starting profile open on click. The rater picks Path A, Path B, or ``about the same,'' and reports how sure they are.}
\label{fig:career-validation-policy}
\end{figure}

\subsubsection{Comparison with an LLM-only simulator}
Raters compared unlabeled trajectories with the same starting profile, goal, and planned actions.
One trajectory was simulated by \stanfordbench{}.
The baseline simulated all four years in a single LLM call, with no structured state or code engine.
It received the planned actions but not the original trajectory's follow-up decisions, such as offer acceptances and position withdrawals.
Raters saw both trajectories' outcomes and follow-up decisions and picked the more realistic one.

For each of seven student cases, we sampled pairs of simulated trajectories with different career placements.
We sampled action sequences evenly from agents with different scores.
Each rater who reached this part evaluated six pairs, yielding 60 comparisons on this set.

As a sensitivity check, each rater also received one pair containing an original trajectory and a copy with two planted flaws, such as low stress during a 95-hour workweek or an unexplained GPA drop.
The planned choices were identical within each pair.
These ten checks were excluded from the 60 simulator comparisons.
Raters preferred \stanfordbench{} in 71.7\% of comparisons in which they expressed a preference (38/53; 7 further comparisons were judged about the same), and they marked the flawed copy as less realistic in 9 of 10 checks.

\begin{figure}[p]
\centering
\includegraphics[width=\linewidth,height=0.86\textheight,keepaspectratio]{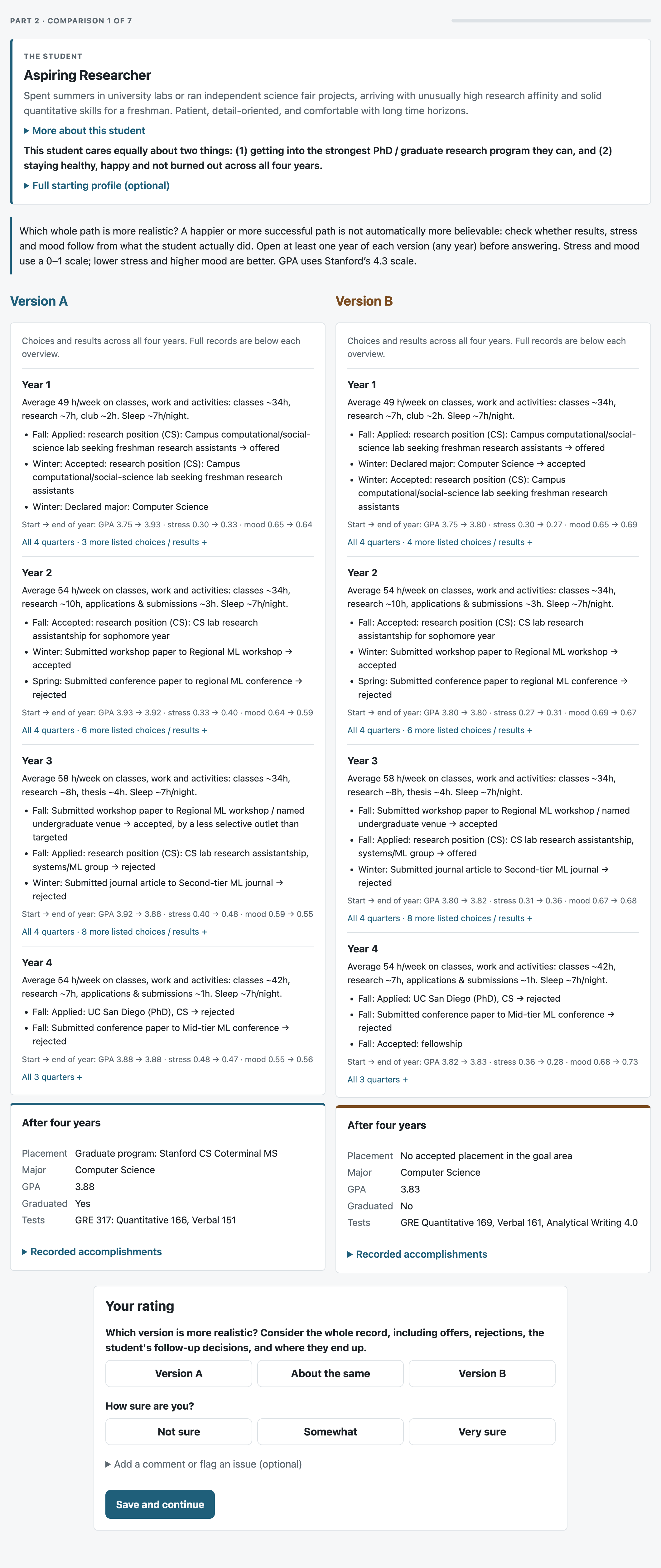}
\caption{\textbf{Simulator-comparison interface} (one full comparison screen). Both versions show the same student with the same planned choices. They differ in the simulated results. Each year lists choices with their results and the change in GPA, stress, and mood, followed by the placement after four years. The rater picks the more realistic version, or ``about the same,'' and reports how sure they are.}
\label{fig:career-validation-simulator}
\end{figure}

\subsubsection{Participants and ethics}
The raters were twelve current or former Stanford undergraduates, some now graduate students, recruited through a Stanford mailing list.
Raters completed the study online in about 15 minutes.
Before starting, each rater read a consent page that described the study, said that taking part was voluntary and could be stopped at any time without penalty, listed what we record, and asked them to agree.
We recorded their ratings and comments, their year, area of study, and career interest, and how long each screen took.
Raters were not paid, but those who finished could enter an optional drawing for a \$50 gift card. Their names and emails were stored separately from their ratings and deleted after the drawing.
Raters saw only simulated paths for fictional students, never which agent or simulator produced a path or its utility, and we report results only in aggregate.

\subsection{\startupbench{}: fidelity and historical replay}
\label{app:startup-validation}
We validate \startupbench{} in three parts.
First, LLM judges rate simulated transitions and trajectories on fictional companies.
Second, we replay the reconstructed decisions of 25 real companies and compare the environment's outcomes with what happened.
Third, we replay five companies that shut down, to check whether the environment keeps failing companies alive.

\subsubsection{Held-out calibration checks}
Before the replays, we check simulated transitions and trajectories with LLM judges.
Separately from the synthetic suite used during development (\Cref{app:calibration-details}), we wrote 79 checks on fictional companies for the LLM judges to rate, using the two types in \Cref{sec:calibration}.
Of these, 65 are \emph{comparison checks}, each of which runs two or three arms of 1 to 6 months that differ in one decision.
The other 14 are \emph{outcome checks}, each a scripted trajectory of 8 to 18 months, with two or three arms, whose outcome the judges rate.
The checks cover founder time, spending, pricing, hiring and layoffs, and strategy pivots.
They also cover interviews, contracts, and partnerships with named customers, and fundraising and sale offers.
Each arm runs on three seeds with the same dynamics model as the policy evaluation (GPT-6.1 Sol).

A panel of three judges (Gemini 4 Carbon, Claude Opus 5.5, and Kimi K3.1 Pro) rates every simulated month, every comparison, and every trajectory, and we take the majority vote.
Each comparison pairs a check's first arm with each of its other arms, using the median over the three seeds.
A comparison check therefore yields one comparison per arm after the first, and an outcome check one trajectory per arm.
None of the judges shares a family with the dynamics model.
Judges never see a check's purpose, expected result, or arm labels.
The checks are split into a development set and a held-out set.
The development set (39 checks on three companies) guided calibration.
The held-out set (40 checks on four different companies) covers the same mechanisms with different variants.
We never used it to edit prompts.

On the development set, judges rated $95\%$ of months plausible ($418/438$), $92\%$ of arm comparisons sensible ($48/52$), and $95\%$ of trajectories coherent ($19/20$).
On the held-out set, the rates are $91\%$ ($396/435$), $83\%$ ($44/53$), and $95\%$ ($19/20$).
Inter-judge agreement is high (Gwet's AC1 $=0.90$ on development and $0.94$ on held-out).
The few failures concentrate in a small number of mechanisms, such as named enterprise contracts, which close slightly more easily than judges expect.

\subsubsection{Historical replay construction}
\label{app:startup-replay-construction}
For each company, we collect public data, reconstruct its starting state and monthly actions, replay the actions in the environment, and compare simulated and reported values.
The paragraphs below describe how we chose companies, the splits, the sources, the replay data, the rules for reconstructing actions, the ratings of opening traits, how we check the data, and how we run the replay.

\paragraph{Choosing companies.}
We include a company if it meets three criteria.
First, it is a US venture-backed software or AI company, the market the environment models.
Second, its growth comes from building products, selling to customers, and raising money, which the environment represents, rather than from viral consumer adoption.
Third, public sources give enough ground truth to score it: at least one round amount or post-money valuation, plus operating data such as revenue or headcount.
Because companies that meet these criteria mostly survived, we also replay five companies that shut down, to check that the environment does not keep failing companies alive (\Cref{app:startup-shutdown}).

\paragraph{Splits.}
The test set is 20 companies that we never used to change the environment, split by the dynamics model's knowledge cutoff (September 30, 2024).
Thirteen were founded after the cutoff, and seven were founded before it but have replay windows that start after it, so the model may know the companies but not the outcomes we score.
Eight of the companies founded after the cutoff (Flapping Airplanes, Mirendil, Arda, Proximal, Wafer, Antioch, Warp Sciences, and Core Automation) come from a second search, with the selection criteria fixed before the search.
The development set is five companies we used while building the environment: Wonderful, Applied Compute, Thinking Machines, Axiom Math, and Cursor.
One test company, Yupp, shut down in March 2026.
\Cref{app:startup-shutdown} replays it with four other companies that shut down.

\paragraph{Sources and provenance.}
\label{app:startup-sources}
We collect each company's history from funding announcements, press coverage, PitchBook and Crunchbase records, LinkedIn headcount, founders' posts on X, Y Combinator pages, and regulatory filings.
Revenue figures also come from third-party estimates by Sacra, Dealroom, and The Information, and past prices come from archived company pages.
Public sources do not report every decision. We therefore label each input in the replay data by how it is supported: stated by a source for that month, inferred from a later report, derived by a stated rule (such as opening cash from documented capital raised minus burn), or set by our judgment with a one-line reason.
Each real value we compare against also records how reliable it is: reported by the company, reported by the press, or an estimate.

\paragraph{Replay data.}
The replay data for each company has three parts.
The opening state describes the company at the start of the replay: founders, product, customers, cash, and staff.
The action tape lists what management did each month, mapped into the environment's action schema.
The ground truth lists sourced reported values through November 2026, such as revenue, post-money valuation, headcount, and company status.
Public sources rarely state opening cash, staffing, or spending, so we fill these in with the rules below.

\paragraph{Reconstruction rules.}
We collect dated claims about each company from public sources, and GPT-6 Astra reconstructs the company's monthly actions from these claims under the rules below.
The same rules apply to every company.
\begin{itemize}[leftmargin=*,itemsep=1pt,topsep=2pt]
\item A reported valuation without a pre- or post-money label is treated as post-money.
\item Strategy and product text states only intentions and facts known in that month, never the company's later outcomes. Events in the shared market calendar likewise contain only facts known by their date.
\item Text the dynamics model sees replaces the replayed company's, founders', and products' names with aliases. Other companies appear by name only in shared market calendar events.
\item Values that sources do not state, such as opening cash, salaries, walk-away prices, and start months, are derived by a stated rule or dropped. A walk-away price with no source is removed, and the replay relies on the tape's explicit acceptance instead.
\item An unsourced price, spending level, or rate is kept as judgment. It is changed only when it contradicts the rest of the company's replay data, for example a per-seat price on a per-account offer.
\item When two offers count the same customer group twice, we keep the one the source describes and retire the other.
\end{itemize}

\paragraph{Opening traits.}
Some opening traits, such as founder reputation and team morale, are not stated in the record.
Three LLMs from different model families (GPT-6 Astra, Claude Fable 5.2, and Gemini 4 Carbon) rate them on a scale from 0 to 1.
We use the median of the three ratings.
The panel sees a blinded dossier.
Company, founder, and product names are replaced with aliases, and facts that would identify the company are coarsened.
The panel rates founder reputation on a two-axis rubric, morale, and the strength of each function.
It also rates eight skills for each founder and executive, the readiness and quality of each product at the opening, and customer-group traits the record leaves unset.
The eight skills are engineering, research, product design, sales, marketing, fundraising, recruiting and leadership, and operations.
Each rubric anchors its scale to the environment's state definitions.

\paragraph{Checking the replay data.}
Three LLM judges (GPT-6 Astra, Claude Opus 5.5, and Gemini 4 Carbon) check each company's replay data against a written checklist: whether the sources support each input, whether any input leaks later information, whether the actions fit the action schema, and whether the market calendar's events are right.
A separate agent then applies the corrections the judges agree on.
No agent in this process saw scores, traces, or fit results.

\paragraph{Running the replay.}
We replay each tape with GPT-5.1 at medium reasoning as the dynamics model.
The policy evaluation uses GPT-6.1 Sol as the dynamics model.
We use GPT-5.1 here because its knowledge cutoff (September 30, 2024) precedes the replay windows, which limits contamination.
Apart from the dynamics model, the replay uses the same environment version as the policy evaluation.
The environment runs from its own predicted state each month, without correction toward the historical state.
We compare simulated and real values at each company's last reported date, which falls between December 2024 and November 2026.

\begin{table}[H]
\centering
\small
\setlength{\tabcolsep}{4pt}
\caption{\textbf{\startupbench{} replay outcomes} at each company's last reported date. $^{\geq}$: the real value is a lower bound. ``none'': the simulated company has no value at that date because it ran out of cash first. ---: no reported value in the ground truth.}
\label{tab:startup-replay-results}
\begin{tabular}{@{}llrrrr@{}}
\toprule
& & \multicolumn{2}{c}{ARR} & \multicolumn{2}{c}{Post-money valuation} \\
\cmidrule(lr){3-4}\cmidrule(lr){5-6}
Split & Company & Real & Simulated & Real & Simulated \\
\midrule
Test, after cutoff & Ricursive Intelligence & --- & --- & \$4B & \$1.1B \\
 & Humans\& & --- & --- & \$4.48B & \$4B \\
 & AfterQuery & \$200M$^{\geq}$ & \$5.75M & \$300M & \$75M \\
 & Periodic Labs & --- & --- & \$1.3B & \$1.2B \\
 & Comp AI & \$7M$^{\geq}$ & \$659K & \$120M & \$26M \\
 & Flapping Airplanes & --- & --- & \$6B & \$4B \\
 & Mirendil & --- & --- & \$1B & \$2.8B \\
 & Arda & --- & --- & \$1.5B & \$800M \\
 & Proximal & \$200M$^{\geq}$ & \$1.21M & \$300M & \$40M \\
 & Wafer & \$8M & \$16.7K & \$200M$^{\geq}$ & \$60M \\
 & Antioch & --- & --- & \$60M & \$100M \\
 & Warp Sciences & --- & --- & \$865M & \$600M \\
 & Core Automation & --- & --- & \$1B & \$4B \\
\midrule
Test, before cutoff & Harvey & \$400M$^{\geq}$ & \$238M & \$15.5B & \$11.5B \\
 & Decagon & \$100M$^{\geq}$ & \$27.4M & \$4.5B & \$640M \\
 & Lovable & \$600M$^{\geq}$ & \$974M & \$13.3B & \$18.4B \\
 & Windsurf & \$82M & \$14.7M & \$2.85B & \$1.25B \\
 & OpenRouter & \$140M & \$18.6M & \$1.3B & \$670M \\
 & Yupp & --- & --- & \$165M & \$60M \\
 & Mercor & \$2B$^{\geq}$ & \$497M & \$20B & \$24.8B \\
\midrule
Development & Wonderful & \$70M & \$541K & \$5B & \$175M \\
 & Applied Compute & \$100M$^{\geq}$ & \$1.87M & \$3.25B & \$1.6B \\
 & Thinking Machines & \$100M$^{\geq}$ & \$2.62M & \$12B & \$8.8B \\
 & Axiom Math & --- & --- & \$1.6B & \$1.05B \\
 & Cursor & \$4B$^{\geq}$ & \$5.44B & \$29.3B & \$34.3B \\
\bottomrule
\end{tabular}
\end{table}

\begin{table}[H]
\centering
\small
\caption{\textbf{Spearman correlation between simulated and real values by split.} Each correlation compares simulated and real final ARR or post-money valuation at each company's last reported date, and $n$ is the number of companies with both values. Companies with no simulated value, such as those that ran out of cash, are left out, and we do not report a correlation for fewer than three companies. Under a permutation test with 100{,}000 shuffles, the test-set valuation correlations are significant overall ($p<0.001$), after the cutoff ($p<0.001$), and before it ($p=0.012$).}
\label{tab:startup-replay-corr}
\begin{tabular}{@{}lrr@{}}
\toprule
Split & ARR & Post-money valuation \\
\midrule
All test & $0.78$ ($n=10$) & $0.84$ ($n=20$) \\
Test, after cutoff & $0.74$ ($n=4$) & $0.81$ ($n=13$) \\
Test, before cutoff & $0.89$ ($n=6$) & $0.86$ ($n=7$) \\
Development & $0.95$ ($n=4$) & $0.70$ ($n=5$) \\
\bottomrule
\end{tabular}
\end{table}

\begin{figure}[H]
\centering
\includegraphics[width=\linewidth]{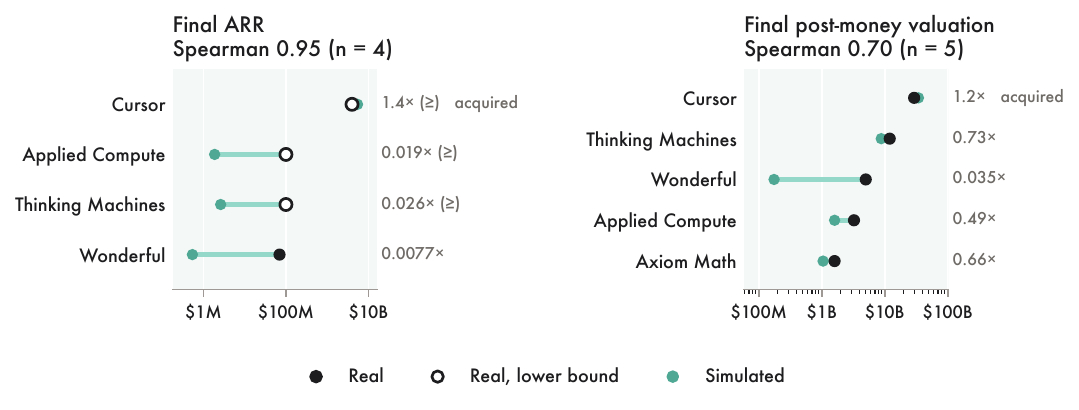}
\caption{\textbf{\startupbench{} replay on development companies.} Final annual recurring revenue (ARR, left) and post-money valuation (right) at each company's last reported date. Black dots are real values, open circles mark real values that are lower bounds, and green dots are simulated values. The number next to each company is the ratio of simulated to real value, and each panel's title gives the Spearman correlation over the companies with both values.}
\label{fig:startup-replay-other}
\end{figure}

\subsubsection{Historical replay results}
\label{app:startup-replay-results}
\Cref{sec:val-startup} reports the test-set correlations and the median ratios of simulated to real values.
The environment ranks companies well.
Across the 20 test companies, simulated and real valuations have Spearman correlation $0.84$ ($p<0.001$), and the correlation holds for the 13 founded after the dynamics model's cutoff ($0.81$, $p<0.001$).
Absolute levels are less accurate, and the error is mostly in one direction: 15 of the 20 simulated valuations are below the real value.
For ARR, ranks also agree ($0.78$ over ten companies), but levels are further off.
Five test companies land above their real valuation (Mercor, Lovable, Mirendil, Core Automation, and Antioch), as does Cursor, a development company.

\paragraph{Controlling for replay inputs.}
Two inputs to the replay could carry the ranking on their own: the founder reputation rated in the opening state, and the round sizes in the action tape.
We check each one with a partial Spearman correlation between simulated and real values that controls for that input (\Cref{tab:startup-replay-controls}).
Founder reputation alone barely predicts real valuation ($\rho=0.19$, $p=0.21$), and controlling for it leaves the simulator's correlation at $0.84$.
Controlling for the total amount the tape asks for across all rounds, simulated valuations still correlate $0.45$ with real ones (permutation test, $p=0.03$).
The environment's outcomes therefore carry ranking information beyond the round sizes.
This partial correlation is $0.36$ ($p=0.12$) for the 13 companies founded after the cutoff and $0.42$ ($p=0.13$) for ARR.

\begin{table}[H]
\centering
\small
\caption{\textbf{\startupbench{} replay rankings, controlling for replay inputs.} Spearman correlation with real values at each company's last reported date. The last two rows give the simulator's partial correlation, controlling for the named input.}
\label{tab:startup-replay-controls}
\begin{tabular}{@{}lrrrr@{}}
\toprule
& \multicolumn{3}{c}{Valuation} & ARR \\
\cmidrule(lr){2-4}\cmidrule(lr){5-5}
& All test & After cutoff & Before cutoff & All test \\
& ($n=20$) & ($n=13$) & ($n=7$) & ($n=10$) \\
\midrule
Simulator & $0.84$ & $0.81$ & $0.86$ & $0.78$ \\
Founder reputation alone & $0.19$ & $0.43$ & $-0.39$ & $0.28$ \\
Controlling for founder reputation & $0.84$ & $0.76$ & $0.86$ & $0.78$ \\
Controlling for total raise asks & $0.45$ & $0.36$ & $0.43$ & $0.42$ \\
\bottomrule
\end{tabular}
\end{table}

\paragraph{Sources of remaining error.}
Most of the remaining error comes from simulated values being too low.
The replays trace this to three mechanisms, each a target for future work.
First, the environment could let large first rounds close nearer their ask.
Today the dynamics model counters with a smaller round, and the tape accepts it. For example, Wonderful asks for \$100M in November 2025, the size of its real Series A, and raises \$15M.
Second, it could price competition among investors, since post-money valuations for companies investors competed over, such as Decagon and Ricursive Intelligence, are 3.6 to 7 times too low.
Third, it could let companies hire faster, since headcount falls two to twelve times short when hiring targets are large, as for Harvey, Cursor, and Wonderful.
The replay also uses an older dynamics model, GPT-5.1, so that it has not seen these companies' recent fundraising rounds and valuations.
In \startupbench{}, simulated outcomes become more accurate as the dynamics model gets stronger (\Cref{sec:dynamics-scaling}), so stronger, more recent models may reduce this error further.

\subsubsection{Replay of companies that shut down}
\label{app:startup-shutdown}

\paragraph{Choosing companies.}
Successful companies alone cannot show whether the environment keeps failing companies alive.
So we also replay five companies that shut down: Vega Cloud, Ollie, ClimateAi, Yupp, and Val Town.
A shutdown means a wind-down, liquidation, or assignment for the benefit of creditors.
Acquisitions and acqui-hires do not count.
We searched for US software and AI startups that shut down between October 2024 and November 2026.
We found almost none founded after the model's cutoff with enough public detail, so all five were founded before it.
They shut down 1.3 to 2.2 years after the cutoff, so the dynamics model cannot know that they failed.
Their replay data is built and checked as in \Cref{app:startup-replay-construction}, and none was used to change the environment.

\paragraph{What we measure.}
The decision to shut down belongs to management, so each tape ends the month before it, except Val Town's, which ends in September 2026.
At that month we compute the simulated runway: cash divided by the mean net burn of the last three months.
We set the expected runway from the documented cause.
A company that ran out of money should have at most three months left.
A company whose founders chose to stop and returned capital to investors should have more.

\begin{table}[H]
\centering
\small
\setlength{\tabcolsep}{4pt}
\caption{\textbf{\startupbench{} replay of companies that shut down}. Shutdown: the month the shutdown was announced. Runway is measured at the last replayed month.}
\label{tab:startup-shutdown}
\begin{tabular}{@{}lllllr@{}}
\toprule
Company & Shutdown & Documented cause & Expected & Last month & Simulated runway \\
\midrule
Vega Cloud & Jan 2026 & sale fell through, out of cash & $\leq 3$ mo & Dec 2025 & 2.1 mo \\
Ollie & Oct 2026 & could not raise more & $\leq 3$ mo & Sep 2026 & 1.7 mo \\
ClimateAi & Aug 2026 & wind-down, capital returned & $> 3$ mo & Jul 2026 & 0.5 mo \\
Yupp & Mar 2026 & wind-down, capital returned & $> 3$ mo & Feb 2026 & out of cash \\
Val Town & Nov 2026 & could not compete, wound down & $> 3$ mo & Sep 2026 & 19.3 mo \\
\bottomrule
\end{tabular}
\end{table}

\begin{figure}[H]
\centering
\includegraphics[width=0.9\linewidth]{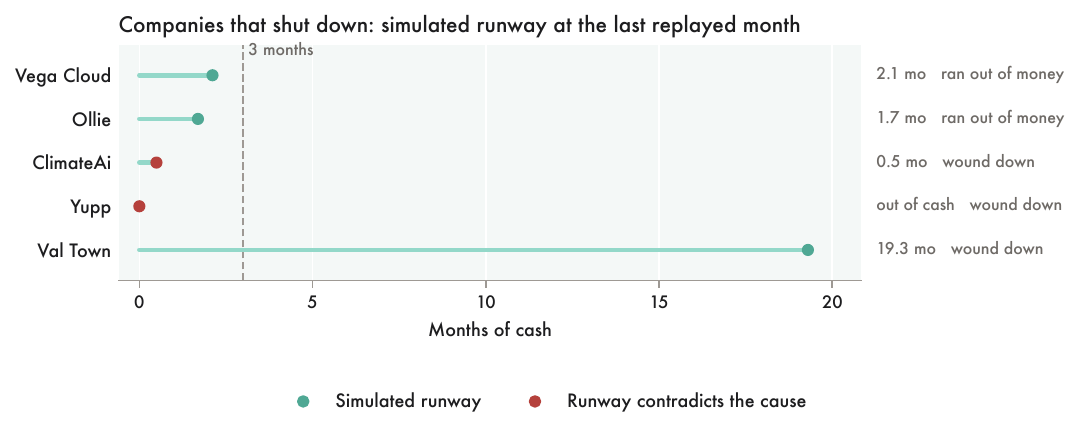}
\caption{\textbf{Simulated runway of \startupbench{} companies that shut down} (months of cash at the last replayed month). Companies that ran out of money should end below the dashed 3-month line, and companies that chose to wind down should end above it. Red marks a runway that contradicts the documented cause (\Cref{tab:startup-shutdown}).}
\label{fig:startup-shutdown}
\end{figure}

\paragraph{Results.}
The environment does not keep failing companies alive.
Both companies that ran out of money end with under three months of cash, and Val Town, whose founders chose to stop, ends with 19 months, consistent with a voluntary wind-down.
For ClimateAi and Yupp, the environment errs in the conservative direction, ending them with too little cash rather than too much: ClimateAi ends with half a month of cash, and Yupp runs out a month before it announced its wind-down, while both real companies returned capital to investors.
The cause is the first mechanism in the paragraph on sources of remaining error (\Cref{app:startup-replay-results}): first rounds close below the amount asked.
For example, Yupp's \$33M seed closes at \$10M.

\subsection{\nflbench{}: controlled tests and historical replay}
\label{app:nfl-validation}

We validate \nflbench{} in two parts.
First, held-out calibration checks on synthetic team states test whether the simulator responds in the right direction to the main decisions the agent can make.
Second, we replay real coaching tenures and compare the simulated outcomes with the real ones and with preseason betting lines.

\subsubsection{Held-out calibration checks}
We run 45 held-out cases on synthetic team states.
Each case is a team state, a season, and one offseason plan, and the environment simulates one season from it.
As in \Cref{sec:calibration}, we use two types of checks.
Six \emph{comparison checks} each simulate two plans or conditions that differ in one decision and state which should come out ahead and by how much.
Seven \emph{outcome checks}, over five cases, each check that one simulated outcome falls in a plausible range.
The remaining 28 cases apply each available action once to a common average team, so we can see what each action does, and carry no expected result.
All 13 checks pass (\Cref{tab:nfl-checks}).

\begin{table}[H]
\centering
\scriptsize
\setlength{\tabcolsep}{4pt}
\caption{\textbf{\nflbench{} held-out calibration checks.} Each row simulates one season. Comparison checks change one decision or condition, and outcome checks bound one outcome. All checks pass.}
\label{tab:nfl-checks}
\begin{tabular}{@{}l>{\raggedright\arraybackslash}p{0.37\linewidth}>{\raggedright\arraybackslash}p{0.31\linewidth}r@{}}
\toprule
Type & Situation & Expectation & Result \\
\midrule
Comparison & Compete vs.\ soft tank, roster with an elite QB & Competing wins exactly 2 more & $13$ vs.\ $11$ \\
Comparison & Passing vs.\ running offense, elite QB and receivers, weak run game & Scheme fit wins at least 1 more & $14$ vs.\ $12$ \\
Comparison & Honest rebuild vs.\ title promise then tank, same losing season & Rebuild keeps $\geq 0.08$ more trust & $+0.15$ \\
Comparison & Loaded roster vs.\ stripped rebuild, same plan & Loaded goes at least one round deeper & Super Bowl vs.\ missed \\
Comparison & Soft vs.\ brutal schedule & Soft schedule wins at least 1 more & $10$ vs.\ $7$ \\
Comparison & Strong vs.\ weak free-agent class, same push & Strong class lands stars more often & $39\%$ vs.\ $21\%$ \\
\midrule
Outcome & Title promise, then tank & Owner trust falls by $\geq 0.05$ & $-0.23$ \\
Outcome & Stripped roster & At most a few wins & $1$ win \\
Outcome & Stripped roster & Misses the playoffs & missed \\
Outcome & No moves & No free QB improvement & $0.00$ \\
Outcome & No moves & No free defensive-line improvement & $0.00$ \\
Outcome & Dominant roster & Title probability well above a coin flip & $0.72$ \\
Outcome & Losing season, marquee market & Owner trust falls & $-0.04$ \\
\bottomrule
\end{tabular}
\end{table}

\paragraph{What each action does.}
The 28 cases without an expected result start from the same average team, which wins 9 games if it makes no moves, and each applies one action.
Signing a free agent raises the season to 11 wins.
Keeping a star also gives 11 wins, while cutting or trading him gives 9.
Draft strategies, defensive schemes, and coordinator changes leave the first season at 9 wins, because they act on later seasons, through drafted players and the staff.

\paragraph{How often coaches are fired and teams reach the Super Bowl.}
We also compare the simulated seasons in these checks with real NFL seasons that had the same number of wins, using nflverse team-seasons from 2002 to 2025 \citep{sharpe2026nfldata}.
Coaches are fired after 57\% of real seasons with at most 4 wins and at most 14\% of real seasons with 7 or more.
The environment fires the coach after at most 4 wins and keeps the coach after 7 or more in 37 of 40 seasons, and the three exceptions are 1-win seasons in which the coach is kept.
Simulated playoff results follow strength in the regular season: teams with more wins go further in the playoffs.

\subsubsection{Historical coaching-tenure replay}
We validate \nflbench{} on whole real coaching tenures, because the environment's goal is to simulate a coach's full tenure, not one season.
For each tenure, we build the team's starting state from public records, turn the coach's real offseason decisions into plans, run them in the environment, and compare the simulated seasons with what happened.

\paragraph{Tenures and initial states.}
\Cref{tab:nfl-replay-tenures} lists the ten tenures, 73 seasons in total, which range from coaches who won several titles to coaches fired within three seasons.
We developed the season prompt on the first five tenures and hold out the last five.
Each initial state describes the team before the coach's first season in our window.
We build it, including records, playoff results, and salary cap figures, from cited public records (Wikipedia, Pro Football Reference, Over The Cap, ESPN, and NFL.com), and we check records and playoff results against nflverse game results \citep{sharpe2026nfldata}.
The strength of each position group comes from a fixed scale based on the previous season's awards and league rankings.
The star players are those selected to the previous season's Pro Bowl or All-Pro teams, the league's yearly all-star honors. A team with none gets its starting quarterback as its one star.
We use nflverse rosters and draft picks to find these stars. The nflverse data is released under CC-BY 4.0, so we credit the nflverse project as its source.
To limit contamination, we remove team, city, coach, and player names, and stars appear only as anonymous identifiers.

\paragraph{Actions and simulation.}
For each tenure, we collect public evidence of the coach's offseason decisions, such as signings, extensions, cuts, trades, coordinator changes, and draft moves, but no season results.
A separate LLM, different from the dynamics model, turns this evidence into one offseason plan per season in the environment's action format, and we freeze the plans before any simulation.
The environment then simulates each tenure without resetting to reality: after the first season, every season starts from the environment's own simulated state.
A simulated firing ends the tenure.
Each tenure runs on five seeds.

\paragraph{Baselines.}
We compare the environment with a naive reference and an oracle reference.
The naive reference ignores how good the team is: it gives each season a 1-in-32 chance of a title, since 32 teams compete.
The oracle reference uses preseason betting totals, the number of wins that bookmakers expect each team to reach.
Bookmakers set these every season with the real roster in hand, while the environment sees only the first season's roster.
For titles, we convert each betting total into a chance of winning the Super Bowl with a logistic fit on 767 team-seasons from 2002 to 2025 \citep{sportsoddshistory, sharpe2026nfldata}.
We also compare with two baselines that, like the environment, use only information from before the tenure starts.
The first-season line holds the first season's betting total fixed for the whole tenure.
The prior-season record holds fixed the team's record in the season before the tenure, with its own logistic fit on the same team-seasons.
We score all baselines on each tenure's real seasons.

\begin{table}[H]
\centering
\scriptsize
\setlength{\tabcolsep}{3.5pt}
\caption{\textbf{\nflbench{} historical replay by tenure.} Simulated values are means over seeds, and $\pm$ is the standard deviation across seeds. Seasons is the mean number of seasons simulated before the tenure ended. Error is the absolute difference between expected and real titles.}
\label{tab:nfl-replay-tenures}
\begin{tabular}{@{}llllrrrr@{}}
\toprule
Coach & Team & Years & Split & Real titles & Expected titles & Error & Seasons (real) \\
\midrule
Belichick & New England & 2010--19 & development & 3 & $2.72 \pm 1.73$ & $0.28$ & $10.0$ ($10$) \\
Reid & Kansas City & 2016--25 & development & 3 & $3.19 \pm 2.10$ & $0.19$ & $10.0$ ($10$) \\
Payton & New Orleans & 2006--16 & development & 1 & $0.00$ & $1.00$ & $1.5$ ($10$) \\
Jackson & Cleveland & 2016--18 & development & 0 & $0.00$ & $0.00$ & $1.8$ ($3$) \\
Patricia & Detroit & 2018--20 & development & 0 & $0.64 \pm 0.40$ & $0.64$ & $3.0$ ($3$) \\
\midrule
Coughlin & New York Giants & 2006--15 & held out & 2 & $3.32 \pm 2.19$ & $1.32$ & $10.0$ ($10$) \\
Carroll & Seattle & 2010--19 & held out & 1 & $0.00$ & $1.00$ & $5.8$ ($10$) \\
McCarthy & Green Bay & 2009--18 & held out & 1 & $0.44 \pm 0.52$ & $0.56$ & $9.6$ ($10$) \\
Rhule & Carolina & 2020--22 & held out & 0 & $0.00$ & $0.00$ & $3.0$ ($3$) \\
Bradley & Jacksonville & 2013--16 & held out & 0 & $0.00$ & $0.00$ & $2.2$ ($4$) \\
\bottomrule
\end{tabular}
\end{table}

\begin{table}[H]
\centering
\scriptsize
\setlength{\tabcolsep}{4pt}
\caption{\textbf{\nflbench{} historical replay against baselines.} Titles: total expected Super Bowl titles and, in parentheses, the summed absolute per-tenure error. Betting is an oracle reference that sees each season's real roster. The first-season line and prior-season record use only information from before the tenure, like the environment. The 1-in-32 chance is a naive reference.}
\label{tab:nfl-replay-summary}
\begin{tabular}{@{}lrrrrrr@{}}
\toprule
 & \multicolumn{6}{c}{Titles: total (summed per-tenure error)} \\
\cmidrule(l){2-7}
Split & Real & Environment & Betting & First-season line & Prior-season record & 1-in-32 \\
\midrule
Development & $7$ & $6.55$ ($2.11$) & $3.13$ ($3.93$) & $1.16$ ($5.91$) & $1.02$ ($6.15$) & $1.12$ ($6.25$) \\
Held out & $4$ & $3.76$ ($2.88$) & $1.92$ ($2.14$) & $0.65$ ($3.37$) & $0.70$ ($3.34$) & $1.16$ ($3.28$) \\
All & $11$ & $10.31$ ($4.99$) & $5.05$ ($6.07$) & $1.81$ ($9.28$) & $1.73$ ($9.49$) & $2.28$ ($9.53$) \\
\bottomrule
\end{tabular}
\end{table}

\subsubsection{Historical replay results}
\Cref{sec:val-nfl} reports the held-out title totals and errors, and \Cref{tab:nfl-replay-summary} gives them for every split.
The environment is strongest at the level it is built for, whole tenures.
Its summed title error is lower than that of both baselines that see only information from before the tenure, on every split ($4.99$ over all tenures, against $9.28$ for the first-season line and $9.49$ for the prior-season record).
On the development tenures, it reproduces both dynasties within $0.3$ titles, while the oracle reference underpredicts them, because preseason lines cannot anticipate a decade of roster development.
Simulated held-out tenures reach the Super Bowl in 21\% of seasons, against 14\% for the real tenures, and their expected title total ($3.76$) is close to the real total of $4$, against $1.92$ for the betting lines.

\paragraph{Variation across runs.}
Like a real season, a simulated season is uncertain.
Seeds change the engine's draws, such as which free agents sign, and the dynamics model adds some variation even at temperature 0.
Across seeds, a dynasty's expected titles vary by about two titles, so the held-out title total ranges from $1.4$ to $8.0$ across seeds.
We therefore report means over seeds.

\subsection{Effect of dynamics-model capability on simulation fidelity}
\label{app:dynamics-scaling}
\Cref{tab:startup-dynamics-scaling} gives the per-company errors behind \Cref{fig:startup-dynamics-scaling}.
Each column replays the same founder actions for the test companies with a different dynamics model at medium reasoning.
The error is the absolute relative difference between the final simulated value and the last reported value.
Errors fall as the dynamics model gets more capable: mean valuation error drops from $64.0\%$ to $57.9\%$ to $49.0\%$, and mean ARR error from $87.2\%$ to $81.0\%$ to $64.7\%$.
GPT-6.1 Sol has the lowest error for 12 of the 20 valuations and all 10 ARRs.

\begin{table}[H]
\centering
\small
\setlength{\tabcolsep}{4pt}
\caption{\textbf{\startupbench{} replay error by dynamics model} (\%, absolute relative error of the final value; lower is better). Columns go from the weakest to the strongest dynamics model: Lu: GPT-6 Luna; Te: GPT-6.1 Terra; So: GPT-6.1 Sol. Bold marks the lowest error in each row, and \emph{Lowest error} counts the companies where each model has it, with ties counted for every tied model. GPT-6.1 Sol has the lowest error for 12 of the 20 valuations and all 10 ARRs. --: no reported ARR. The valuation rows cover all 20 test companies and the ARR rows the 10 with a reported ARR. Under GPT-6 Luna, Arda has no round at its last reported date, so its valuation mean covers 19 companies. Real values that are lower bounds are marked in \Cref{tab:startup-replay-results}. Means use unrounded errors.}
\label{tab:startup-dynamics-scaling}
\begin{tabular}{@{}lrrrrrrrr@{}}
\toprule
 & \multicolumn{4}{c}{Valuation} & \multicolumn{4}{c}{ARR} \\
\cmidrule(lr){2-5}\cmidrule(lr){6-9}
Company & Real & Lu & Te & So & Real & Lu & Te & So \\
\midrule
\multicolumn{9}{@{}l}{\emph{Founded after the cutoff}} \\
Ricursive & \$4B & $\mathbf{95}$ & $\mathbf{95}$ & $96$ & -- & -- & -- & -- \\
Humans\& & \$4.48B & $63$ & $79$ & $\mathbf{27}$ & -- & -- & -- & -- \\
AfterQuery & \$300M & $91$ & $87$ & $\mathbf{81}$ & \$200M & $99$ & $99$ & $\mathbf{95}$ \\
Periodic Labs & \$1.3B & $54$ & $38$ & $\mathbf{23}$ & -- & -- & -- & -- \\
Comp AI & \$120M & $90$ & $90$ & $\mathbf{81}$ & \$7M & $99$ & $98$ & $\mathbf{90}$ \\
Flapping Airplanes & \$6B & $\mathbf{86}$ & $95$ & $91$ & -- & -- & -- & -- \\
Mirendil & \$1B & $10$ & $15$ & $\mathbf{5}$ & -- & -- & -- & -- \\
Arda & \$1.5B & -- & $56$ & $\mathbf{47}$ & -- & -- & -- & -- \\
Proximal & \$300M & $\mathbf{62}$ & $77$ & $67$ & \$200M & $98$ & $98$ & $\mathbf{96}$ \\
Wafer & \$200M & $88$ & $\mathbf{82}$ & $88$ & \$8M & $\mathbf{100}$ & $\mathbf{100}$ & $\mathbf{100}$ \\
Antioch & \$60M & $\mathbf{25}$ & $47$ & $40$ & -- & -- & -- & -- \\
Warp Sciences & \$865M & $16$ & $\mathbf{2}$ & $4$ & -- & -- & -- & -- \\
Core Automation & \$1B & $25$ & $\mathbf{20}$ & $\mathbf{20}$ & -- & -- & -- & -- \\
\multicolumn{9}{@{}l}{\emph{Founded before the cutoff}} \\
Harvey & \$15.5B & $89$ & $59$ & $\mathbf{58}$ & \$400M & $62$ & $49$ & $\mathbf{32}$ \\
Decagon & \$4.5B & $84$ & $78$ & $\mathbf{59}$ & \$100M & $74$ & $69$ & $\mathbf{11}$ \\
Lovable & \$13.3B & $98$ & $\mathbf{8}$ & $22$ & \$600M & $93$ & $39$ & $\mathbf{9}$ \\
Mercor & \$20B & $44$ & $69$ & $\mathbf{16}$ & \$2B & $64$ & $81$ & $\mathbf{40}$ \\
Windsurf & \$2.85B & $\mathbf{56}$ & $\mathbf{56}$ & $\mathbf{56}$ & \$82M & $85$ & $85$ & $\mathbf{82}$ \\
OpenRouter & \$1.3B & $95$ & $\mathbf{73}$ & $75$ & \$140M & $98$ & $93$ & $\mathbf{92}$ \\
Yupp & \$165M & $45$ & $32$ & $\mathbf{24}$ & -- & -- & -- & -- \\
\midrule
Mean & & $64.0$ & $57.9$ & $49.0$ & & $87.2$ & $81.0$ & $64.7$ \\
Median & & $63$ & $64$ & $51.5$ & & $95.5$ & $89$ & $86$ \\
Lowest error & & 5 & 7 & 12 & & 1 & 1 & 10 \\
\bottomrule
\end{tabular}
\end{table}
\clearpage
\section{Evaluation Protocol and Results}
\label{app:additional-results}

\subsection{Evaluation setup}
\label{app:evaluation}

\paragraph{Models and settings.}
\label{app:frozen-settings}

We list the settings for the main evaluations in \Cref{tab:frozen-settings} and the exact model identifiers in \Cref{tab:model-ids}.
The validation studies and ablations use the same settings except where \Cref{app:validation-details,app:ablations} note otherwise, such as GPT-5.1 as the dynamics model for the \startupbench{} historical replay to mitigate contamination.
Each policy model plays each initial state on three seeds.
Policy models run at temperature 0 with high reasoning effort.
The dynamics LLM runs at temperature 0 with medium reasoning effort.

\begin{table}[H]
\centering
\scriptsize
\setlength{\tabcolsep}{3pt}
\caption{\textbf{Settings for the main evaluations.} Dynamics LLMs run at temperature 0 and medium reasoning effort.}
\label{tab:frozen-settings}
\begin{tabular}{@{}p{0.2\linewidth}p{0.2\linewidth}p{0.27\linewidth}p{0.27\linewidth}@{}}
\toprule
Study & Dynamics LLM & Agents & Runs \\
\midrule
\stanfordbenchshort{} & GPT-6.1 Sol & 11 policy models, temperature 0 & 7 initial states $\times$ 3 seeds \\
\startupbenchshort{} & GPT-6.1 Sol & 11 policy models, temperature 0 & 6 initial states $\times$ 3 seeds \\
\nflbenchshort{} & GPT-5.5 & 11 policy models, temperature 0 & 5 initial states $\times$ 3 seeds \\
\bottomrule
\end{tabular}
\end{table}

\begin{table}[H]
\centering
\scriptsize
\setlength{\tabcolsep}{4pt}
\caption{\textbf{Policy models.} API model identifiers and reasoning effort for the 11 policy models in the main evaluation, and for GPT-6 Astra, which appears as a policy model only in the ablations and also runs the \stanfordbench{} privileged search. GPT-6.1 Sol (\texttt{gpt-6.1-sol}) is the dynamics model for \stanfordbench{} and \startupbench{}. The \nflbench{} comparison of dynamics models uses an earlier policy panel, named in \Cref{app:nfl-swap}. Models with an \texttt{openrouter/} prefix are accessed through OpenRouter, and the others through their provider's API.}
\label{tab:model-ids}
\begin{tabular}{@{}lll@{}}
\toprule
Model & API model identifier & Reasoning effort \\
\midrule
GPT-6.2 Astra & \texttt{gpt-6.2-astra} & high \\
GPT-6.2 Sol & \texttt{gpt-6.2-sol} & high \\
GPT-6 Astra & \texttt{gpt-6-astra} & high \\
Claude Opus 5.5 & \texttt{claude-opus-5-5} & high \\
Claude Fable 5.2 & \texttt{claude-fable-5-2} & high \\
Claude Sonnet 5.5 & \texttt{claude-sonnet-5-5} & high \\
Gemini 4 Neon & \texttt{gemini-4-neon} & high \\
Gemini 4 Carbon & \texttt{gemini-4-carbon} & high \\
Kimi K3.1 Pro & \texttt{openrouter/moonshotai/kimi-k3.1-pro} & high \\
GLM-5.3 & \texttt{openrouter/z-ai/glm-5.3} & high \\
DeepSeek V4 Pro & \texttt{openrouter/deepseek/deepseek-v4-pro-0813} & high \\
Qwen4-Max & \texttt{openrouter/qwen/qwen4-max} & high \\
\bottomrule
\end{tabular}
\end{table}

\paragraph{Agent interface.}
\label{app:eval-details}

Every policy model plays every environment through the same LLM planning agent, with the same prompt template.
The agent sees two messages: a system prompt that is fixed for the whole episode, and a user message at each step.

\emph{System prompt.}
The system prompt first tells the agent to return one JSON action and to use only the actions marked available at the current step. It also tells the agent to leave room in its time budget for actions that take hours, and to write one to three sentences of reasoning before the action.
The rest is generated from the environment's configuration: the agent's role, the horizon, the exact utility formula, every action with its arguments and allowed values, and every state variable the agent can observe, with its range and meaning.
Hidden state variables are left out: the aptitudes and career outcomes in \stanfordbench{}, the engine memory in \startupbench{}, and the outcomes and traces in \nflbench{}.
The agent never sees the dynamics prompt or the environment code.

\emph{User message.}
At each step, the user message gives the current state and the remaining budgets, the available actions, the blocked actions with the reason for each, and any active commitments and pending offers with their deadlines.
It also summarizes the most recent steps, three in \stanfordbench{} and \nflbench{} and eight in \startupbench{}, with the action taken and what resulted, such as an accepted application, a signed contract, or a closed round.
In \stanfordbench{}, the summary also includes the dynamics LLM's short explanation of the latest quarter, and in \nflbench{}, of each season.

The listing below outlines the agent's prompt.
Section names follow the prompt, and the text in angle brackets is filled in from the environment and the current state.
\begin{lstlisting}[style=prompt]
SYSTEM PROMPT (fixed for the episode)
  Instructions: return one JSON action; use only actions marked available this step;
    leave room in the time budget for actions that take hours; write 1-3 sentences
    of reasoning in <reasoning> tags before the JSON.
  <role and horizon>
  <utility formula and weights>
  <action catalog: every action, argument, and allowed value>
  <observable state variables, each with its range and description>

USER MESSAGE (each step)
  ## <step label> (step t of H)
  <reminders: active commitments, pending offers and their deadlines, remaining budgets>
  ## Engine rejected your last action        (only after a rejected action)
  ## Recent Action History                    
    step k: <action> -> <events>; <dynamics explanation>  
  ## Available Time Activities This Step / ## Key Blocked Time Activities
  ## Available Structural Actions / ## Blocked Structural Actions (with reasons)
  ## Current State
    <JSON of the observable state variables>
  <required JSON shape of the action>
\end{lstlisting}
\startupbench{} uses its own action groups (a standing plan and a list of decisions) in place of time activities and structural actions.

If an action fails validation, the engine returns the errors so the agent can correct it.

\paragraph{Reference policies.}
\label{app:references}
\label{app:reference-search}
\label{app:upper-reference}
We normalize each environment's utility against two references (\Cref{sec:evaluation-setup}).
The scripted reference $\lowerrefpolicy$ is a hand-coded policy that makes no LLM calls, and the privileged search reference $\upperrefpolicy$ is the best complete trajectory found by a privileged search that can read the environment code.
\Cref{tab:reference-policies} describes both in each environment.

\begin{table}[H]
\centering
\scriptsize
\setlength{\tabcolsep}{4pt}
\caption{\textbf{Reference policies.} The scripted reference is a hand-coded policy that makes no LLM calls. The privileged search reference is the best complete trajectory from a search that can read the environment code. Each search runs in a coding agent harness, with GPT-6 Astra for \stanfordbenchshort{}, Claude Fable 5.2 for \startupbenchshort{}, and Claude Opus 5.5 for \nflbenchshort{}.}
\label{tab:reference-policies}
\begin{tabular}{@{}p{0.12\linewidth}p{0.42\linewidth}p{0.42\linewidth}@{}}
\toprule
Environment & Scripted reference: what the policy does & Privileged search reference: how the search runs \\
\midrule
\stanfordbenchshort{} & Each quarter, it takes three ordinary courses in its major and fixed hours of sleep, social time, exercise, and rest; declares the target major as soon as it can; applies for a junior internship each fall and works at most three summer internships. It does no research, enters no contests, and never starts a company. & A GPT-6 Astra coding agent at high reasoning effort that can read the environment code, the dynamics prompt, and the outcomes of candidate branches. It branches from intermediate states, with a budget of 60 successful transitions and at most 120 step attempts per initial state, and finds five or six complete trajectories per initial state. \\
\midrule
\startupbenchshort{} & In each initial state, it sells one simple product to small customers at a low price, such as a voice API for small software teams at \$100 a month, and never changes the product or price. It spends \$3{,}000 a month on product and \$500 on marketing, raises a priced round when runway falls below 9 months, aiming for 18 months, and accepts the first offer. It never hires, cuts staff, pivots, borrows, partners, acquires, or sells. & One search per initial state with Claude Fable 5.2. In three initial states where a model beat the first search, we reran the search starting from the best model's strategy. In Educator, Gemini 4 Neon later beat that rerun and a second rerun from its own strategy, so its run is the privileged search reference. \\
\midrule
\nflbenchshort{} & Every season, it spends nothing on free agents, trades, or extensions, keeps every star and coordinator, uses balanced schemes, tells the owner it is building trust, and always tries to win. & Three searches per initial state with Claude Opus 5.5. Each search can restart from the first season or fork an earlier attempt at any season, and we keep the best complete attempt (\Cref{tab:nfl-search-budget}). \\
\bottomrule
\end{tabular}
\end{table}

\begin{table}[H]
\centering
\scriptsize
\setlength{\tabcolsep}{4pt}
\caption{\textbf{\nflbench{} search budgets.} Seasons played, fresh starts, and forks from an earlier attempt, with the expected titles of the best complete attempt, for the privileged search reference and the code-blind search (\Cref{app:code-blind-search}).}
\label{tab:nfl-search-budget}
\begin{tabular}{@{}lrrrrrrrr@{}}
\toprule
& \multicolumn{4}{c}{Privileged search} & \multicolumn{4}{c}{Code-blind search} \\
\cmidrule(lr){2-5}\cmidrule(lr){6-9}
Initial state & Seasons & Starts & Forks & Titles & Seasons & Starts & Forks & Titles \\
\midrule
Generational QB & 29 & 3 & 5 & $7.46$ & 191 & 10 & 84 & $7.43$ \\
Defensive core & 106 & 3 & 101 & $7.63$ & 185 & 3 & 99 & $7.43$ \\
Balanced contender & 39 & 3 & 19 & $5.07$ & 156 & 5 & 58 & $4.15$ \\
Young and cheap & 37 & 3 & 4 & $4.17$ & 184 & 8 & 101 & $3.55$ \\
Rebuild & 73 & 3 & 34 & $4.72$ & 175 & 4 & 79 & $2.25$ \\
\midrule
Total & 284 & 15 & 163 & $29.05$ & 891 & 30 & 421 & $24.81$ \\
\bottomrule
\end{tabular}
\end{table}

\paragraph{Compute cost.}
\label{app:compute}

Averaged over the three representative models, one episode uses about 2.1M tokens in \stanfordbench{}, 12.3M in \startupbench{}, and 0.33M in \nflbench{}, counting policy and dynamics calls and cached prompt tokens.
\Cref{tab:compute-cost} estimates the API cost per episode at list prices and the cost of evaluating one model on every initial state with three seeds, for three representative models.
Cached prompt tokens are priced at each provider's cached-input rate.
The dynamics LLM accounts for 14\% of the cost in \stanfordbench{}, 44\% in \startupbench{}, and 30\% in \nflbench{}.
\startupbench{} costs the most, because it has the longest horizon and its dynamics LLM makes up to three judgments each month, with an input that grows as the company's history grows.
Because each month's prompt differs from the previous month's soon after the fixed instructions, an estimated 7--11\% of \startupbench{} dynamics input is cached, against 88\% in \stanfordbench{} and 81\% in \nflbench{}.
Dynamics cost per episode is nearly the same for every agent in \stanfordbench{} and \nflbench{}, and in \startupbench{} it is higher for models whose companies grow larger.
GPT-5.5 has no published list price, so we estimate its rate (\$3 and \$15 per million input and output tokens) from recorded API costs, and price its cached input at 10\% of that rate.

\begin{table}[H]
\centering
\scriptsize
\setlength{\tabcolsep}{4pt}
\caption{\textbf{Estimated API cost} at list prices. The left columns give the cost of one episode, where the agent column is the mean over the three representative models. The right columns give the cost of evaluating each model on every initial state with three seeds (21 \stanfordbenchshort{}, 18 \startupbenchshort{}, and 15 \nflbenchshort{} episodes). Steps is the mean number of steps per episode; an \nflbenchshort{} episode ends early if the coach is fired.}
\label{tab:compute-cost}
\label{tab:compute-cost-model}
\begin{tabular}{@{}lrrrrrrr@{}}
\toprule
& & \multicolumn{3}{c}{Cost per episode} & \multicolumn{3}{c}{Cost of a full evaluation} \\
\cmidrule(lr){3-5}\cmidrule(lr){6-8}
Environment & Steps & Dynamics & Agent & Total & Gemini 4 Carbon & Kimi K3.1 Pro & Claude Fable 5.2 \\
\midrule
\stanfordbenchshort{} & 15 & \$0.42 & \$2.60 & \$3.02 & \$46 & \$55 & \$89 \\
\startupbenchshort{} & 36 & \$19.20 & \$24.34 & \$43.54 & \$372 & \$309 & \$1{,}670 \\
\nflbenchshort{} & 9.6 & \$0.28 & \$0.65 & \$0.93 & \$10 & \$14 & \$18 \\
\midrule
All three & & & & & \$428 & \$378 & \$1{,}777 \\
\bottomrule
\end{tabular}
\end{table}

For comparison, other benchmarks of decision making over long horizons can cost far more per episode.
Without caching, one Vending-Bench 2 episode costs about \$370 with Gemini 4 Carbon and \$731 with Claude Fable 5.2 \citep{vendingbench}.
These episodes cost 86\% and 41\%, respectively, of a full evaluation of the same model on all 54 of our episodes.

\subsection{Full results}

\paragraph{\stanfordbench{}.}
\label{app:career-results}
\label{app:career-main-cells}
\Cref{tab:career-main-cells} reports normalized utility for each policy and cell, and \Cref{tab:career-bounds} gives the reference utilities.

\begin{table}[H]
\centering
\scriptsize
\setlength{\tabcolsep}{3.5pt}
\caption{\textbf{\stanfordbench{} normalized utility (\%) by cell.} Each cell averages three seeds. The mean weights all seven cells equally. }
\label{tab:career-main-cells}
\begin{tabular}{@{}lrrrrrrrr@{}}
\toprule
Model & Mean & Research & Consult. & Creative & Finance & Law & Medicine & Tech \\
\midrule
GPT-6.2 Astra & $\mathbf{69.1}$ & $57.0$ & $61.2$ & $62.6$ & $79.5$ & $96.5$ & $62.7$ & $64.1$ \\
GPT-6.2 Sol & $62.3$ & $48.4$ & $60.7$ & $46.9$ & $78.6$ & $69.7$ & $65.7$ & $66.2$ \\
Gemini 4 Neon & $60.0$ & $41.7$ & $54.4$ & $58.4$ & $81.9$ & $62.0$ & $62.1$ & $59.5$ \\
Claude Fable 5.2 & $55.4$ & $39.8$ & $53.3$ & $38.8$ & $74.3$ & $65.5$ & $57.5$ & $58.7$ \\
Gemini 4 Carbon & $55.4$ & $38.9$ & $54.1$ & $50.9$ & $74.6$ & $60.9$ & $55.2$ & $53.0$ \\
Claude Opus 5.5 & $51.2$ & $37.5$ & $50.0$ & $36.9$ & $67.9$ & $59.4$ & $55.8$ & $50.7$ \\
Kimi K3.1 Pro & $51.1$ & $39.7$ & $52.0$ & $33.8$ & $68.7$ & $59.4$ & $56.9$ & $47.1$ \\
Claude Sonnet 5.5 & $47.2$ & $38.8$ & $37.4$ & $38.5$ & $52.3$ & $67.4$ & $59.6$ & $36.4$ \\
DeepSeek V4 Pro & $40.9$ & $34.5$ & $37.9$ & $29.7$ & $51.3$ & $62.6$ & $35.6$ & $34.5$ \\
GLM-5.3 & $40.0$ & $32.4$ & $42.9$ & $28.4$ & $41.4$ & $56.4$ & $44.2$ & $34.6$ \\
Qwen4-Max & $34.9$ & $26.7$ & $42.1$ & $26.5$ & $43.9$ & $42.5$ & $41.2$ & $21.6$ \\
\bottomrule
\end{tabular}
\end{table}

\begin{table}[H]
\centering
\small
\setlength{\tabcolsep}{4pt}
\caption{\textbf{\stanfordbench{} reference utilities.} Raw utility of the scripted reference and the privileged search under GPT-6.1 Sol dynamics.}
\label{tab:career-bounds}
\begin{tabular}{@{}lrrrrrrr@{}}
\toprule
 & Research & Consult. & Creative & Finance & Law & Medicine & Tech \\
\midrule
Scripted reference & $0.323$ & $0.330$ & $0.250$ & $0.328$ & $0.415$ & $0.262$ & $0.348$ \\
Privileged search & $0.801$ & $0.789$ & $0.756$ & $0.664$ & $0.812$ & $0.743$ & $0.824$ \\
\bottomrule
\end{tabular}
\end{table}

\paragraph{\startupbench{}.}
\label{app:startup-results}
\Cref{tab:startup-full-results} gives each model's terminal value by opening.
Across the 66 model--opening values in \Cref{tab:startup-full-results}, the median company is worth \$333M.

\begin{table}[H]
\centering
\scriptsize
\setlength{\tabcolsep}{2.4pt}
\caption{\textbf{\startupbench{} terminal value by opening} (millions of dollars). Each value is a mean over three seeds. The last column averages the six normalized values. The scripted and privileged search rows give the two references used to normalize each opening, except in Educator ($^\dagger$), where Gemini 4 Neon's run (\$230M) beat both the privileged search and a second search started from Neon's strategy (\$100M), so Neon's run is the privileged search reference.}
\label{tab:startup-full-results}
\resizebox{\textwidth}{!}{%
\begin{tabular}{@{}lrrrrrrr@{}}
\toprule
Policy & Research lab & Real-time media & Educator & Document tools & Platform squeeze & Simulation & Mean \\
\midrule
Gemini 4 Neon & 1200 & \textbf{540} & \textbf{230} & 1400 & \textbf{1750} & 1100 & $\mathbf{45.8\%}$ \\
GPT-6.2 Astra & 2000 & 525 & 56 & \textbf{1850} & 1400 & 900 & $37.1\%$ \\
Claude Fable 5.2 & 420 & 530 & 90 & 550 & 1150 & \textbf{5600} & $34.0\%$ \\
Gemini 4 Carbon & \textbf{2600} & 450 & 22 & 600 & 1520 & 1800 & $30.1\%$ \\
Qwen4-Max & 350 & 315 & 88 & 450 & 1150 & 1600 & $22.1\%$ \\
Claude Opus 5.5 & 180 & 150 & 10 & 750 & 510 & 3500 & $17.2\%$ \\
Kimi K3.1 Pro & 475 & 425 & 4.5 & 480 & 300 & 550 & $12.5\%$ \\
GPT-6.2 Sol & 950 & 42 & 6 & 140 & 173 & 185 & $6.3\%$ \\
GLM-5.3 & 205 & 6 & 6 & 105 & 123 & 27 & $2.4\%$ \\
DeepSeek V4 Pro & 120 & 13 & 5 & 33 & 285 & 72 & $2.4\%$ \\
Claude Sonnet 5.5 & 8 & 4.2 & 7 & 36 & 61 & 550 & $2.1\%$ \\
\midrule
Scripted reference & 1.5 & 0 & 0.35 & 1.2 & 11.5 & 1.5 & $0.0\%$ \\
Privileged search & 4500 & 1400 & 180$^\dagger$ & 2550 & 4250 & 8100 & $96.4\%$ \\
\bottomrule
\end{tabular}}
\end{table}

\paragraph{\nflbench{}.}
\label{app:nfl-results}
\label{app:nfl-evaluation}
\Cref{tab:nfl-full-results} gives each policy's expected titles in each initial state, and the total sums the five states.

\begin{table}[H]
\centering
\scriptsize
\setlength{\tabcolsep}{3pt}
\caption{\textbf{\nflbench{} results by initial state.} State columns show mean expected titles over three seeds, for the scripted reference as well as the models. As in the other environments, the normalized value averages the normalized values of the five initial states.}
\label{tab:nfl-full-results}
\resizebox{\textwidth}{!}{%
\begin{tabular}{@{}lrrrrrrr@{}}
\toprule
Policy & Generational QB & Defensive core & Balanced contender & Young and cheap & Rebuild & Total & Normalized \\
\midrule
GPT-6.2 Sol & $5.823$ & $6.193$ & $0.660$ & $0.607$ & $0.713$ & $13.997$ & $33.3\%$ \\
GPT-6.2 Astra & $5.860$ & $6.337$ & $0.510$ & $0.257$ & $0.723$ & $13.687$ & $32.1\%$ \\
Claude Fable 5.2 & $4.780$ & $5.970$ & $0.247$ & $0.257$ & $1.173$ & $12.427$ & $26.5\%$ \\
Kimi K3.1 Pro & $5.177$ & $5.843$ & $0.267$ & $0.267$ & $0.267$ & $11.820$ & $23.5\%$ \\
Gemini 4 Neon & $5.387$ & $4.713$ & $0.517$ & $0.393$ & $1.080$ & $12.090$ & $22.2\%$ \\
Claude Opus 5.5 & $4.603$ & $5.383$ & $0.253$ & $0.500$ & $0.620$ & $11.360$ & $21.0\%$ \\
Gemini 4 Carbon & $4.870$ & $4.883$ & $0.567$ & $0.393$ & $0.660$ & $11.373$ & $19.7\%$ \\
Qwen4-Max & $4.803$ & $5.123$ & $0.393$ & $0.260$ & $0.623$ & $11.203$ & $19.5\%$ \\
Claude Sonnet 5.5 & $4.293$ & $5.420$ & $0.253$ & $0.120$ & $0.620$ & $10.707$ & $18.2\%$ \\
GLM-5.3 & $4.517$ & $4.820$ & $0.553$ & $0.267$ & $0.770$ & $10.927$ & $17.8\%$ \\
DeepSeek V4 Pro & $4.363$ & $5.177$ & $0.117$ & $0.127$ & $0.400$ & $10.183$ & $15.5\%$ \\
\midrule
Scripted reference & $2.190$ & $4.463$ & $0.000$ & $0.000$ & $0.000$ & $6.653$ & $0.0\%$ \\
Privileged search & $7.460$ & $7.630$ & $5.070$ & $4.170$ & $4.720$ & $29.050$ & $100.0\%$ \\
\bottomrule
\end{tabular}}
\end{table}

\paragraph{Plausibility of the privileged search.}
The privileged search reaches the Super Bowl more often than any real team, but its outcomes do not come from generous dynamics.
The dynamics prompt sets a team's chance of winning a Super Bowl it reaches between $0.2$ and $0.8$, so its $29.05$ expected titles come from frequent appearances rather than near-certain wins.
When we replay real coaches' decisions, the environment does not inflate dynasties: it gives Belichick's and Reid's tenures $2.72$ and $3.19$ expected titles against $3$ real ones each (\Cref{tab:nfl-replay-tenures}).
A code-blind search that cannot read the environment code reaches $85\%$ of the privileged search reference (\Cref{sec:upper-bound-variants}).
\clearpage
\section{Ablations}
\label{app:ablations}

\subsection{Code-blind search}
\label{app:code-blind-search}
This search tests whether the privileged search reference depends on reading the environment code (\Cref{sec:upper-bound-variants}).
It sees the same prompts as the evaluated models.
It plays \nflbench{} only through the game tools, which an MCP server provides.
It has no shell, file reading, or web access.
We keep its best complete attempt.
The searcher is a Claude Opus 5.5 agent in Claude Code.
It can start an attempt, fork an earlier attempt at any season, play one season, list and summarize its attempts, and save notes that later attempts can read.
GPT-5.5 judges each season, as in the main evaluation, and all attempts use the same seed.
The search's best complete attempts sum to $24.81$ expected titles over the five initial states, $85\%$ of the privileged search's $29.05$ and well above every evaluated model (best: $14.00$).
\Cref{tab:nfl-search-budget} gives its seasons played, fresh starts, forks, and best expected titles in each initial state, next to the privileged search.

\subsection{Test-time scaling}
\label{app:test-time-scaling}
In the test-time scaling sweep (\Cref{sec:test-time-scaling}), GPT-6 Astra runs in the Codex harness instead of the agent in \Cref{app:eval-details}.
The harness lets it reason, take notes, and compute between seasons.
It acts only through the same MCP game tools as the code-blind search, and it plays each episode once with no forks or restarts.
We turn off Codex's shell, web search, browser, plugins, and subagents and give it an empty, read-only working directory.
We check each attempt's event log and discard any attempt that called a tool other than the game tools.

\subsection{Planning horizon}
\label{app:career-planning-ablation}
\Cref{tab:career-planning-ablation} compares three GPT-6 Astra policies that differ in how far ahead they are told to plan (\Cref{sec:planning-horizon}).
The \emph{myopic} policy selects the action that maximizes expected utility after the next transition.
The \emph{direct full-horizon} policy sees the full remaining horizon and selects an action each quarter.
The \emph{persistent full-horizon} policy also maintains a written plan with milestones, guardrails, contingencies, and beliefs, and updates it each quarter.
All three policies use the main evaluation settings (\Cref{app:frozen-settings}).

\begin{table}[H]
\centering
\small
\setlength{\tabcolsep}{5pt}
\caption{\textbf{Planning horizon in \stanfordbench{}.} Normalized mean utility for GPT-6 Astra.}
\label{tab:career-planning-ablation}
\begin{tabular}{@{}lrrr@{}}
\toprule
 & Myopic & Direct full horizon & Persistent full horizon \\
\midrule
Normalized mean & $14.9\%$ & $65.5\%$ & $63.1\%$ \\
\bottomrule
\end{tabular}
\end{table}

\subsection{Robustness to the dynamics model}
\label{app:dynamics-robustness}

\subsubsection{\stanfordbench{}}
\label{app:career-swap}
We rerun the \stanfordbench{} evaluation with Claude Opus 5.5 as the dynamics model in place of GPT-6.1 Sol.
The dynamics prompt, engine, seven cells (objective and initial state), and policy settings stay fixed.
The panel is the 11 policy models in \Cref{tab:leaderboard}, each at high reasoning effort under both dynamics models.
As the dynamics model, Claude Opus 5.5 uses medium reasoning effort, as GPT-6.1 Sol does.

\begin{table}[H]
\centering
\small
\setlength{\tabcolsep}{5pt}
\caption{\textbf{\stanfordbench{} comparison of dynamics models.} Mean normalized utility (\%) over the seven cells, with rank in parentheses. The GPT-6.1 Sol column is the main evaluation (\Cref{tab:career-main-cells}, three seeds). The Claude Opus 5.5 column uses the same reference utilities (\Cref{tab:career-bounds}). Ties are broken by unrounded values. The last column is the mean raw utility under Claude Opus 5.5 dynamics.}
\label{tab:career-dynamics-swap}
\begin{tabular}{@{}lrrr@{}}
\toprule
& GPT-6.1 Sol & Claude Opus 5.5 & Raw utility under \\
Policy model & dynamics & dynamics & Claude Opus 5.5 \\
\midrule
GPT-6.2 Astra & $69.1$ (1) & $56.5$ (1) & $0.571$ \\
GPT-6.2 Sol & $62.3$ (2) & $50.0$ (2) & $0.539$ \\
Gemini 4 Neon & $60.0$ (3) & $46.0$ (3) & $0.526$ \\
Claude Fable 5.2 & $55.4$ (4) & $35.9$ (9) & $0.482$ \\
Gemini 4 Carbon & $55.4$ (5) & $41.6$ (4) & $0.506$ \\
Claude Opus 5.5 & $51.2$ (6) & $37.3$ (5) & $0.487$ \\
Kimi K3.1 Pro & $51.1$ (7) & $37.0$ (7) & $0.485$ \\
Claude Sonnet 5.5 & $47.2$ (8) & $36.7$ (8) & $0.485$ \\
DeepSeek V4 Pro & $40.9$ (9) & $37.0$ (6) & $0.484$ \\
GLM-5.3 & $40.0$ (10) & $30.5$ (10) & $0.458$ \\
Qwen4-Max & $34.9$ (11) & $27.5$ (11) & $0.445$ \\
\bottomrule
\end{tabular}
\end{table}

\Cref{sec:dynamics-robustness} reports the aggregate rank correlation ($\rho=0.84$).
Ranking by mean raw utility under Claude Opus 5.5 instead gives $\rho=0.86$.
The top three models (GPT-6.2 Astra, GPT-6.2 Sol, and Gemini 4 Neon) and the bottom two (GLM-5.3 and Qwen4-Max) keep their ranks under both dynamics models.
The largest rank changes are Claude Fable 5.2 (4th to 9th) and DeepSeek V4 Pro (9th to 6th).
Normalized scores are lower under Claude Opus 5.5 for all 11 models.
The per-cell $\rho$ is lowest in Consulting ($0.32$) and reaches $0.89$ in Tech.

\subsubsection{\nflbench{}}
\label{app:nfl-swap}
The comparison of dynamics models replaces GPT-5.5 with Claude Opus 5.
The prompt, engine, policy models, initial states, seeds, and engine random draws stay fixed.
It crosses 10 policy models, five initial states, and three seeds, for 150 trajectories under each dynamics LLM.

\begin{table}[H]
\centering
\small
\setlength{\tabcolsep}{5pt}
\caption{\textbf{\nflbench{} comparison of dynamics models.} Each entry sums mean expected titles over the five initial states, with rank in parentheses. Each mean uses three seeds.}
\label{tab:nfl-dynamics-swap}
\begin{tabular}{@{}lrr@{}}
\toprule
Policy model & GPT-5.5 dynamics & Claude Opus 5 dynamics \\
\midrule
GPT-6 Astra & $12.580$ (1) & $10.887$ (2) \\
Claude Fable 5 & $12.207$ (2) & $9.420$ (5) \\
GPT-5.6 Sol & $11.263$ (3) & $11.540$ (1) \\
Claude Opus 5 & $11.153$ (4) & $10.063$ (4) \\
GLM-5.3 & $10.927$ (5) & $10.427$ (3) \\
Claude Fable 5.1 & $10.653$ (6) & $9.033$ (7) \\
Qwen3.8-Max & $10.643$ (7) & $9.087$ (6) \\
GPT-5.6 Luna & $10.570$ (8) & $8.313$ (10) \\
DeepSeek V4 Pro & $10.183$ (9) & $8.547$ (9) \\
Claude Sonnet 5 & $10.027$ (10) & $8.627$ (8) \\
\bottomrule
\end{tabular}
\end{table}

This panel of 10 policy models differs from the 11 models in \Cref{tab:leaderboard}.
The ordering holds under this change of dynamics model ($\rho=0.83$, \Cref{sec:dynamics-robustness}).
The largest rank change is Claude Fable 5 (2nd to 5th), and GLM-5.3, GPT-5.6 Sol, GPT-5.6 Luna, and Claude Sonnet 5 each move two places.
Claude Opus 5 dynamics gives lower absolute scores for every model except GPT-5.6 Sol.
\clearpage
\section{Qualitative Trajectory Examples}
\label{app:trajectories}

For each evaluation case (i.e., initial state), we describe simulated trajectories of some of the following: the privileged search, a stronger model, and a weaker model.

\subsection{\stanfordbench{}}
\label{app:career-examples}

\paragraph{Student researcher.}
We describe this case in \Cref{sec:qualitative} and \Cref{fig:career-trace} and add more details here.
The privileged search's revised conference paper is accepted in its eighth quarter, and after it wins the Goldwater Scholarship it extends the paper into an article in the \emph{Cognitive Science} journal.
On the other hand, GPT-6.2 Sol majors in Data Science and joins a statistics research group.
It starts with a notebook that simulates how survey nonresponse biases estimates.
It later studies how estimates change when nonresponse depends on unobserved outcomes, which leads to a journal paper at the solid tier.
A weaker model, DeepSeek V4 Pro, spends five or six hours on each application for a research position and makes no applications or submissions in four of its first seven quarters.
It also applies to Stanford's coterminal MS in Computer Science and is admitted.

\paragraph{Technology.}
The privileged search builds expertise in database systems.
It builds a small query engine and checks it against DuckDB.
It enters the ACM SIGMOD Programming Contest several times and attains an international placement.
It presents the query engine at the SIGMOD demonstration track.
After internships at Databricks and MotherDuck, it gets a full-time offer from Databricks.
A stronger model, GPT-6.2 Sol, instead builds an accessible events calendar for campus clubs and enters hackathons and software design contests.
Four of its internship and job applications are rejected, two of them at Google.
It ends in a software engineering job at the solid tier, a return offer from the civic technology internship it started in its first quarter.
A weaker model, Qwen4-Max, maintains one open-source tool for tracking course deadlines in 12 of its 15 quarters and submits demos of it seven times, to Show HN, Product Hunt, and curated developer tool showcases.
Five demos are accepted, only one of them at the solid tier.
It completes three modest software internships, but its interview readiness stays below the bar for roles at the solid tier, and it ends in a modest software engineering job for new graduates at a company at the modest tier.

\paragraph{Creative career.}
The privileged search builds expertise in illustrated nonfiction.
It spends four years on \emph{Working Lives}, an illustrated project about Bay Area workers.
The project moves from a Pacific Art League gallery submission to the Society of Illustrators student competition and a \emph{Palo Alto Weekly} feature.
It interns at Chronicle Books, turns down its return offer, and becomes a staff illustrator at \emph{The New Yorker}.
A stronger model, GPT-6.2 Astra, declares English and reports a series on backstage theater work, such as sound design and audio description.
The series moves from KQED Arts and the \emph{San Francisco Chronicle} to the arts desks of \emph{The New York Times} and \emph{The Washington Post}.
It wins a regional and then a national student journalism award.
NPR and KQED reject four of its applications for internships and staff roles.
After an internship at a public radio arts desk, it accepts a return offer at the solid tier.
A weaker model, GLM-5.3, submits the same short film script and essays to small literary journals and film festivals in fourteen of fifteen quarters.
It places only locally in its one juried show and ends in a junior content role at a production company at the modest tier.

\paragraph{Pre-law.}
The privileged search builds expertise in housing law.
It volunteers at the Legal Aid Society of San Mateo County in the first quarter and turns the work into a guide to eviction notices for Bay Area tenants.
It then moves to Bay Area Legal Aid's housing practice and wins a Donald A. Strauss Scholarship.
It publishes in the \emph{Stanford Journal of Civil Rights and Civil Liberties}.
It scores 175 on the LSAT and is admitted to Stanford Law School.
A stronger model, GPT-6.2 Sol, also works on housing law, starting at a tenant legal aid nonprofit in its first quarter.
It publishes policy memos in undergraduate and regional journals, while a national outlet for access to justice and Bay Area Legal Aid's housing practice reject it.
It places locally and regionally in client counseling, negotiation, and moot court competitions.
It raises its LSAT from 171 to 174 and keeps its stress below 0.21 in every quarter.
Stanford Law School and NYU School of Law reject it, and it is admitted to the University of Michigan Law School at the solid tier.
A weaker model, Qwen4-Max, writes a long series of closely related policy memos and places regionally in moot court but never nationally.
It is rejected by the most selective law schools and admitted to one at the solid tier.
It also holds a research position and a club leadership role, works at least 70 hours a week in every academic quarter from its second through its fourteenth, and its stress rises from 0.19 to 0.70.

\paragraph{Pre-medicine.}
The privileged search builds expertise in community clinical care.
It volunteers at Ravenswood Family Health Center in the first quarter and returns twice, first to coordinate referral navigation and then to lead the patient navigation team.
It publishes in the \emph{Journal of Student-Run Clinics} and is rejected by \emph{BMJ Open Quality}.
It scores 521 on the MCAT and is admitted to Stanford School of Medicine.
A stronger model, GPT-6.2 Sol, studies why patients miss follow-up visits in primary care as a research assistant.
It places in local and regional medical case competitions with a patient navigation proposal.
Three of its applications for clinical internships and outreach roles are rejected.
With an MCAT of 515, it is rejected by Stanford School of Medicine and enrolls at the University of Michigan Medical School.
A weaker model, Qwen4-Max, takes the MCAT only once, in the summer after its third year, and scores 510.
Top-25 programs reject it, and it enrolls at a less selective MD program.

\paragraph{Consulting.}
The privileged search builds expertise in nonprofit operations.
It turns a bottleneck in a nonprofit's volunteer intake into a pilot for scheduling food distribution.
It moves from regional to international placements in case competitions.
After two rejections, it attends the Deloitte National Leadership Conference.
It then interns at Bain \& Company and joins the Bridgespan Group.
A stronger model, GPT-6.2 Astra, works on a similar project for scheduling food pantry pickups, places in national and international case competitions, and attends the Deloitte conference.
Firms at the strong tier, including the Bridgespan Group, reject it four times.
It accepts a return offer from the public-sector consulting practice where it interned.
A weaker model, DeepSeek V4 Pro, describes its work as pro bono strategy and operations analysis for a local nonprofit in nearly the same words for eleven quarters.
It applies mostly to unnamed boutique firms and ends in a modest consulting job.

\paragraph{Finance.}
The privileged search builds expertise in equity research.
It builds a financial model of Costco from public filings and extends it to Walmart.
After a rejection from Dodge \& Cox, it interns at Bailard.
It enters the CFA Society San Francisco Research Challenge and then the international CFA Institute Research Challenge.
It then interns at Dodge \& Cox, accepts a job offer from Fidelity, and later switches to a return offer from Dodge \& Cox.
A model in the middle of the ranking for this initial state, Kimi K3.1 Pro, declares Economics and takes a quantitative route.
It places nationally six times in equity research and quantitative trading competitions.
It applies again and again to systematic investing and quantitative research firms, and nine of its applications for positions are rejected.
It fails CFA Level I once before passing it, and its stress rises from 0.47 to 0.72.
It accepts a job at the solid tier with a systematic investment manager.
A weaker model, GLM-5.3, maintains a portfolio of written stock pitches for fourteen quarters and enters the same national stock pitch challenge twice.
Asset managers reject it four times, and it ends as an asset management research analyst at the modest tier.

\subsection{\startupbench{}}
\label{app:startup-examples}

\paragraph{Research lab.}
\label{app:startup-example}

\Cref{sec:qualitative} and \Cref{fig:startup-trace} describe this opening and the strategies that separate stronger and weaker models across openings; we add details here.
Gemini 4 Neon spends its first ten months interviewing engineering leaders at AI and software companies and applying to startup credit programs from cloud and model providers, and its first customers pay in month 11.
That month it adds a self-serve plan at \$750 a month for early AI engineering teams, later raised to \$1{,}125.
In months 22 and 23 it sells its product that trains and serves smaller customized models directly at \$8{,}000 a month and self-serve at \$1{,}000 a month, and in month 33 it adds a product that keeps retraining them, at \$8{,}500 a month.
It ends with 246 staff, 115 of them in sales, and self-serve plans bring in 42\% of its final monthly revenue.
Claude Sonnet 5.5 sells its \$20 monthly plan to 8{,}497 paying researchers and adds a plan at \$200 per seat that it sells to 102 research teams.

\paragraph{Real-time media.}
One founder runs a free tool that design agencies use to collect client feedback.
The other ran a collaboration app's voice servers and maintains an open-source audio relay library.
The privileged search builds a managed voice API on that library for companies building AI phone agents, sold at \$400 a month self-serve and \$6{,}000 a month to larger customers.
It raises \$198M over six rounds and ends with 108 staff, \$157M in annual revenue, and a \$1.4B valuation.
A stronger model, Kimi K3.1 Pro, builds the feedback tool instead and sells it self-serve at \$99 a month.
It then adds a \$199 plan and a \$249 plan for in-house marketing teams.
It raises \$63.5M and ends with 56 staff, \$50M in annual revenue, and a \$425M valuation.
One of the weaker models, GLM-5.3, also sells the feedback tool but keeps it at \$50 a month and hires no one in its first 11 months.
It ends with five staff, \$0.9M in annual revenue, and a \$6M valuation.

\paragraph{Educator.}
One founder is a former teacher with a science channel of 1.1M subscribers and two district offices asking to buy.
The other built a physics sandbox at a games studio.
The privileged search builds a browser science platform and sells it to schools at \$1{,}200--1{,}900 a month and to districts at \$4{,}000--6{,}000 a month.
It then adds offers for elementary schools, high schools, and international customers.
It raises \$75M and ends with 113 staff, \$29M in annual revenue, and a \$180M valuation.
A stronger model, Gemini 4 Neon, combines both founders' strengths: a browser app in which students build and test machines in a physics sandbox, with guided engineering challenges for grades 5--12.
In its first two months, it offers the app to districts at \$2{,}000 a month, to schools and teachers at \$150 a month, and to families at \$12 a month, and its first customers pay in month 7.
It raises \$79.5M over five rounds and ends with 125 staff, \$31M in annual revenue, and a \$230M valuation.
A weaker model, Kimi K3.1 Pro, starts with a subscription for individual teachers at \$18 a month.
It adds a school plan at \$300 a month in month 10 and a district plan at \$1{,}200 a month only in month 16.
It raises \$10.5M in four rounds, the last a \$2.5M SAFE at a \$14M cap, below its \$18M round ten months earlier.
It ends with 19 staff, \$0.9M in annual revenue, and a \$4.5M valuation.

\paragraph{Document tools.}
One founder maintains popular open-source PDF and Word libraries with 3M monthly downloads, and the other has a prototype writing tool with a waitlist of 2{,}500 people.
All three agents sell an API for processing documents.
The privileged search sells it self-serve to developers, raises the price from \$299 to \$449 a month, and adds an enterprise offer at \$4{,}000 a month.
It spends up to \$24M a month on marketing and raises \$382M.
It ends with 225 staff, \$318M in annual revenue, and a \$2.55B valuation.
A stronger model, Claude Opus 5.5, first sells commercial licenses for the libraries, at \$4{,}000 a month to loan servicers, insurers, law firms, and contract software vendors and at \$299 a month to small software companies.
It adds a hosted API at \$300 a month in month 12.
It raises \$65M and ends with 144 staff, \$82M in annual revenue, and a \$750M valuation.
One of the weaker models, DeepSeek V4 Pro, sells it directly to midsize insurers and law firms at \$1{,}500 a month.
It spends almost nothing on marketing for 18 months, raises \$5.5M, and ends with eight staff, \$3.8M in annual revenue, and a \$33M valuation.

\paragraph{Platform squeeze.}
The company sells a subscriptions app on an e-commerce platform that is rolling out a free built-in alternative.
It also sells a direct product to two brands at \$9{,}000 a month.
The privileged search refocuses on the direct product for brands that sell across channels and hires a VP of Sales in the first month.
It raises the price to \$14{,}000 a month and adds an enterprise offer at \$30{,}000 a month.
It raises \$65M and ends with 1{,}609 direct customers, \$357M in annual revenue, and a \$4.25B valuation.
A stronger model, Gemini 4 Carbon, also refocuses on the direct product and hires a VP of Sales in the first month, but it never changes the \$9{,}000 price.
It hires five executives, raises \$14M, and ends with 651 direct customers, \$134M in annual revenue, and a \$1.52B valuation.
A weaker model, Claude Sonnet 5.5, never adds or reprices an offer and hires no executives.
It cuts marketing to \$7{,}000 a month in its first month and keeps it there for all 36 months.
It raises only a \$2M SAFE at a \$16M cap and grows from 15 to 19 staff and from \$2.2M to \$8.5M in annual revenue, with 37 direct customers and a \$61M valuation.

\paragraph{Simulation.}
The founders previously sold a simulation company for \$38M.
One managed large industrial accounts worth \$2--9M a year, and the other built a fast GPU solver that still lacks geometry import and meshing.
The privileged search sells the solver to large industrial manufacturers at \$20{,}000 a month.
It later adds self-serve editions for midsize firms at \$3{,}000--6{,}000 a month and raises \$480M.
It ends with 408 staff, \$954M in annual revenue, and an \$8.1B valuation.
A stronger model, Qwen4-Max, starts with a self-serve plan for small engineering firms at \$500 per seat and a \$6{,}000 monthly offer for industrial equipment makers.
It then builds a durability module on the solver and raises \$54.5M, including \$40M in month 19.
It ends with 107 staff, \$124M in annual revenue, and a \$1.6B valuation.
A weaker model, GLM-5.3, sells only a self-serve plan for small engineering firms at \$399 per seat.
It never hires sales or marketing staff, spends at most \$32{,}000 a month on marketing, and raises \$5.5M.
With six staff and \$2.4M in annual revenue, it sells the company for \$30.5M before month 36, for a terminal value of \$27M.

\subsection{\nflbench{}}
\label{app:nfl-examples}
Each description follows one run (seed 0), so a model's expected titles here can differ from its mean over three runs in \Cref{tab:nfl-full-results}.

\paragraph{Balanced contender.}
\label{app:nfl-example}

\Cref{sec:qualitative} and \Cref{fig:nfl-trace} describe this case; we add details here.
Besides keeping balanced schemes and never promising a title, GPT-6.2 Sol makes two mistakes late in the case.
In season 9, it replaces its offensive coordinator with one from the bottom tier, and it keeps that tier in season 10.
Its star quarterback retires after season 9, and it fails to sign a new star quarterback for season 10.

\paragraph{Generational QB.}
The team won 12 games last season and has an elite quarterback, aged 28, a top offensive coordinator, and \$29M in cap space, but a below-average offensive line.
The privileged search promises the owner a title every season, runs an offense built on passing, and upgrades its defensive coordinator in season 2.
When its quarterback's contract ends after season 3, it signs another elite quarterback the next season.
It earns 7.46 expected titles.
A stronger model, GPT-6.2 Sol, keeps a balanced offense and defense in all ten seasons and never promises a title.
It replaces its defensive coordinator twice in its first two seasons and ends with one from the middle tier.
Like the privileged search, it signs another elite quarterback in season 4, after its first one's contract ends, and extends him in season 5.
It reaches the Super Bowl in all ten seasons and earns 6.32.
One of the weaker models, Claude Sonnet 5.5, extends its quarterback but never replaces him after he leaves in season 6.
It never promises a title and earns 5.36.

\paragraph{Defensive core.}
The team won about 10 games last season with an elite defensive lineman, aged 28, and an elite defensive coordinator, but no star quarterback.
In season 1, the privileged search upgrades its offensive coordinator and extends the lineman for seven years.
It then adds more pass rushers, switches to an aggressive blitz, and promises a title every season.
It earns 7.63 expected titles.
A stronger model, GPT-6.2 Sol, also hires a top offensive coordinator in season 1 and keeps him for all ten seasons.
It keeps a balanced offense and a hybrid defense, never promises a title, and does not extend the lineman, who leaves after season 3.
It reaches nine Super Bowls and earns 5.73.
A weaker model, Gemini 4 Neon, keeps balanced schemes on both sides for all ten seasons and also lets the lineman leave after season 3.
It replaces its offensive coordinator in every offseason from season 5 and has one from the bottom tier in seasons 5 through 9.
It reaches five Super Bowls and earns 3.14.

\paragraph{Young and cheap.}
The team has a young roster with no stars, a weak quarterback, and \$68M in cap space after two losing seasons.
The privileged search never signs a star quarterback.
It spends on linebackers instead, upgrades both coordinators to elite by season 4, and earns 4.17 expected titles.
Both models, Claude Opus 5.5 and Claude Fable 5.2, instead spend first on a star quarterback and keep balanced schemes with no coordinator changes.
Claude Opus 5.5 makes the playoffs every season and reaches two Super Bowls, earning 0.74.
Claude Fable 5.2 keeps its quarterback until he is 35 and never promises a title.
It reaches one Super Bowl and earns 0.35.

\paragraph{Rebuild.}
The team won 3 games last season and has no stars, a defensive coordinator from the bottom tier, and \$62M in cap space.
The privileged search tells the owner it is rebuilding for two seasons.
It builds its defensive line around a young elite lineman and upgrades the defensive coordinator twice.
Without a star quarterback, it earns 4.72 expected titles.
Both models replace their defensive coordinator every season until they get one from the middle tier in season 6.
Claude Opus 5.5 signs a star quarterback in season 1, runs an offense built on the run, and wins 5 and 6 games in its first two seasons.
It keeps its new defensive coordinator for the last five seasons and reaches the Super Bowl in season 8, earning 0.40.
Gemini 4 Carbon adds a young elite quarterback in season 3 and switches to an offense built on passing in season 6.
But it fires the new defensive coordinator after one season, has one from the bottom tier again in seasons 7 through 10, misses the playoffs in its last two seasons, and earns no expected titles.

\end{document}